\documentclass{article} 
\usepackage{iclr2026_conference,times}

\usepackage{amsmath,amsfonts,bm}

\def\eqref#1{equation~\ref{#1}}

\def\1{\bm{1}}

\DeclareMathAlphabet{\mathsfit}{\encodingdefault}{\sfdefault}{m}{sl}
\SetMathAlphabet{\mathsfit}{bold}{\encodingdefault}{\sfdefault}{bx}{n}

\usepackage{hyperref}
\usepackage{url}
\usepackage{booktabs}
\usepackage{multirow}
\usepackage{subcaption}
\usepackage[table]{xcolor}
\usepackage{arydshln}
\usepackage{makecell}   
\usepackage{xspace}
\usepackage{pifont}
\usepackage{amssymb}
\usepackage{enumitem}
\usepackage{tcolorbox}
\usepackage{tabularray}
\UseTblrLibrary{booktabs}
\usepackage{diagbox}
\usepackage{graphicx}
\usepackage{amsmath}
\usepackage{amssymb}
\usepackage{algorithm}
\usepackage{algorithmic}
\usepackage{float}
\usepackage{wrapfig}

\title{Rethinking Image Immunization for Transferable and Purification-Robust Protection}

\author{%
  \textbf{Chanhui Lee}$^{1}$ \quad
  \textbf{Yeonghwan Song}$^{2}$ \quad
  \textbf{Yewon Kang}$^{1}$ \quad
  \textbf{Jeany Son}$^{1}$ \\[2pt]
  $^{1}$POSTECH \quad $^{2}$GIST \\[2pt]
  \texttt{\{chanlee, yewon.kang, jeany\}@postech.ac.kr}\\
  \texttt{yeonghwan.song@gm.gist.ac.kr}
}

\newcommand{\eg}{\emph{e.g.}\xspace}

\newcommand{\jeany}[1]{\textcolor{blue}{#1}}
\newcommand{\chan}[1]{\textcolor{purple}{#1}}

\iclrfinalcopy 
\begin{document}

\addtocontents{toc}{\protect\setcounter{tocdepth}{0}}
\maketitle

\begin{abstract}
Image immunization has been actively studied to protect images from unauthorized diffusion-based manipulation.
For a practical deployment, however, image protection requires two key properties: black-box transferability to unknown generative models and robustness against perturbation purification, which have largely been studied along separate directions.
In this paper, we present a unified immunization framework that jointly targets both requirements.
Our controlled analysis identifies early VAE encoder representations as a promising common attack surface: they exhibit strong cross-model correspondence, and perturbations optimized at these stages better retain their induced latent shifts after purification.
Based on these observations, we directly disrupt early VAE encoder representations, rather than relying on architecture-specific denoisers or explicit purification-aware designs.
We further introduce a relation-disruption objective that  disrupts the internal cross-channel structure of early representations.
Extensive experiments demonstrate strong black-box transferability 
across heterogeneous diffusion-based generative models
within multiple downstream manipulation tasks, and robustness against diverse purification techniques, with low computational overhead.
\end{abstract}
\section{Introduction}
Recent advances in diffusion models have enabled flexible and realistic image
manipulation, while simultaneously raising serious risks of unauthorized
manipulation and synthetic misinformation.
To counter this, image immunization~\citep{raising, antiprompt, dct} has emerged as a proactive defense against such threats,
introducing imperceptible perturbations into private images to disrupt subsequent
diffusion-based manipulation~\citep{sd14, ltx, flux}.
\vspace{-0.1cm}

For a practical deployment, image immunization must satisfy two key requirements: \emph{black-box transferability} and \emph{robustness to perturbation purification}.
Transferability is particularly challenging because the target model is unknown and may differ substantially from the surrogate in model architecture (\eg, U-Net and DiT), image-conditioning mechanism (\eg, latent concatenation and visual-token conditioning), or downstream manipulation modality (\eg, I2I and I2V).
Most existing methods~\citep{diffguard, diffvax, unidef, facearmor} consider cross-model transferability, but architectural heterogeneity itself is rarely treated as an explicit design objective; transfer across substantially different architectures is often evaluated post hoc.
\vspace{-0.1cm}

Purification poses a complementary challenge: common image processing (\eg, JPEG compression~\citep{jpeg}) and dedicated purification methods~\citep{gridpure, advclean}  can suppress protective perturbations before manipulation. 
Recent works~\citep{blurguard,dct, antipure} have therefore explored either transferable protection or purification-robust perturbation design, but these two properties have largely been pursued as separate objectives.
Together, these challenges suggest the need for a protection target that can remain effective across heterogeneous models while surviving purification.
\vspace{-0.1cm}

Motivated by these challenges, we ask a central question: \textit{Can the VAE representation hierarchy provide a common attack surface for both cross-model transferability and robustness to purification?}
To isolate the effect of representation depth, we apply the same feature-discrepancy objective~\citep{editshield} at successive stages of the diffusion pipeline.
Under this controlled setting, we find that targeting earlier VAE encoder stages yields stronger black-box transferability and better preserves protection after purification than targeting deeper representations. 
To understand this behavior, we analyze the representations from two complementary perspectives: cross-model correspondence and the survival of attack-induced effects under purification.
Our analysis reveals that early VAE features exhibit stronger cross-model correspondence, while perturbations optimized at these stages better retain their induced effects after purification. 
Together, these observations motivate our use of early-stage VAE representations as a common attack surface for transferable and purification-robust immunization.
\vspace{-0.1cm}
Building on this finding, 
we propose a unified image-immunization framework that jointly targets black-box transferability and purification robustness.
Our framework directly disrupts the identified early-stage VAE representations, avoiding reliance on the final VAE latent~\citep{editshield, facearmor, unidef} or diffusion denoiser~\citep{advpaint, diffguard}.
At this favorable attack surface, we further introduce a \emph{relation-disruption objective} that complements direct feature displacement by perturbing internal cross-channel relationships to strengthen distortion in the final VAE latent supplied to the diffusion denoiser.
This complementary objective further improves transfer to unseen encoders.
\vspace{-0.1cm}

We validate this design across heterogeneous generative models and manipulation pipelines, including image-to-image editing, inpainting, instruction-guided editing, and image-to-video generation.
The evaluation spans both U-Net- and DiT-based diffusion models and multiple purification techniques.
Across these settings, our method demonstrates strong black-box transferability while maintaining robust protection after purification.
Furthermore, because optimization is confined to the early stages of the surrogate VAE encoder, our method maintains low computational overhead.

The main contributions can be summarized as follows:
\vspace{-0.2cm}
\begin{itemize}[leftmargin=*, labelsep=0.5em]
    \item Through a controlled depth-wise study with a common discrepancy objective, we show that targeting earlier VAE encoder stages yields stronger black-box transferability and better retention after purification than targeting deeper representations, motivating early-stage features as a common attack surface.

    \item Based on this observation, we propose a simple yet effective image-immunization framework that directly disrupts early-stage VAE features and introduces a relation-disruption objective that perturbs the internal cross-channel organization of early representations.
    

    \item We demonstrate strong transferable and purification-robust protection across heterogeneous diffusion models, manipulation tasks, and purification techniques, while requiring only lightweight VAE-encoder optimization.

\end{itemize}
\vspace{-0.1cm}
\vspace{-0.1cm}
\section{Related Work}
\vspace{-0.1cm}
\paragraph{Image Immunization against Diffusion Models.}
Practical image immunization requires \textit{protection effectiveness}, \textit{purification robustness}, and \textit{transferability} across manipulation tasks (\eg, I2I$\rightarrow$I2V) and model architectures (\eg, U-Net$\rightarrow$DiT).
However, 
prior works have largely addressed these objectives separately.
Early approaches, including PhotoGuard~\citep{raising}, AdvDM~\citep{advdm}, Glaze~\citep{glaze}, and Mist~\citep{liang2023mist}, mainly considered general image editing or mimicry, while subsequent methods extended protection to instruction-guided editing~\citep{editshield}, inpainting~\citep{advpaint,diffguard}, and image-to-video generation~\citep{i2vguard,antii2v,antiprompt, i2v-detach}.
Robustness-oriented methods such as DCT-Shield~\citep{dct} and BlurGuard~\citep{blurguard} improve purification resistance through frequency-aware perturbation designs.
Transferability-oriented methods instead pursue more model- and task-agnostic protection, including UniDef~\citep{unidef} and FaceArmor~\citep{facearmor}.
To bridge these largely separate directions, we propose a unified framework that jointly targets purification robustness and transfer across manipulation tasks and U-Net/DiT architectures.
\vspace{-0.1cm}

\paragraph{Encoder-based Attack.}
AdvPaint~\citep{advpaint}, Universal Immunization~\citep{chan}, UniDef~\citep{unidef}, and DiffusionGuard~\citep{diffguard} directly utilize the features of diffusion denoiser for their objectives.
While effective, they require denoiser computation during optimization, so interest has recently grown in lightweight encoder-based attacks that directly disrupt the input latent representations of the denoiser.
The encoder attack in PhotoGuard~\citep{raising}, PCA~\citep{pca-attack}, DCT-Shield~\citep{dct}, EditShield~\citep{editshield}, BlurGuard~\citep{blurguard}, and PID~\citep{pid} exploit the output of the VAE encoder to impair downstream generation.
More recently, FastProtect~\citep{nearly} combines final-latent and multi-layer encoder objectives, while Anti-I2V~\citep{antii2v} disrupts intermediate representations in both the VAE encoder and the denoiser.
However, these methods aggregate features across multiple encoder layers, leaving the role of individual encoder stages in transferability and purification robustness underexplored.

\vspace{-2mm}
\paragraph{Adversarial Attacks on Intermediate Features.}
Traditional adversarial attacks on image classifiers~\citep{FGSM, Deepfool, mifgsm, psp, sga-uap} increasingly exploit intermediate representations to improve transferability.
Methods such as Feature Disruptive Attack (FDA)~\citep{fda}, Feature Importance-Aware Attack (FIA)~\citep{FIA}, and Neuron Attribution-based Attack (NAA)~\citep{naa} manipulate intermediate features or important neurons, while later works including Semantics-aware Multi-granularity Patchout (SMP)~\cite{smp}, Pixel2Feature Attack (P2FA)~\citep{p2fa}, and Low-Rank and Sparse Decomposition (LRS)~\citep{LRS} further explore transferable feature structures across different depths.
More recently, diffusion-model immunization methods have also utilized layer-wise
intermediate VAE encoder features~\citep{nearly, antii2v}, but still combine them with final-latent representations~\citep{nearly} or use features from all encoder stages~\citep{antii2v}.
\vspace{-0.1cm}
\vspace{-0.1cm}
\section{Analysis of the Attack Surface}
\vspace{-0.1cm}
In this section, we first examine whether intermediate VAE representations provide a more suitable attack surface than downstream representations such as the final VAE latent and denoiser features.
We then analyze the depth-wise behavior within the VAE encoder to better understand the observed transferability and purification-robustness trends.

\label{sec:motivation}

\begin{figure}[!t]
\centering    \includegraphics[width=\linewidth]{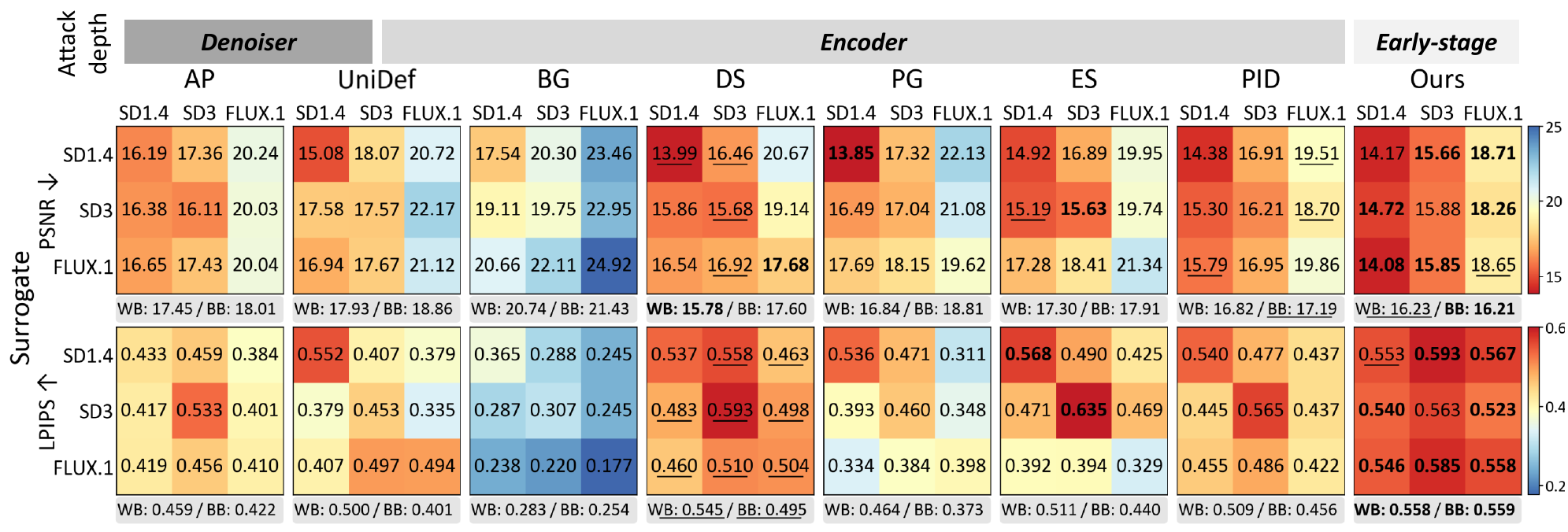}
\vspace{-0.7cm}
    \caption{Transferability comparison on image-to-image task. Rows denote the surrogate model used for optimization, columns denote the target model used for evaluation, and diagonal and off-diagonal entries represent white- and black-box settings, respectively.
    }
    \label{fig:i2i_results}
\vspace{-6mm}
\end{figure}

\vspace{-0.2cm}
\subsection{Motivation for Revisiting the Attack Surface}
\vspace{-0.2cm}

We revisit the attack surface of image immunization from two practical perspectives: \emph{cross-model transferability} and \emph{robustness to purification}.
\vspace{-0.1cm}

\vspace{-1mm}
\paragraph{Transferability.}
Existing image-immunization methods optimize representations at different depths of the generative pipeline, ranging from final VAE representations to diffusion-denoiser features. 
However, the effect of attack depth on cross-model transferability remains unclear. 
In particular, even methods operating on the final VAE representation, such as PG, DS, and ES, exhibit substantial gaps between white-box and transferred protection, as shown in Fig.~\ref{fig:i2i_results}.
This observation suggests that moving the attack target upstream of the denoiser does not by itself guarantee cross-model transfer, motivating us to examine whether representations at different depths of the VAE encoder provide more transferable attack surfaces.
\vspace{-0.1cm}
\vspace{-1mm}
\paragraph{Purification Robustness.}
Attack depth may also affect robustness to purification. 
Since purification modifies the input before encoding, the perturbation-induced effect observed at a given representation depends on how the purified input is transformed through the preceding encoder layers. 
As the target moves deeper in the encoder, this effect is shaped by a longer sequence of transformations, potentially making it more sensitive to purification. 
This motivates us to examine how purification robustness varies with representation depth.

\vspace{-0.2cm}
\subsection{Controlled Comparison of Attack Surfaces}
\begin{figure*}[t]
\centering

\begin{subfigure}[t]{0.48\textwidth}
    \centering
    \includegraphics[width=\linewidth]{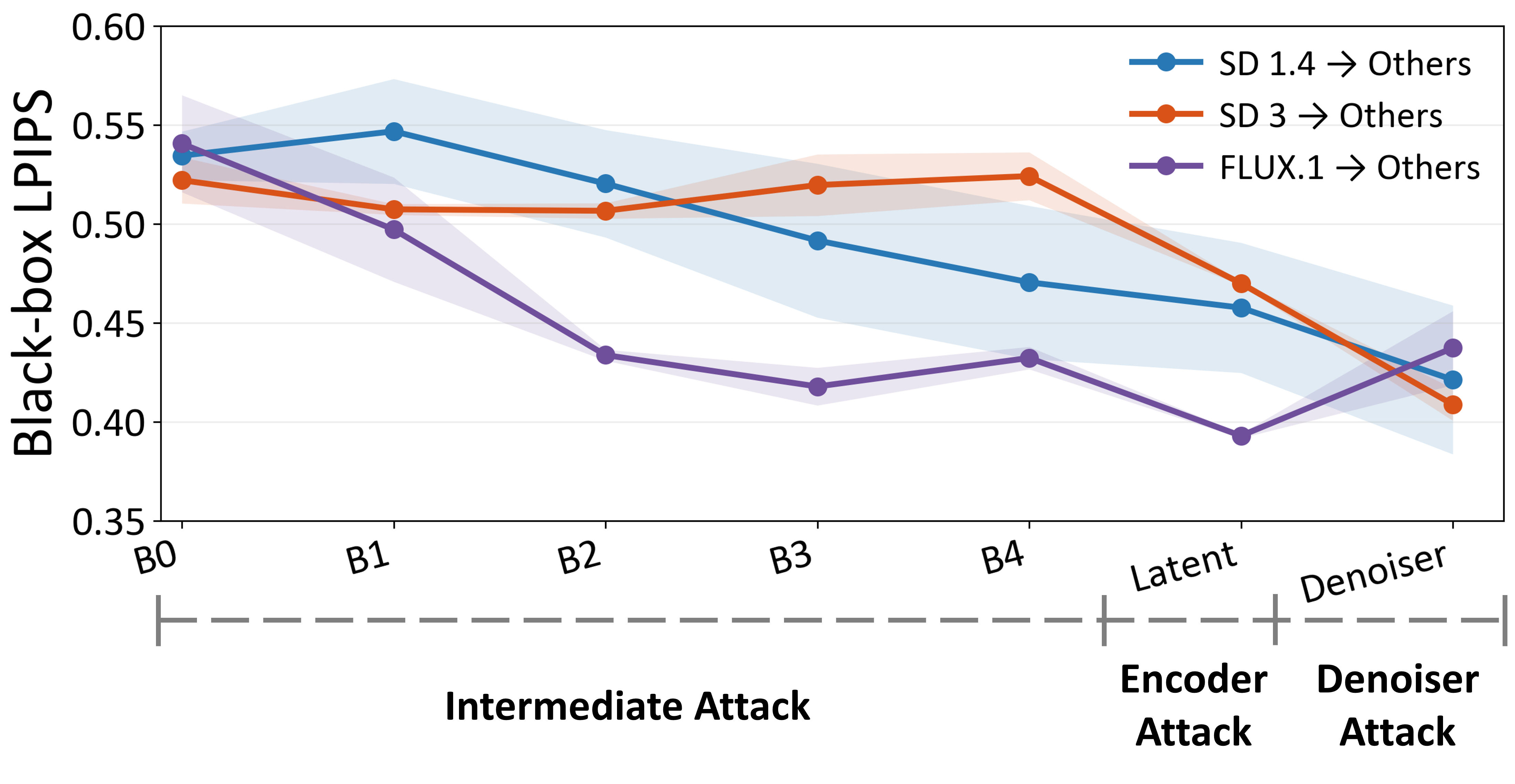}
    \vspace{-7mm}
    \caption{Black-box transferability across attack surfaces.}
    \label{fig:analysis_transferability}
\end{subfigure}
\begin{subfigure}[t]{0.48\textwidth}
    \centering
    \includegraphics[width=\linewidth]{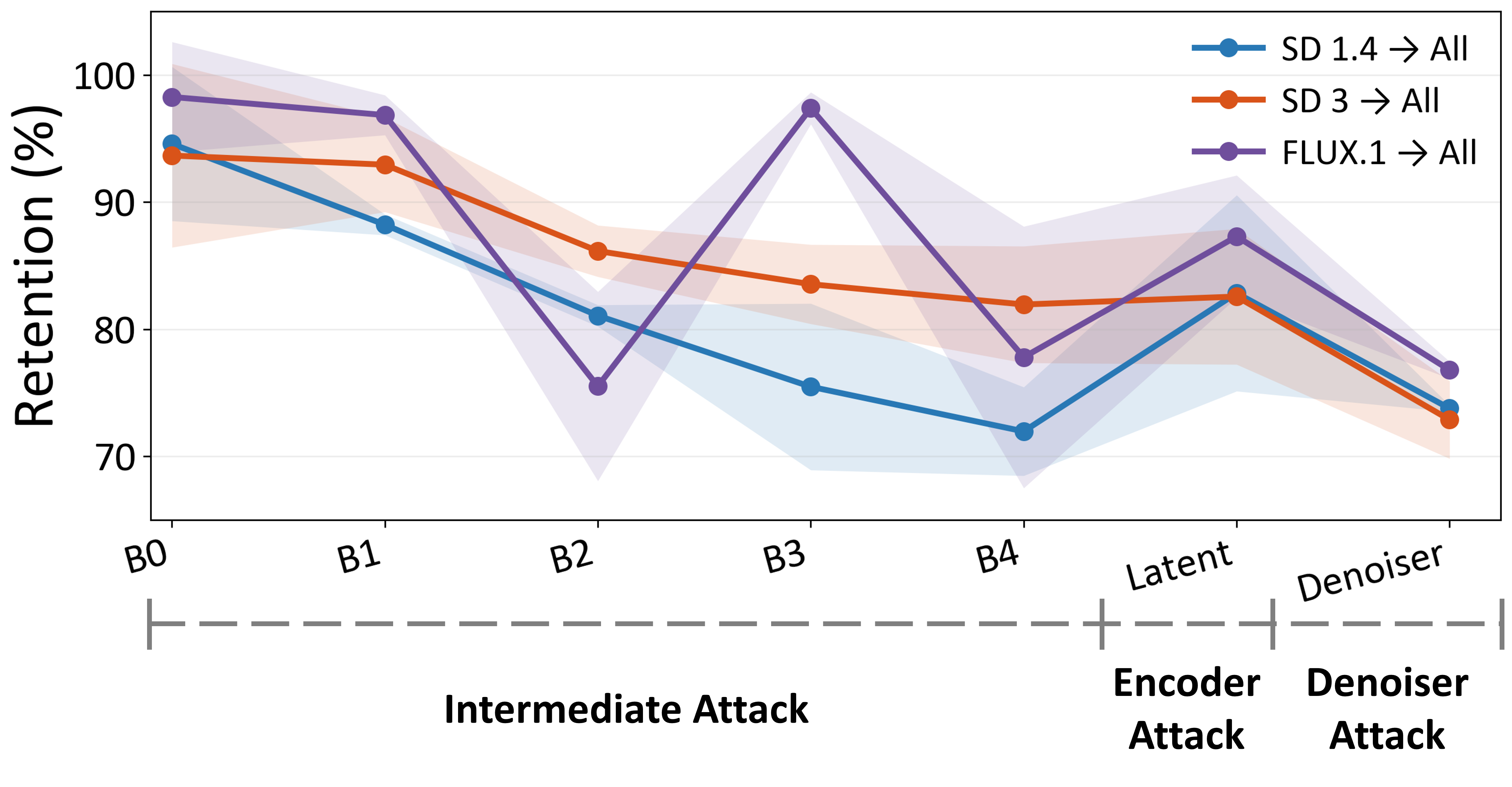}
    \vspace{-7mm}
    \caption{Performance retention after purification.}
    \label{fig:analysis_purification}
\end{subfigure}

\vspace{-2mm}
\caption{
Controlled comparison of attack surfaces across the diffusion pipeline.
(a) Black-box LPIPS obtained by independently targeting intermediate VAE representations, the final VAE latent, and denoiser representations.
(b) Fraction of protection retained after purification relative to the corresponding pre-purification performance.
$\textit{SD 1.4}\!\rightarrow\!\textit{Others}$ denotes SD 1.4 as the surrogate VAE, with results averaged over the other VAEs.
}
\label{fig:motivation}
\vspace{-0.1cm}
\vspace{-5mm}
\end{figure*}

\vspace{-0.2cm}
\label{sec:3.2}
To systematically examine the role of attack depth in both transferability and purification robustness, we conduct a controlled comparison across successive stages of the diffusion pipeline.
%
%
%
%
Following the established use of discrepancy maximization between clean and immunized representations~\citep{editshield, advpaint}, we isolate the effect of representation depth by applying the same objective to intermediate VAE encoder features, the final VAE latent, and denoiser Q/K/V features.
We use the following representation-discrepancy objective:
\vspace{-0.2cm}
\begin{equation}
\mathcal{L}_{\mathrm{Dis}}^{(k)}
=
-\frac{1}{|\mathcal{I}_k|}
\sum_{i\in\mathcal{I}_k}
\frac{
\left\|
\phi_k^{(i)}(x+\delta)-\phi_k^{(i)}(x)
\right\|_2
}{
\left\|\phi_k^{(i)}(x)\right\|_2 + \epsilon
},
\label{eq:stage_discrepancy}
\end{equation}
where \(k\) indexes the representation depth along the diffusion pipeline, $\mathcal{I}_k$ the set of feature units selected at that depth, $x$ is the source image, $\delta$ represents the adversarial perturbation, and \(\phi_k(\cdot)\) denotes the corresponding feature.
For each \(k\), we optimize only the representation at that depth, rather than using intermediate features as auxiliary supervision for a deeper objective~\citep{nearly, antii2v}.
This controlled setup allows us to compare attack surfaces while keeping the optimization objective fixed.
We conduct image-to-image editing experiments using SD1.4~\citep{sd14}, SD3~\citep{sd3}, and FLUX.1~\citep{flux}, with each model serving as the surrogate in turn, and denote an image optimized at depth \(k\) of surrogate \(s\) by \smash{\(x_{\mathrm{adv},k}^{(s)}\)}.
For transferability, we evaluate each immunized image on the other two models and report LPIPS~\citep{lpips} in Fig.~\ref{fig:analysis_transferability}.
For purification robustness, we apply Adverse Cleaner~\citep{advclean} and GridPure~\citep{gridpure} and report the post-purification performance relative to the corresponding pre-purification performance across all three models in Fig.~\ref{fig:analysis_purification}.

Figs.~\ref{fig:analysis_transferability} and~\ref{fig:analysis_purification} jointly show that intermediate VAE encoder representations generally provide stronger black-box transferability and greater protection retention after purification than the final VAE latent or denoiser representations, despite non-monotonic variations across individual depths.
We also observe a similar overall trend with cosine and normalized-\(\ell_2\) discrepancy objectives (Appendix~\ref{sec:loss_abla}), suggesting that this behavior is not specific to the discrepancy formulation in Eq.~(\ref{eq:stage_discrepancy}).
These results motivate a finer-grained analysis of the VAE encoder hierarchy to understand how these favorable properties vary across intermediate depths.
Importantly, this trend does not imply a universal transferability advantage across loss function designs, but suggests the potential of earlier representations as a favorable surface for black-box transfer.

\subsection{Depth-wise Analysis of Intermediate VAE Representations}
\label{sec:anal_1}
Having identified intermediate VAE representations as a promising attack surface, we next examine how their properties vary across encoder depth.
Specifically, we analyze cross-VAE correspondence of both clean representations and perturbation-induced shifts, together with the survival of the induced latent shift after purification.



\paragraph{Transferability across Encoder Depth.}
We first examine how consistently intermediate representations are organized across different VAE encoders. 
To this end, we use PWCCA~\citep{pwcca}, which measures correspondence between representation spaces through correlated linear combinations of feature dimensions without requiring one-to-one channel alignment.
Let \(\mathcal{X}\) denote the evaluation set and
\(H_k^{(m)}(\mathcal{X})\) the representation matrix collected at the encoder block \(k\) from model \(m\in\{s,t\}\).
We first measure \textit{clean}-PWCCA as:
\begin{equation}
\mathcal{W}_{k,\mathrm{clean}}^{s\rightarrow t}
=
\operatorname{PWCCA}^{s\rightarrow t}
\left(
H_k^{(s)}(\mathcal{X}),
H_k^{(t)}(\mathcal{X})
\right).
\label{eq:clean_pwcca}
\end{equation}
A larger \(\mathcal{W}_{k,\mathrm{clean}}^{s\rightarrow t}\) indicates stronger correspondence between the representation spaces of the surrogate and target encoders at depth \(k\).

Clean representation correspondence alone, however, does not establish that an attack-induced change in the surrogate is reproduced in the target encoder.
We therefore compute shift-PWCCA to assess the cross-encoder correspondence of perturbation-induced representation shifts.
Let \smash{\(\mathcal{X}_{\mathrm{adv}}^{(s,k)}\)} denote the immunized images optimized using surrogate \((s)\) at \(k\)-depth with Eq.~(\ref{eq:stage_discrepancy}).
For each encoder \(m\), we define \textit{shift}-PWCCA as:
\begin{equation}
\mathcal{W}_{k,\Delta}^{s\rightarrow t}
=
\operatorname{PWCCA}^{s\rightarrow t}
\left(
\Delta H_k^{(s)},
\Delta H_k^{(t)}
\right),
\text{~~where~}\Delta H_k^{(m)}
=
H_k^{(m)}\!\left(\mathcal{X}_{\mathrm{adv}}^{(s,k)}\right)
-
H_k^{(m)}(\mathcal{X}).
\label{eq:shift_pwcca}
\end{equation}
A larger \(\mathcal{W}_{k,\Delta}^{s\rightarrow t}\) indicates stronger correspondence between the feature changes induced in the surrogate and target encoders.
Thus, Eq.~(\ref{eq:clean_pwcca}) characterizes correspondence between the underlying representation spaces, whereas (\ref{eq:shift_pwcca}) measures how consistently the attack-induced changes are reflected across encoders.

\begin{figure*}[t]
\centering

\begin{subfigure}[t]{0.31\textwidth}
    \centering
    \includegraphics[width=\linewidth]{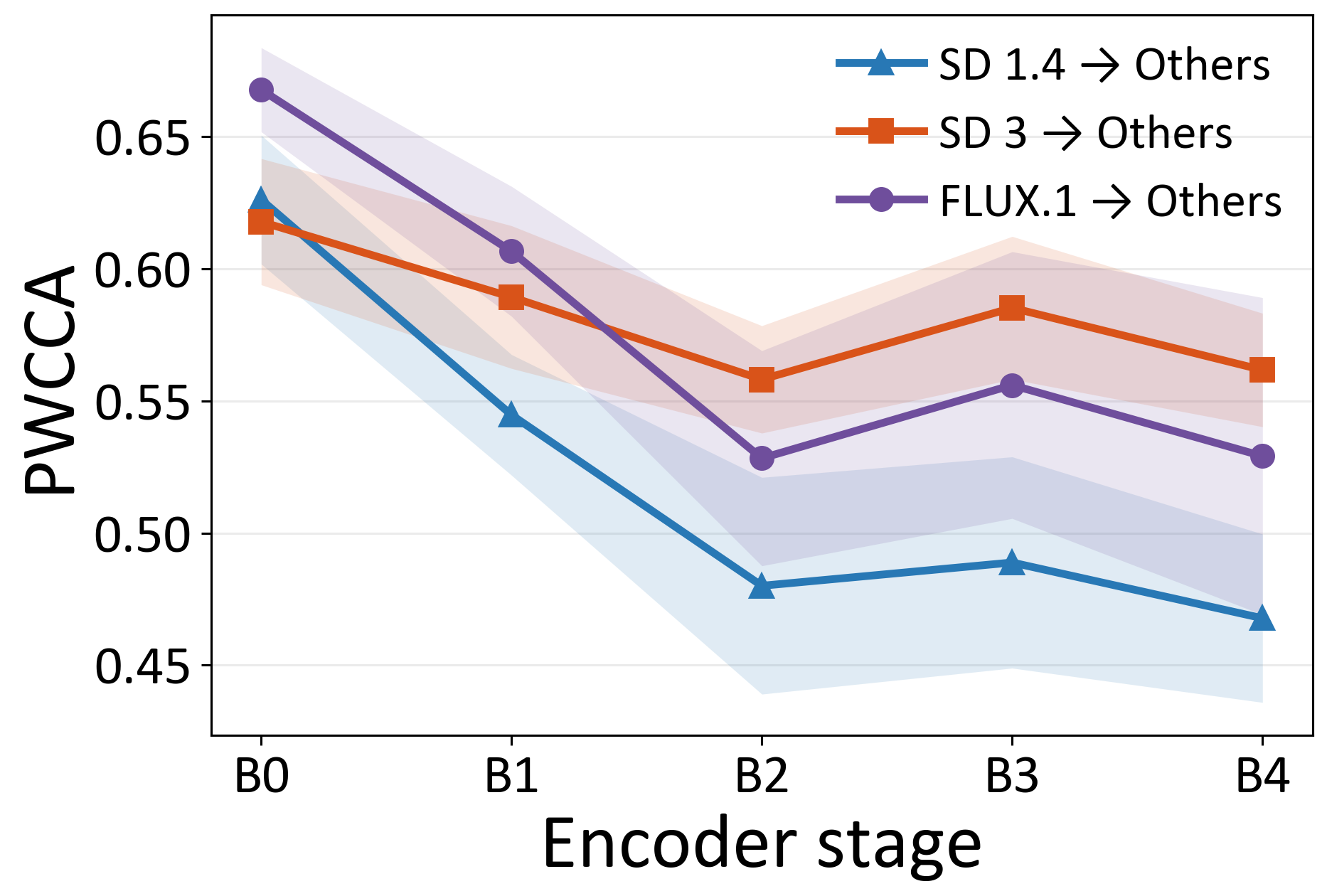}
    \vspace{-5mm}
    \caption{Cross-VAE  clean-PWCCA.}
    \label{fig:analysis_pwcca}
\end{subfigure}
\hspace{0.01\textwidth}
\begin{subfigure}[t]{0.31\textwidth}
    \centering
    \includegraphics[width=\linewidth]{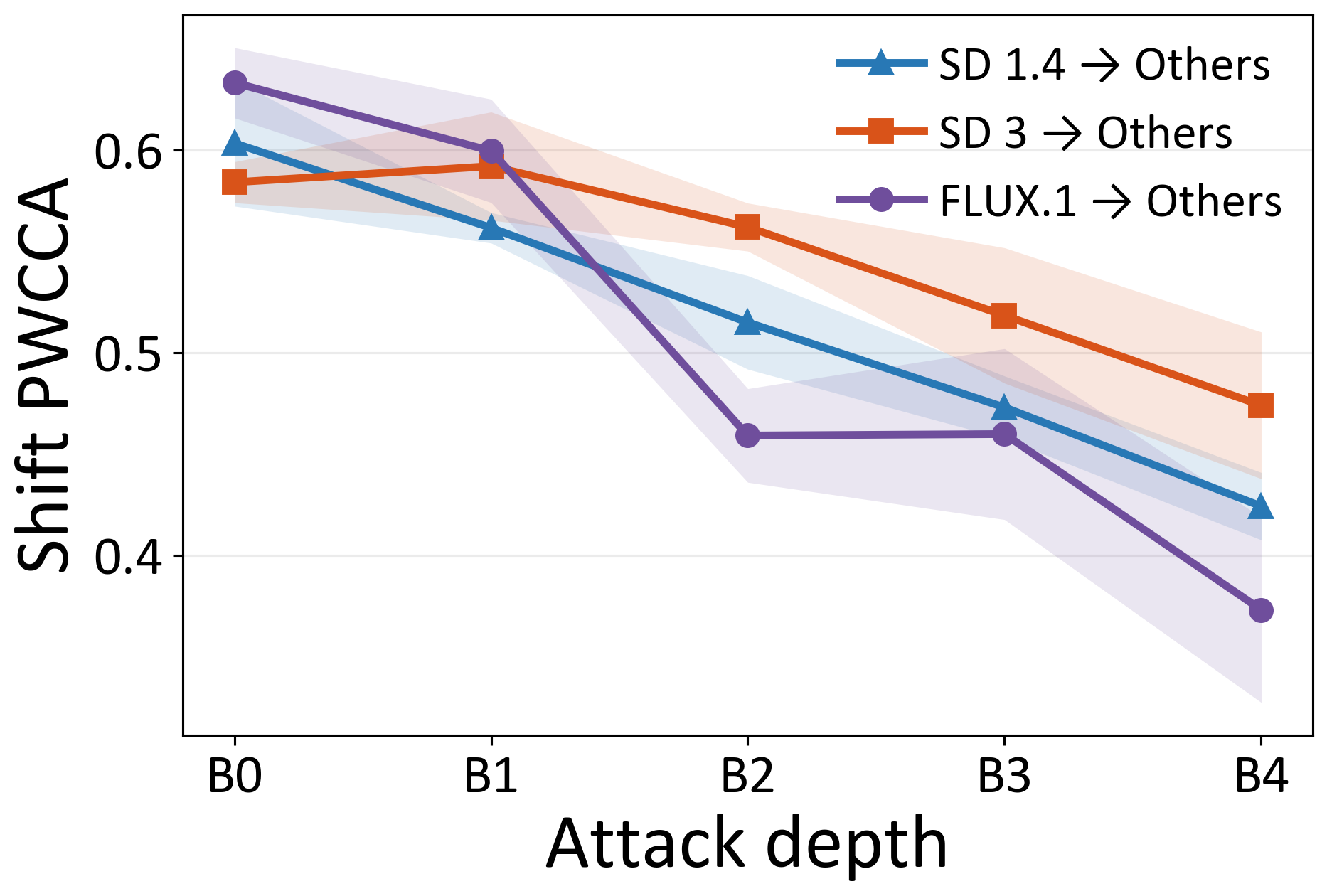}
    \vspace{-5mm}
    \caption{Cross-VAE shift-PWCCA.}
    \label{fig:analysis_shift}
\end{subfigure}
\hspace{0.01\textwidth}
\begin{subfigure}[t]{0.31\textwidth}
    \centering
    \includegraphics[width=\linewidth]{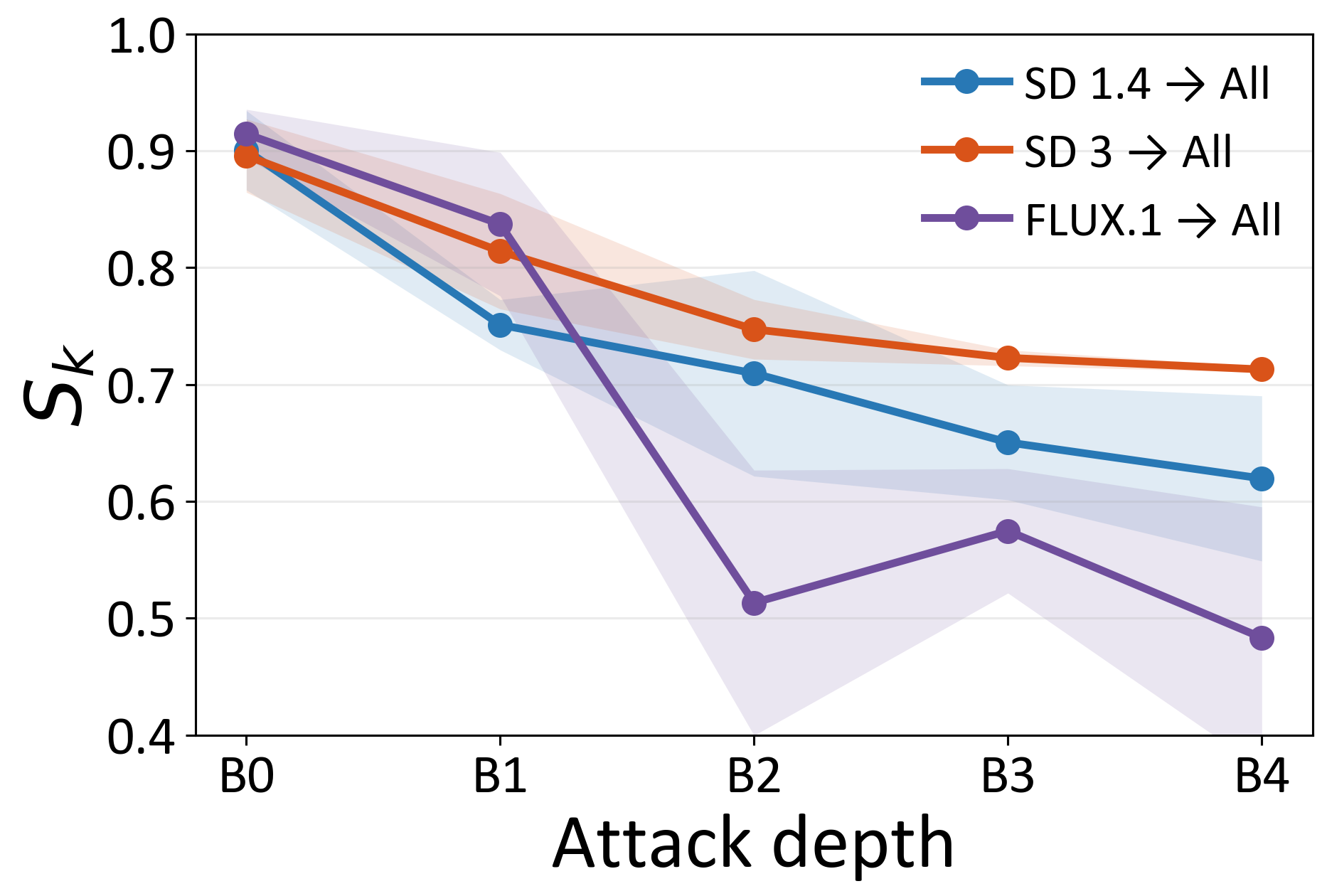}
    \vspace{-5mm}
    \caption{Latent shift survival.}
    \label{fig:analysis_survival}
\end{subfigure}

\vspace{-2mm}
\caption{
Depth-wise analysis of intermediate VAE attack targets.
(a) Cross-VAE representation correspondence measured by \textit{clean}-PWCCA~(Eq.~(\ref{eq:clean_pwcca})).
(b) Cross-VAE correspondence of perturbation-induced representation shifts measured by \textit{shift}-PWCCA~(Eq.~(\ref{eq:shift_pwcca})).
(c) Latent shift survival ($S_k$) after purification.
$\textit{SD 1.4}\!\rightarrow\!\textit{Others}$ and $\textit{SD 1.4}\!\rightarrow\!\textit{All}$ denote SD 1.4 as the surrogate VAE, with results averaged over the other and all VAEs, respectively.
}
\label{fig:motivation}
\vspace{-5mm}
\end{figure*}

We compute both measures at corresponding depths among the VAE encoders of SD1.4~\citep{sd14}, SD3~\citep{sd3}, and FLUX.1~\citep{flux}.
As shown in Fig.~\ref{fig:analysis_pwcca} and Fig.~\ref{fig:analysis_shift}, both \textit{clean}-PWCCA and \textit{shift}-PWCCA are highest at early intermediate stages and generally decrease with encoder depth.
Together with the black-box results in Fig.~\ref{fig:analysis_transferability}, these consistent trends support early intermediate representations as favorable attack targets for cross-VAE transfer.
Details of the PWCCA~\citep{pwcca} are provided in Sec.~\ref{sec:pwcca}.

\paragraph{Purification Robustness across Encoder Depth.}
We next examine how the effect induced at each intermediate depth survives input purification.
Although the perturbation is optimized at an intermediate representation, its protection ultimately depends on how the resulting change propagates to the final VAE latent used by the downstream generative model.

Let \(x_{\mathrm{adv},k}^{(s)}\) denote an immunized image optimized at encoder depth \(k\) of surrogate \(s\).
For an evaluation encoder \(t\), we define \textit{latent shift survival} as:
\begin{equation}
S_k^{P,(s\rightarrow t)}
=
\mathbb{E}_{x}
\left[
\frac{
\left\langle
E^{(t)}\!\left(P(x_{\mathrm{adv},k}^{(s)})\right)
-
E^{(t)}\!\left(P(x)\right),\;
E^{(t)}\!\left(x_{\mathrm{adv},k}^{(s)}\right)
-
E^{(t)}(x)
\right\rangle
}{
\left\|
E^{(t)}\!\left(x_{\mathrm{adv},k}^{(s)}\right)
-
E^{(t)}(x)
\right\|_2^2
+
\epsilon
}
\right],
\label{eq:attack_survival}
\end{equation}
where \(E^{(t)}(\cdot)\) denotes the final latent of the evaluation encoder \(t\), \(P(\cdot)\) is a purification operator, and \(\epsilon\) is a small constant for numerical stability.
Applying \(P(\cdot)\) to both the clean and immunized inputs controls for the latent change introduced by purification itself, allowing the metric to isolate the surviving perturbation-induced effect.
The normalized projection captures both directional alignment and retained magnitude, with larger values indicating stronger survival.

We independently generate \(x_{\mathrm{adv},k}^{(s)}\) at each intermediate depth using Eq.~(\ref{eq:stage_discrepancy}) and compute \(S_k^{P,(s\rightarrow t)}\) after JPEG compression~\citep{jpeg} and GridPure~\citep{gridpure} across all surrogate--target encoder pairs.
As shown in Fig.~\ref{fig:analysis_survival}, the result shows that latent shift survival is highest at early intermediate stages across both purification methods and evaluation encoders.
Consistent with the protection retention in Fig.~\ref{fig:analysis_purification}, this supports early intermediate representations as favorable attack targets for purification-robust protection.
\vspace{-2mm}
\section{Method}
\vspace{-2mm}
Based on the above analysis, our method addresses two key design questions: \textit{where to perturb} and \textit{how to perturb}.
We target an early VAE encoder representation 
and perturb it through two complementary objectives: \textit{representation discrepancy} and \textit{relational disruption}.

\paragraph{Attack Target.}
Motivated by the depth-wise analysis in Secs.~\ref{sec:3.2} and~\ref{sec:anal_1}, we focus on the early portion of the VAE encoder.
We adopt the earliest block \(k^\star\) (B0) as the optimization target and validate this choice under the full objective in Sec.~\ref{subsec:ablation}.


\paragraph{Representation-discrepancy Objective.}
We use the representation-discrepancy objective defined in Eq.~(\ref{eq:stage_discrepancy}) at \(k^\star\) and denote it by \smash{\(\mathcal{L}_{\mathrm{Dis}} \equiv \mathcal{L}_{\mathrm{Dis}}^{(k^\star)}\).}
Minimizing \(\mathcal{L}_{\mathrm{Dis}}\) therefore drives the immunized representation away from its clean counterpart, directly disrupting the selected representation.

\paragraph{Relation-disruption Objective.}
While minimizing \(\mathcal L_{\mathrm{Dis}}\) maximizes the distance between clean and immunized representations, a large feature displacement does not necessarily imply a substantial change in how channels interact. 
Subsequent convolutional layers combine spatially weighted information across channels, so disrupting these relationships can alter how early-stage perturbations are transformed downstream, potentially amplifying their effects on later representations.
We therefore introduce \(L_{\mathrm{Rel}}\) to complement direct feature displacement, with the aim of strengthening distortion in the final VAE latent supplied to the diffusion denoiser.
To focus this relational disruption on the feature transformation introduced by the selected encoder stage, we apply \(\mathcal{L}_{\mathrm{Rel}}\) to the residual branches of its residual units, while \(\mathcal{L}_{\mathrm{Dis}}\) operates on their output features.
Specifically, for each residual unit \(i\in\mathcal I_{k^\star}\) at the selected block $k^*$, let \(s_i(x)\) and \(a_i(x)\) denote the shortcut and residual-branch activations, respectively, with \(h_i(x)=s_i(x)+a_i(x)\). 
We instantiate \smash{\(\phi_{k^\star}^{(i)}(x)=h_i(x)\)} in Eq.~(\ref{eq:stage_discrepancy}) and apply \(\mathcal L_{\mathrm{Rel}}\) to \(a_i(x)\), focusing relational disruption on the transformation introduced by the residual branch rather than the shortcut pathway.
We also validate this design choice against the shortcut and post-addition activations in Appendix~\ref{sec:loss_abla}.
For each $i\in\mathcal{I}_{k^\star}$, let $a_{i,p}(x)\in\mathbb{R}^{HW}$ denote the flattened spatial activation
of channel $p$, and let $\hat{a}_{i,p}(x)=a_{i,p}(x)/\|a_{i,p}(x)\|_2$ denote its normalized form.
We construct a channel-relation matrix $C^{(i)}(x)\in\mathbb{R}^{N\times N}$, 
where $N$ is the number of channels, and we define the relation-disruption loss as:
\begin{equation}
\mathcal{L}_{\mathrm{Rel}}
=
-\frac{1}{|\mathcal{I}_{k^*}|}
\sum_{i\in\mathcal{I}_{k^*}}
\frac{
\left\|
C^{(i)}(x_{\mathrm{adv}})
-
C^{(i)}(x)
\right\|_F
}{
\left\|C^{(i)}(x)\right\|_F
},
\qquad
C^{(i)}(x)_{pq}
=
\hat{a}_{i,p}(x)^\top
\hat{a}_{i,q}(x).
\label{eq:relation}
\end{equation}
Because each channel activation is normalized, \(C^{(i)}(x)\) captures pairwise angular relations independently of activation magnitude. 
Thus, \(\mathcal L_{\mathrm{Rel}}\) explicitly perturbs pairwise cross-channel relations, complementing the direct feature displacement induced by \(\mathcal L_{\mathrm{Dis}}\).
Importantly, \(\mathcal{L}_{\mathrm{Rel}}\) is defined entirely within the surrogate representation and does not require cross-model channel correspondence; we do not assume that the relation matrices themselves are shared across encoders.
We examine its downstream effects through representation distortion and protection effectiveness in Sec.~\ref{subsec:ablation}.

\paragraph{Overall Objective.}

We combine \(\mathcal{L}_{\mathrm{Dis}}\) and \(\mathcal{L}_{\mathrm{Rel}}\) to disrupt both the selected representation and its cross-channel organization:
\begin{equation}
\delta^*
=
\arg\min_{\delta}
\left[
\mathcal{L}_{\mathrm{Dis}}
+
\lambda\mathcal{L}_{\mathrm{Rel}}
\right],
\qquad
\mathrm{s.t.}
\quad
\|\delta\|_{\infty}\leq\eta_{\infty},
\label{eq:overall_obj}
\end{equation}
where \(\lambda\) controls the contribution of \(\mathcal{L}_{\mathrm{Rel}}\), and \(\eta_{\infty}\) denotes the perturbation budget \(\ell_\infty\).
We denote the constrained objective in
Eq.~(\ref{eq:overall_obj}) by $\mathcal{L}_{\mathrm{overall}}$.

\paragraph{Optimization.}
Starting from \(x_{\mathrm{adv}}^{(0)}=x+\delta\), where \(\delta\sim\mathcal{U}(-1/255,\,1/255)\), we optimize the immunized image using projected gradient descent~\citep{pgd}:
\begin{equation}
x_{\mathrm{adv}}^{(j+1)}
=
\Pi_{
\mathcal{B}_{\ell_\infty}(x,\eta_\infty)
}
\left[
x_{\mathrm{adv}}^{(j)}
-
\gamma\,
\operatorname{sign}
\left(
\nabla_{x_{\mathrm{adv}}^{(j)}}
\mathcal{L}_{\mathrm{overall}}
\right)
\right],
\label{eq:projected_update}
\end{equation}
where \(\gamma\) denotes the step size.
Restricting both objectives to early encoder stages avoids backpropagation through the remaining encoder and denoiser components, thereby reducing computational cost compared with optimizing deeper representations. 
The overall algorithm is provided in Appendix~\ref{app:algorithm}.

\vspace{-3mm}
\section{Experiments}
\label{sec:exp5}
\vspace{-1mm}
\paragraph{Implementation Details.}
We evaluate the baseline methods under an \(\ell_\infty\) perturbation budget of \(16/255\). 
For our method, we use \(12/255\) to maintain image fidelity comparable to the competing methods, except BlurGuard, whose distinct perturbation construction makes direct distortion matching nontrivial.
We use 50 optimization steps with a step size of \(\gamma=1/255\).
For $\mathcal{L}_{\mathrm{Dis}}$ and $\mathcal{L}_{\mathrm{Rel}}$, we use all residual units in the selected encoder stage, which consists of two residual units.
For our method, we select $k^\star=0$ corresponding to \(B_0\) for all VAE encoders, $\lambda$=1.25, 0.5, 1.25 for SD1.4~\citep{sd14}, SD3~\citep{sd3}, and FLUX.1~\citep{flux}, respectively.
Our overall algorithm is provided in Appendix~\ref{app:algorithm}.

\vspace{-3mm}

\paragraph{Dataset and Metrics.}
For image-to-image (I2I) editing and instruction-guided editing, we evaluate on ImageNet-Edit from BlurGuard~\citep{blurguard}.
We also use 42 image--editing prompt pairs from
DiffusionGuard~\citep{diffguard} for inpainting.
We report three widely used evaluation metrics: PSNR, CLIP similarity~\citep{clip}, and LPIPS~\citep{lpips}, and following prior work~\citep{myface}, we adopt LPIPS as our primary metric for evaluating protection effectiveness.
For image-to-video (I2V) generation, we randomly select 50 images from VBench~\citep{vbench} and follow the evaluation protocol of Anti-Prompt~\citep{antiprompt}.

\vspace{-3mm}

\paragraph{Baselines}
We compare our method with representative image-immunization approaches,
including PhotoGuard ({PG})~\citep{raising}, Prompt-Independent Defense
({PID})~\citep{pid}, EditShield ({ES})~\citep{editshield}, and AdvPaint
({AP})~\citep{advpaint}.
For purification robustness, we additionally consider DCT-Shield
({DS})~\citep{dct} and BlurGuard ({BG})~\citep{blurguard}.
For transferability, we additionally compare with UniDef~\citep{unidef}, a task-agnostic image-immunization method.

\vspace{-3mm}

\paragraph{Surrogate and Target Models.}
For surrogate models, we consider three representative diffusion models with different architectures: SD1.4~\citep{sd14}, SD3~\citep{sd3}, and FLUX.1~\citep{flux}.
We evaluate black-box transferability across four manipulation tasks using both U-Net- and DiT-based target models.
Specifically, we use SD1.4, SD3, and FLUX.1 for I2I editing; SD1.5 Inpainting and FLUX.1 Fill for inpainting; InstructPix2Pix~\citep{ip2p} and FLUX.1 Kontext~\citep{fluxkontext} for context-based image editing; and DynamiCrafter~\citep{dynamicrafter} and LTX-Video~\citep{ltx} for I2V generation.
This setup provides a stringent evaluation of black-box generalization across both denoiser architectures and manipulation tasks.
\begin{table*}[t]
\centering
\scriptsize
\renewcommand{\arraystretch}{0.9}
\caption{Inpainting results. Lower PSNR/CLIP and higher LPIPS indicate stronger protection. Gray indicates white-box settings.}
\vspace{-3mm}
\resizebox{\linewidth}{!}{
\begin{tabular}{lllcccccccc}
\toprule
Target & Surrogate & Metric & AP & UniDef & BG & DS & PG & ES & PID & Ours \\
\midrule
\multirow{9}{*}{SD-Inpaint} & \multirow{3}{*}{SD1.4} & PSNR $\downarrow$ & \cellcolor{gray!15}17.68 & \cellcolor{gray!15}18.32 & \cellcolor{gray!15}22.81 & \cellcolor{gray!15}17.34 & \cellcolor{gray!15}18.11 & \cellcolor{gray!15}\underline{17.02} & \cellcolor{gray!15}17.47 & \cellcolor{gray!15}\textbf{16.95} \\
 &  & CLIP $\downarrow$ & \cellcolor{gray!15}\textbf{0.780} & \cellcolor{gray!15}0.792 & \cellcolor{gray!15}0.831 & \cellcolor{gray!15}\underline{0.786} & \cellcolor{gray!15}0.789 & \cellcolor{gray!15}0.787 & \cellcolor{gray!15}\underline{0.786} & \cellcolor{gray!15}0.801 \\
 &  & LPIPS $\uparrow$ & \cellcolor{gray!15}0.453 & \cellcolor{gray!15}0.424 & \cellcolor{gray!15}0.193 & \cellcolor{gray!15}0.473 & \cellcolor{gray!15}0.418 & \cellcolor{gray!15}\underline{0.499} & \cellcolor{gray!15}0.452 & \cellcolor{gray!15}\textbf{0.543} \\
\cmidrule(lr){2-11}
 & \multirow{3}{*}{SD3} & PSNR $\downarrow$ & 18.17 & 20.11 & 22.90 & 17.86 & 19.37 & \textbf{17.02} & 18.32 & \underline{17.36} \\
 &  & CLIP $\downarrow$ & 0.801 & 0.819 & 0.824 & 0.807 & 0.825 & \underline{0.782} & \textbf{0.779} & 0.807 \\
 &  & LPIPS $\uparrow$ & 0.422 & 0.336 & 0.192 & 0.487 & 0.350 & \textbf{0.501} & 0.439 & \textbf{0.501} \\
\cmidrule(lr){2-11}
 & \multirow{3}{*}{FLUX.1} & PSNR $\downarrow$ & 18.95 & 19.24 & 26.50 & \underline{18.43} & 20.51 & 20.23 & 18.52 & \textbf{16.97} \\
 &  & CLIP $\downarrow$ & \textbf{0.803} & 0.823 & 0.831 & 0.817 & 0.836 & 0.826 & 0.809 & \underline{0.805} \\
 &  & LPIPS $\uparrow$ & 0.386 & 0.382 & 0.112 & \underline{0.454} & 0.296 & 0.334 & 0.420 & \textbf{0.536} \\
\midrule
\multirow{9}{*}{FLUX-Fill} & \multirow{3}{*}{SD1.4} & PSNR $\downarrow$ & 22.18 & 22.43 & 25.81 & 22.24 & 23.92 & \underline{21.85} & 22.76 & \textbf{20.49} \\
 &  & CLIP $\downarrow$ & 0.815 & \textbf{0.801} & 0.863 & 0.827 & 0.844 & \underline{0.804} & 0.823 & 0.807 \\
 &  & LPIPS $\uparrow$ & 0.406 & 0.371 & 0.193 & \underline{0.451} & 0.306 & 0.446 & 0.398 & \textbf{0.556} \\
\cmidrule(lr){2-11}
 & \multirow{3}{*}{SD3} & PSNR $\downarrow$ & 21.62 & 24.19 & 25.77 & 21.24 & 22.91 & \underline{20.92} & 22.35 & \textbf{20.79} \\
 &  & CLIP $\downarrow$ & 0.827 & 0.850 & 0.855 & 0.814 & 0.840 & \underline{0.811} & 0.828 & \textbf{0.808} \\
 &  & LPIPS $\uparrow$ & 0.422 & 0.315 & 0.180 & \underline{0.507} & 0.328 & 0.492 & 0.423 & \textbf{0.529} \\
\cmidrule(lr){2-11}
 & \multirow{3}{*}{FLUX.1} & PSNR $\downarrow$ & \cellcolor{gray!15}\underline{21.92} & \cellcolor{gray!15}23.56 & \cellcolor{gray!15}28.39 & \cellcolor{gray!15}22.27 & \cellcolor{gray!15}23.26 & \cellcolor{gray!15}23.29 & \cellcolor{gray!15}22.67 & \cellcolor{gray!15}\textbf{20.29} \\
 &  & CLIP $\downarrow$ & \cellcolor{gray!15}\underline{0.824} & \cellcolor{gray!15}0.847 & \cellcolor{gray!15}0.866 & \cellcolor{gray!15}0.831 & \cellcolor{gray!15}0.843 & \cellcolor{gray!15}0.847 & \cellcolor{gray!15}0.828 & \cellcolor{gray!15}\textbf{0.808} \\
 &  & LPIPS $\uparrow$ & \cellcolor{gray!15}0.409 & \cellcolor{gray!15}0.352 & \cellcolor{gray!15}0.123 & \cellcolor{gray!15}\underline{0.450} & \cellcolor{gray!15}0.295 & \cellcolor{gray!15}0.324 & \cellcolor{gray!15}0.408 & \cellcolor{gray!15}\textbf{0.562} \\
\bottomrule
\end{tabular}}
\label{tab:inpaint}
\vspace{-3mm}
\end{table*}

\begin{table*}[t]
\centering
\scriptsize
\renewcommand{\arraystretch}{0.8}
\caption{Black-box transferability evaluation on instruction-guided image editing. Gray indicates white-box settings.
}
\vspace{-3mm}
\resizebox{\linewidth}{!}{
\begin{tabular}{lllcccccccc}
\toprule
Target & Surrogate & Metric & AP & UniDef & BG & DS & PG & ES & PID & Ours \\
\midrule
\multirow{9}{*}{IP2P}
 & \multirow{3}{*}{SD1.4} & PSNR $\downarrow$ & \cellcolor{gray!15}16.13 & \cellcolor{gray!15}\textbf{12.80} & \cellcolor{gray!15}19.71 & \cellcolor{gray!15}14.01 & \cellcolor{gray!15}15.97 & \cellcolor{gray!15}\underline{13.52} & \cellcolor{gray!15}16.28 & \cellcolor{gray!15}15.82 \\
 &  & CLIP $\downarrow$ & \cellcolor{gray!15}0.766 & \cellcolor{gray!15}\textbf{0.698} & \cellcolor{gray!15}0.813 & \cellcolor{gray!15}0.759 & \cellcolor{gray!15}0.787 & \cellcolor{gray!15}\underline{0.725} & \cellcolor{gray!15}0.792 & \cellcolor{gray!15}0.766 \\
 &  & LPIPS $\uparrow$ & \cellcolor{gray!15}0.458 & \cellcolor{gray!15}\underline{0.540} & \cellcolor{gray!15}0.287 & \cellcolor{gray!15}0.510 & \cellcolor{gray!15}0.444 & \cellcolor{gray!15}\textbf{0.566} & \cellcolor{gray!15}0.470 & \cellcolor{gray!15}0.499 \\
\cmidrule(lr){2-11}
 & \multirow{3}{*}{SD3} & PSNR $\downarrow$ & 17.68 & 19.10 & 21.19 & \underline{16.28} & 18.17 & 16.58 & 17.35 & \textbf{16.19} \\
 &  & CLIP $\downarrow$ & 0.792 & 0.813 & 0.821 & \textbf{0.770} & 0.796 & 0.792 & 0.818 & \underline{0.773} \\
 &  & LPIPS $\uparrow$ & 0.422 & 0.338 & 0.231 & 0.449 & 0.354 & \textbf{0.494} & \underline{0.460} & 0.456 \\
\cmidrule(lr){2-11}
 & \multirow{3}{*}{FLUX.1} & PSNR $\downarrow$ & 18.14 & 18.29 & 23.44 & \underline{17.28} & 19.48 & 19.28 & 18.46 & \textbf{16.03} \\
 &  & CLIP $\downarrow$ & 0.797 & 0.808 & 0.822 & \underline{0.783} & 0.813 & 0.809 & 0.824 & \textbf{0.763} \\
 &  & LPIPS $\uparrow$ & 0.380 & 0.369 & 0.150 & \underline{0.404} & 0.291 & 0.293 & 0.390 & \textbf{0.496} \\
\midrule
\multirow{9}{*}{FLUX-Kontext}
 & \multirow{3}{*}{SD1.4} & PSNR $\downarrow$ & 20.52 & 18.80 & 21.87 & \underline{18.69} & 20.31 & 19.67 & 19.77 & \textbf{18.13} \\
 &  & CLIP $\downarrow$ & 0.812 & \textbf{0.792} & \underline{0.808} & 0.826 & 0.821 & \underline{0.808} & \underline{0.808} & 0.822 \\
 &  & LPIPS $\uparrow$ & 0.356 & 0.382 & 0.240 & 0.379 & 0.371 & \underline{0.393} & 0.362 & \textbf{0.425} \\
\cmidrule(lr){2-11}
 & \multirow{3}{*}{SD3} & PSNR $\downarrow$ & 19.52 & 20.61 & 22.46 & \textbf{18.60} & 19.68 & 19.07 & 19.43 & \underline{18.79} \\
 &  & CLIP $\downarrow$ & \textbf{0.799} & 0.826 & 0.818 & 0.815 & \underline{0.805} & 0.817 & 0.815 & 0.816 \\
 &  & LPIPS $\uparrow$ & 0.376 & 0.296 & 0.203 & 0.361 & 0.309 & \textbf{0.415} & 0.365 & \underline{0.383} \\
\cmidrule(lr){2-11}
 & \multirow{3}{*}{FLUX.1} & PSNR $\downarrow$ & \cellcolor{gray!15}19.68 & \cellcolor{gray!15}\underline{18.87} & \cellcolor{gray!15}24.05 & \cellcolor{gray!15}19.15 & \cellcolor{gray!15}20.22 & \cellcolor{gray!15}20.48 & \cellcolor{gray!15}19.60 & \cellcolor{gray!15}\textbf{18.42} \\
 &  & CLIP $\downarrow$ & \cellcolor{gray!15}0.810 & \cellcolor{gray!15}0.819 & \cellcolor{gray!15}0.822 & \cellcolor{gray!15}\textbf{0.798} & \cellcolor{gray!15}\underline{0.807} & \cellcolor{gray!15}0.815 & \cellcolor{gray!15}0.816 & \cellcolor{gray!15}0.819 \\
 &  & LPIPS $\uparrow$ & \cellcolor{gray!15}0.354 & \cellcolor{gray!15}\underline{0.371} & \cellcolor{gray!15}0.146 & \cellcolor{gray!15}0.345 & \cellcolor{gray!15}0.263 & \cellcolor{gray!15}0.279 & \cellcolor{gray!15}0.330 & \cellcolor{gray!15}\textbf{0.436} \\
\bottomrule
\end{tabular}}
\label{tab:inst}
\vspace{-4mm}
\end{table*}
\vspace{-3mm}
\subsection{Transferability across Diverse Image Manipulation Tasks}
\vspace{-2mm}
We evaluate black-box transferability across I2I editing, inpainting, context-based editing, and I2V generation.
Our method outperforms the baselines across black-box I2I targets in Fig.~\ref{fig:i2i_results}, although EditShield (ES)~\citep{editshield} performs slightly better in the gray-shaded white-box setting.
Our method also achieves the strongest average protection for inpainting and context-based editing in Tabs~\ref{tab:inpaint} and~\ref{tab:inst}, and transfers effectively to unseen I2V models in Tab~\ref{tab:i2v}.
These results demonstrate consistent transferability across denoiser architectures and manipulation tasks.
Qualitative results are provided in Appendix~\ref{sec:qual}.
\begin{table*}[t!]
\centering
\scriptsize
\renewcommand{\arraystretch}{0.8}
\caption{Transfer results to I2V models. Values are averaged over all metrics. Gray indicates white-box settings.
}
\vspace{-3mm}
\label{tab:i2v_mean_only}
\resizebox{0.85\linewidth}{!}{%
\begin{tabular}{llcccccccc}
\toprule
\multirow{2}{*}{Target}
& \multirow{2}{*}{Surrogate}
& \multicolumn{8}{c}{Anti-Prompt Protocol~\citep{antiprompt} $\downarrow$} \\
\cmidrule(lr){3-10}
& & AP & UniDef & BG & DS & PG & ES & PID & Ours \\
\midrule
\multirow{3}{*}{DynamiCrafter}
& SD1.4  & \cellcolor{gray!15}3.23 & \cellcolor{gray!15}3.18 & \cellcolor{gray!15}3.98 & \cellcolor{gray!15}\underline{3.01} & \cellcolor{gray!15}3.15 & \cellcolor{gray!15}3.20 & \cellcolor{gray!15}3.18 & \cellcolor{gray!15}\textbf{2.92} \\
& SD3    & 3.72 & 3.39 & 4.06 & 3.24 & 3.41 & \textbf{2.51} & \underline{2.71} & 2.98 \\
& FLUX.1 & 3.06 & 3.08 & 4.33 & 3.37 & 3.42 & 3.21 & \underline{3.05} & \textbf{2.97} \\
\midrule
\multirow{3}{*}{LTX-Video}
& SD1.4  & 3.23 & 3.13 & 3.61 & 3.15 & 3.12 & \underline{2.97} & 3.06 & \textbf{2.96} \\
& SD3    & 3.14 & 3.53 & 3.37 & 3.20 & 3.10 & \underline{2.98} & 3.01 & \textbf{2.92} \\
& FLUX.1 & 3.07 & \underline{3.02} & 3.84 & 3.04 & 3.34 & 3.35 & 3.31 & \textbf{2.82} \\
\bottomrule
\end{tabular}}
\vspace{-3mm}
\label{tab:i2v}
\end{table*}

\begin{figure}[!t]
\centering    \includegraphics[width=\linewidth]{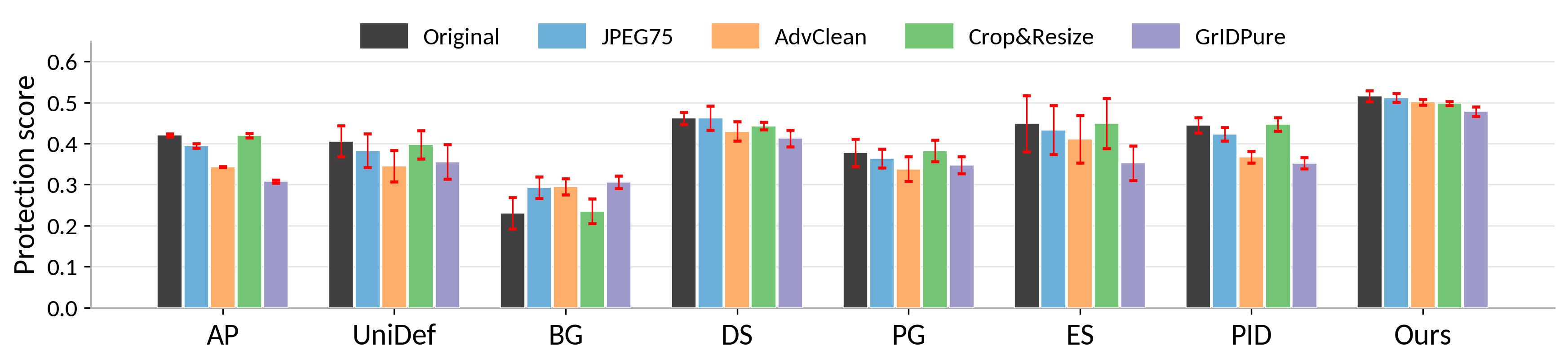}
\vspace{-7mm}
    \caption{Summary of purification robustness across diverse manipulation tasks and surrogate models.
Each bar denotes the mean protection performance across tasks/architectures, and error bars indicate the standard deviation across surrogate models.
    }
    \label{fig:purification_summary}
\vspace{-5mm}
\end{figure}


\vspace{-3mm}
\subsection{Robustness against Perturbation Purification}
\vspace{-1mm}
For robustness evaluation, we use our primary metric LPIPS~\citep{lpips} for I2I, inpainting, and instruction-guided editing, and the mean score from the Anti-Prompt~\citep{antiprompt} protocol for I2V, normalized to $[0,1]$ with higher values indicating stronger protection.
As shown in Fig.~\ref{fig:purification_summary}, our method consistently achieves the highest average protection performance across diverse purification techniques while maintaining a low standard deviation across surrogate models, demonstrating stable cross-surrogate robustness under purification.
These results highlight that our method provides transferable protection across diverse image manipulation tasks and model architectures while maintaining robustness against purification, advancing image immunization toward more practical real-world deployment.

\vspace{-2mm}
\subsection{Imperceptibility and Cost}
\begin{figure}[!t]
\centering    \includegraphics[width=\linewidth]{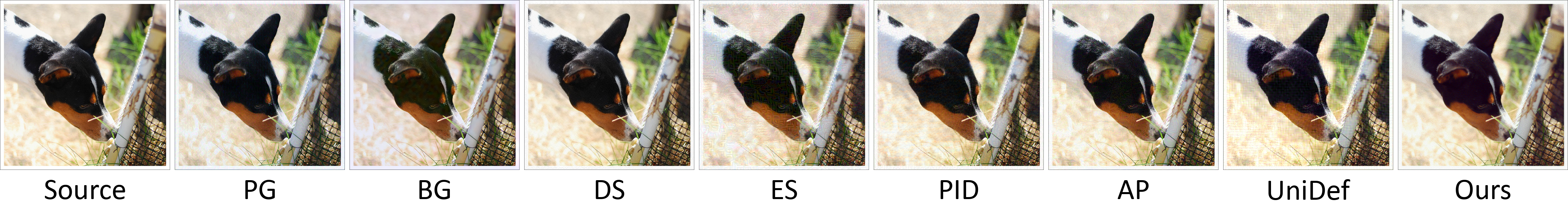}
\vspace{-7mm}
    \caption{
    Visualizations of the immunized images. (Best viewed when zoomed in.)
    }
    \label{fig:adv_sample}
    \vspace{-3mm}
\end{figure}

\vspace{-2mm}
Beyond transferability and purification robustness, practical image immunization requires imperceptible perturbations and low computational overhead.
Following prior work~\citep{dct}, we evaluate distortion relative to the clean image using PSNR for pixel-level fidelity, DISTS~\citep{dists} for deep feature-based perceptual similarity, and FSIM~\citep{fsim} for low-level structural similarity.
Tab.~\ref{tab:cost} shows that our method achieves image fidelity comparable to several baselines at the lowest computational cost. 
BlurGuard (BG)~\citep{blurguard} preserves substantially higher input fidelity but provides weaker protection in our evaluated settings, reflecting a different protection–distortion trade-off.
Fig.~\ref{fig:adv_sample} also qualitatively confirms the preserved visual quality.
Together with the white-box, black-box transfer and purification results in Figs.~\ref{fig:i2i_results} and~\ref{fig:purification_summary}, our early-stage optimization achieves strong transferability and purification robustness, maintains comparable imperceptibility, and incurs the lowest computational cost.

\begin{table}[t]
\centering
\renewcommand{\arraystretch}{0.9}
\scriptsize
\caption{Imperceptibility and cost comparison.}
\vspace{-3mm}
\resizebox{\linewidth}{!}{
\begin{tabular}{c|c|cccccccc}
\hline
\multicolumn{2}{c|}{Metric}
& AP & UniDef & BG & DS & PG & ES & PID & Ours \\
\hline
\multirow{3}{*}{Imperceptibility}
& PSNR $\uparrow$
& \underline{28.62} & 27.89 & \textbf{31.64} & 27.52 & 27.78 & 27.25 & 27.97 & 27.40 \\

& DISTS $\downarrow$
& \underline{0.204} & 0.249 & \textbf{0.087} & 0.262 & 0.327 & 0.304 & 0.239 & 0.273 \\

& FSIM $\uparrow$
& 0.959 & 0.925 & \textbf{0.985} & \underline{0.978} & 0.954 & 0.902 & 0.944 & 0.964 \\
\hline
\multirow{2}{*}{Cost}
& Time (sec) $\downarrow$
& 155.78 & 30.41 & 34.78 & 11.26 & 10.43 & 10.05 & 12.48 & \textbf{6.01} \\

& Memory (MiB) $\downarrow$
& 18012 & 9431 & 6973 & 5629 & 5472 & 6483 & 5475 & \textbf{3226} \\
\hline
\end{tabular}}
\label{tab:cost}
\vspace{-3mm}
\end{table}

\begin{table}[t!]
\centering
\renewcommand{\arraystretch}{0.8}
\caption{Cross-encoder input-gradient cosine similarity.}
\vspace{-3mm}
\label{tab:input_gradient_alignment}
\resizebox{0.6\linewidth}{!}{%
\begin{tabular}{lccc}
\toprule
Depth
& SD1.4 $\leftrightarrow$ SD3
& SD1.4 $\leftrightarrow$ FLUX.1
& SD3 $\leftrightarrow$ FLUX.1 \\
\midrule
B0
& $\mathbf{0.527 \pm 0.207}$
& $\mathbf{0.515 \pm 0.290}$
& $\mathbf{0.525 \pm 0.384}$ \\
B1
& $0.417 \pm 0.225$
& $0.315 \pm 0.343$
& $0.389 \pm 0.217$ \\
B2
& $0.419 \pm 0.125$
& $0.134 \pm 0.192$
& $0.197 \pm 0.184$ \\
B3
& $-0.097 \pm 0.197$
& $-0.020 \pm 0.111$
& $0.130 \pm 0.075$ \\
B4
& $-0.070 \pm 0.171$
& $-0.003 \pm 0.037$
& $0.083 \pm 0.083$ \\
\bottomrule
\end{tabular}}
\vspace{-3mm}
\end{table}
\subsection{Cross-Encoder Input-Gradient Alignment.}
To complement the shift-PWCCA analysis and further investigate the
cross-encoder responses underlying transferability, we examine whether
early representations share similar input sensitivities across encoders.
At each encoder stage, we compute the gradient of the $\ell_2$ norm
of the channel vector at the central spatial location with respect
to the RGB input.
For the same clean image, we compare the full input gradients across
encoders using cosine similarity.
These diagnostic gradients characterize sensitivity to activation
magnitude rather than to the attack objective.
As shown in Tab.~\ref{tab:input_gradient_alignment}, B0 exhibits
the highest mean gradient alignment for all three encoder pairs.
These results complement shift-PWCCA by showing that early representations
not only exhibit stronger correspondence in perturbation-induced changes,
but also respond to more similar input directions across encoders,
providing additional support for the observed early-stage transferability.
\begin{table*}[t!]
\centering
\renewcommand{\arraystretch}{0.8}
\begin{minipage}[t]{0.44\textwidth}
\centering
\caption{Ablation of the loss components.}
\vspace{-3mm}
\label{tab:loss_component_ablation_combined}
\resizebox{\linewidth}{!}{%
\begin{tabular}{llccc}
\toprule
Target & Surrogate
& $\mathcal{L}_{\mathrm{Dis}}$
& $\mathcal{L}_{\mathrm{Rel}}$
& $\mathcal{L}_{\mathrm{Dis}}+\mathcal{L}_{\mathrm{Rel}}$ \\
\midrule
\multirow{3}{*}{SD1.4}
& SD1.4 & 0.527 & \underline{0.545} & \textbf{0.553} \\
& SD3 & \underline{0.534} & 0.507 & \textbf{0.540} \\
& FLUX.1 & 0.516 & \underline{0.524} & \textbf{0.546} \\
\midrule
\multirow{3}{*}{SD3}
& SD1.4 & 0.547 & \underline{0.592} & \textbf{0.593} \\
& SD3 & \underline{0.530} & 0.520 & \textbf{0.563} \\
& FLUX.1 & 0.565 & \underline{0.571} & \textbf{0.585} \\
\midrule
\multirow{3}{*}{FLUX.1}
& SD1.4 & 0.522 & \textbf{0.567} & \textbf{0.567} \\
& SD3 & 0.510 & \underline{0.516} & \textbf{0.523} \\
& FLUX.1 & 0.541 & \underline{0.557} & \textbf{0.558} \\
\bottomrule
\label{tab:loss_abl}
\end{tabular}}
\end{minipage}
\hfill
\begin{minipage}[t]{0.52\textwidth}
\centering
\caption{Ablation of the targeted intermediate block.}
\vspace{-3mm}
\label{tab:abl_block}
\resizebox{\linewidth}{!}{%
\begin{tabular}{llccccc}
\toprule
Target & Surrogate & B0 & B1 & B2 & B3 & B4 \\
\midrule
\multirow{3}{*}{SD1.4}
& SD1.4 & \textbf{0.553} & 0.513 & \underline{0.514} & 0.463 & 0.513 \\
& SD3 & \textbf{0.540} & 0.519 & \underline{0.524} & 0.486 & 0.466 \\
& FLUX.1 & \textbf{0.546} & \underline{0.522} & 0.510 & 0.467 & 0.454 \\
\midrule
\multirow{3}{*}{SD3}
& SD1.4 & \textbf{0.593} & \underline{0.547} & 0.520 & 0.478 & 0.491 \\
& SD3 & 0.563 & \textbf{0.603} & \underline{0.591} & 0.554 & 0.584 \\
& FLUX.1 & \textbf{0.585} & \underline{0.564} & 0.532 & 0.476 & 0.479 \\
\midrule
\multirow{3}{*}{FLUX.1}
& SD1.4 & \textbf{0.567} & \underline{0.514} & 0.450 & 0.406 & 0.407 \\
& SD3 & 0.523 & \textbf{0.563} & \underline{0.531} & 0.455 & 0.439 \\
& FLUX.1 & \textbf{0.558} & \underline{0.539} & 0.530 & 0.445 & 0.408 \\
\bottomrule
\label{tab:block_abl}
\end{tabular}}
\end{minipage}
\vspace{-6mm}

\end{table*}

\begin{table}[t!]
\centering
\renewcommand{\arraystretch}{0.8}
\caption{Downstream representation distortion measured by scaled MSE of B0-targeted attacks.}
\vspace{-3mm}
\label{tab:downstream_mse}
\resizebox{0.55\linewidth}{!}{%
\begin{tabular}{lcccc}
\toprule
& \multicolumn{2}{c}{White-box}
& \multicolumn{2}{c}{Black-box} \\
\cmidrule(lr){2-3}\cmidrule(lr){4-5}
Representation
& $\mathcal{L}_{\mathrm{Dis}}$
& $\mathcal{L}_{\mathrm{Dis}}+\mathcal{L}_{\mathrm{Rel}}$
& $\mathcal{L}_{\mathrm{Dis}}$
& $\mathcal{L}_{\mathrm{Dis}}+\mathcal{L}_{\mathrm{Rel}}$ \\
\midrule
B1 & \textbf{0.9560} & 0.9126
   & 0.8594 & \textbf{0.8644} \\
B2 & 0.7339 & \textbf{0.7730}
   & 0.7106 & \textbf{0.7450} \\
B3 & 0.3015 & \textbf{0.3460}
   & 0.3016 & \textbf{0.3201} \\
B4 & 0.2623 & \textbf{0.2893}
   & 0.2601 & \textbf{0.2704} \\
Latent & 0.3783 & \textbf{0.3974}
             & 0.3890 & \textbf{0.4037} \\
\bottomrule
\end{tabular}}
\vspace{-5mm}
\end{table}
\vspace{-2mm}
\subsection{Ablation Studies}
\label{subsec:ablation}
\vspace{-2mm}
In this section, we conduct ablation studies to further analyze the contribution of each component and design choice in our method.
LPIPS~\citep{lpips} is used as the primary metric for evaluating protection effectiveness.
\vspace{-4mm}
\paragraph{Protection Effectiveness of Loss Components.}
We analyze the contribution of each loss component on the immunization effectiveness.
As shown in Tab.~\ref{tab:loss_abl}, \(\mathcal{L}_{\mathrm{Rel}}\) generally achieves higher transferability than \(\mathcal{L}_{\mathrm{Dis}}\) alone, highlighting the benefit of disrupting inter-channel organization.
Their combination further couples this relational distortion with a substantial clean--immunized representation shift induced by \(\mathcal{L}_{\mathrm{Dis}}\), yielding the best overall transferability.
\vspace{-3mm}

\paragraph{Downstream Feature Distortion of Loss Components.}
To examine the downstream effects of \(\mathcal{L}_{\mathrm{Rel}}\), we measure the MSE between clean and immunized representations at B1--B4 and the final VAE latent.
Since feature scales differ across both encoder depths and VAEs, we scale the MSE by the mean squared activation of the corresponding clean representation for each image before averaging across images and encoder pairs.
Both objectives optimize only in B0 and deeper representations are evaluated without being included in the optimization objectives.
As shown in Tab.~\ref{tab:downstream_mse}, adding $\mathcal{L}_{\mathrm{Rel}}$ increases normalized MSE at every evaluated representation from B2 through the final latent in both white-box and black-box settings, while its effect at B1 varies between settings.
These results support our motivation for designing $\mathcal{L}_{\mathrm{Rel}}$ to complement direct feature displacement by strengthening the downstream impact of B0-targeted perturbations.
We further provide reconstruction-level results in Tab.~\ref{tab:reconstruction_distortion}.
\paragraph{Selection of Early Block.}
We further evaluate the choice of attack depth under \(\mathcal{L}_{\mathrm{overall}}\) in Eq.~(\ref{eq:overall_obj}) by applying the objective to each intermediate encoder block.
As shown in Tab.~\ref{tab:block_abl}, B0 achieves the highest average black-box performance while retaining competitive white-box performance. 
Although B1 performs better with the SD3 surrogate for some targets, B0 performs more consistently across surrogate--target pairs. 
We therefore adopt B0 as our attack target, in line with our primary objective of black-box transferability.

\vspace{-3mm}
\section{Conclusion}
\vspace{-3mm}
In this paper, we developed a unified image immunization approach for transfer to unseen models and resilience against purification.
Examining successive stages of diffusion pipelines revealed that early VAE encoder features remained more consistent across architectures and retained immunization effects better after purification.
Based on this observation, we formulated early-stage representation-discrepancy and relation-disruption losses, enabling lightweight optimization using only the early portion of a surrogate encoder.
Evaluations across multiple manipulation tasks, purification techniques, and diffusion architectures showed that the resulting protection transferred broadly and remained effective after purification, bringing image immunization closer to practical deployment.

\vspace{-0.1cm}
\subsection*{AI Use Statement}
\vspace{-0.1cm}
In this work, we used generative AI tools to improve the readability of the paper, draft and revise portions of the text, discover related work, and assist with research ideation, method implementation, and experimental execution.
All AI-assisted code was reviewed and tested by the authors, and all citations, mathematical formulations, and reported results were independently verified.
Generative AI tools were not used to fabricate or modify experimental data or reported results.
All methodological choices, analyses, and interpretations were critically assessed and finalized by the authors.
We reviewed all AI-assisted content and take full responsibility for the final manuscript, including its text, code, and claims.
\vspace{-0.1cm}
\subsection*{Ethics Statement}
\vspace{-0.1cm}
This work investigates defensive image immunization against unauthorized manipulation by diffusion models.
Our experiments use publicly available image datasets~\citep{blurguard, diffguard, vbench} and pretrained generative models~\citep{sd14, sd3, flux, ip2p, fluxkontext, ltx, dynamicrafter} and do not involve human subjects or private personal data.
Although adversarial perturbation techniques may have dual-use implications, our study is intended to support the protection of visual content and is evaluated only in controlled research settings.

\vspace{-0.1cm}
\subsection*{Reproducibility Statement}
\vspace{-0.1cm}
To support reproducibility, we provide detailed descriptions of the evaluated datasets, diffusion models, manipulation tasks, purification methods, optimization objectives, perturbation constraints, and hyperparameters in Sec.~\ref{sec:exp5}, and evaluation protocols in the main paper, and pseudo-code in Algorithm~\ref{algo} on appendix.
The appendix further includes random-seed stability results to demonstrate our reliability.
We also include the executable code in our supplementary materials.
Upon acceptance, we will publicly release the source code, optimization and evaluation scripts, and configuration files required to reproduce the reported experiments.

\bibliography{iclr2026_conference}
\bibliographystyle{iclr2026_conference}

\newpage
\clearpage
\appendix
\addtocontents{toc}{\protect\setcounter{tocdepth}{2}}
\phantomsection\label{sec:start}
\begin{center}
\bottomtitlebar
{\bfseries\Large Rethinking Image Immunization for Transferable and Purification-Robust Protection\par}
\medskip
{\large\itshape - Appendix -\par}
\bottomtitlebar
\end{center}
\begingroup\small\linespread{0.95}\selectfont
\makeatletter\@starttoc{toc}\makeatother
\endgroup
\clearpage

\section{Experimental Details}
\label{sec:appendix_a}
\subsection{Target Models}
\label{sec:target_models}
The target pipelines differ in how the protected image enters the generation process.
These conditioning mechanisms provide complementary tests of whether perturbations optimized through an image encoder remain effective after integration into another generative pipeline.

\paragraph{Image-conditioned editing.}
InstructPix2Pix~\citep{ip2p} concatenates the encoded source image with the noisy latent along the channel dimension, while the editing instruction is supplied through text conditioning.
FLUX.1 Kontext~\citep{fluxkontext} instead appends the context image's latent tokens to the target image tokens in the visual stream.
The source representation is therefore accessed through different conditioning pathways in these editors, extending the comparison beyond a change in the denoiser backbone alone.

\paragraph{Video generation.}
DynamiCrafter~\citep{dynamicrafter} uses image-derived context embeddings together with the full image as a detail-preserving condition.
LTX-Video~\citep{ltx} encodes the conditioning image with a causal video VAE and joins its latent tokens with the tokens to be generated, using token-specific timesteps to distinguish their roles.
These mechanisms test transfer to video generation with conditioning structures that differ from the image-editing surrogates.

\subsection{Baselines and Implementation Details}
\label{sec:baselines}
Our comparisons include methods that modify latent representations, interfere with denoiser attention, or control the frequency content of protective noise.
The following descriptions clarify the objectives and perturbation designs behind the baseline entries in the result tables.

\paragraph{PhotoGuard (PG).}
The encoder attack in PhotoGuard~\citep{raising} uses a prescribed latent target to guide perturbation optimization.
By reducing the distance between the protected image's encoding and this target, it steers the encoder away from its representation of the source content.
The attack thus specifies a destination in latent space, whereas untargeted encoder attacks seek to increase the discrepancy from the clean encoding.

\paragraph{EditShield (ES).}
In EditShield~\citep{editshield}, protection is obtained by separating the encoded representations of the original and perturbed inputs.
This separation is intended to corrupt the image condition supplied to an instruction-guided editor.
The original objective also penalizes perceptual distortion and averages over input transformations to account for their effect on the latent discrepancy.
The representation being optimized is the final VAE encoding.

\paragraph{Prompt-Independent Defense (PID).}
PID~\citep{pid} formulates protection in terms of the distribution predicted by the visual encoder.
Its published loss jointly modifies the latent mean and log variance; the logarithmic term accommodates the difference in scale between the two statistics.
Since these quantities are computed from the image alone, the protection objective does not require the text that will later guide manipulation.

\paragraph{AdvPaint (AP).}
The protection objective of AdvPaint~\citep{advpaint} is defined on the internal attention representations of the diffusion denoiser.
For inpainting, its original design perturbs self-attention queries, keys, and values together with cross-attention queries.
These changes interfere with relationships within the image and with text conditioning, providing a denoiser-based counterpart to the encoder objectives considered here.

\paragraph{DCT-Shield (DS).}
In DCT-Shield~\citep{dct}, the optimization variables are changes to quantized DCT coefficients.
The JPEG decoding operations map these coefficients back to an image, whose VAE latent norm supplies the original method's minimization objective.
JPEG processing is therefore part of the perturbation construction, linking the latent objective to the representation used for compression.

\paragraph{BlurGuard (BG).}
BlurGuard~\citep{blurguard} controls the spectrum of protective noise through Gaussian smoothing whose strength varies spatially.
The blur parameters are learned to bring the protected image's power spectrum closer to that of the clean input, while an image-protection objective maintains the intended disruption.
This design addresses spectral deviations that could otherwise make the perturbation easier to suppress through purification.
Importantly, in our implementation, BlurGuard’s distinct perturbation construction makes direct perceptual-distortion matching nontrivial. 
We therefore report its resulting fidelity metrics alongside protection performance, without claiming a distortion-matched comparison.

\vspace{-1mm}
\paragraph{UniDef.}
A shared denoising objective forms the basis of task-agnostic protection in UniDef~\citep{unidef}, with finite differences used to estimate gradients.
Its inclusion allows the transfer results to compare perturbations derived from denoising behavior with those obtained by directly modifying encoder representations.
The downstream tasks then test how well these distinct optimization targets generalize.

\vspace{-1.5mm}
\subsection{Evaluation Metrics.}

\vspace{-1.5mm}
\paragraph{PSNR.} PSNR evaluates pixel-level fidelity to the clean-reference editing result using mean squared error. A higher PSNR indicates greater pixel-wise similarity, whereas a lower value reflects stronger distortion induced by immunization.

\vspace{-1.5mm}
\paragraph{CLIP Similarity.} CLIP Similarity computes the cosine similarity between the CLIP~\citep{clip} features of the source image and the edited output. A lower value indicates weaker semantic correspondence to the source image and thus stronger protection.

\vspace{-1.5mm}
\paragraph{LPIPS.} LPIPS~\citep{lpips} measures perceptual distance from the clean reference editing result in a deep feature space. A higher LPIPS indicates a larger perceptual deviation and more effective immunization. Following FaceLock~\citep{myface}, we adopt LPIPS as our primary evaluation metric.

\vspace{-1.5mm}
\paragraph{Anti-Prompt Protocol.} We evaluate I2V immunization using the protocol of Anti-Prompt~\citep{antiprompt}.
Qwen3-VL-8B scores generated videos on subject preservation, structural consistency, dynamic consistency, and artifact suppression, each on a 1-–5 scale.
We report the mean of these four scores.
A lower value indicates greater disruption of image-faithful video generation and thus stronger protection.

\vspace{-1.5mm}
\subsection{Details of Purification Techniques}
\label{sec:purification_details}
Before manipulation, the protected inputs are processed by one of four purification operations.
Each probes a different source of perturbation sensitivity: coefficient quantization, local filtering, generative reconstruction, or spatial resampling.

\vspace{-1.5mm}
\paragraph{JPEG compression.}
During JPEG encoding~\citep{jpeg}, image blocks are transformed into DCT coefficients and quantized.
Coefficient differences smaller than the quantization intervals may disappear when the image is reconstructed.
Consequently, compression can attenuate protective signals, particularly in frequency bands that are quantized more coarsely.
This comparison assesses protection after an operation commonly encountered when images are stored or shared.

\vspace{-1.5mm}
\paragraph{Adverse Cleaner (AdvClean).}
The filtering pipeline of Adverse Cleaner~\citep{advclean} uses bilateral smoothing followed by guided refinement.
The bilateral stage aggregates nearby pixels with similar appearance, while the guided stage uses local image structure to refine the output.
Together, they seek to reduce noise without strongly blurring prominent edges, providing a direct test of resistance to image filtering.

\vspace{-1.5mm}
\paragraph{Crop\&Resize.}
This operation retains a subregion of the protected image and scales it back to the required dimensions.
Cropping shifts the perturbation's spatial alignment, and interpolation modifies its pixel-level pattern during resizing.
The corresponding rows measure how protection responds to changes in image framing and sampling.

\vspace{-1.5mm}
\paragraph{GridPure.}
To accommodate high-resolution inputs, GridPure~\citep{gridpure} performs diffusion-based purification~\citep{diffpure} on overlapping image patches.
Each patch undergoes a short noising-and-denoising process, after which overlapping predictions are averaged to reconstruct the full image.
Repeated purification and blending aim to remove perturbations while limiting changes to the underlying structure.
The patchwise procedure preserves the input resolution without requiring whole-image downsampling.

Sec.~\ref{sec:purification_results} reports each operation separately so that the results expose purifier-specific behavior within individual surrogate--target pairs.

\subsection{PWCCA}
\label{sec:pwcca}

Projection-weighted canonical correlation analysis (PWCCA)~\citep{pwcca} measures the similarity between two representation spaces without requiring one-to-one alignment between their feature dimensions.
At encoder depth $k$, let $X_k^{(s)}\in\mathbb{R}^{c_k^{(s)}\times N}$ and $X_k^{(t)}\in\mathbb{R}^{c_k^{(t)}\times N}$ denote centered block representations from the surrogate and target encoders, where rows correspond to channels and columns correspond to the same $N$ observations.
Although PWCCA is computed between corresponding blocks, its values are compared across depths with different channel dimensions (\eg, \textit{B0}: 128-channels and \textit{B1}: 256-channels).
We therefore project every block representation onto a fixed 128-dimensional PCA~\citep{pca} subspace before applying CCA~\citep{cca}, yielding $H_k^{(s)},H_k^{(t)}\in\mathbb{R}^{128\times N}$.

CCA identifies paired linear combinations of $H_k^{(s)}$ and $H_k^{(t)}$ with canonical correlations $\rho_{k,\ell}$.
PWCCA aggregates these correlations using normalized projection weights $\alpha_{k,\ell}^{(s)}$ that reflect the importance of each canonical component to the surrogate representation:
\begin{equation}
\operatorname{PWCCA}_{k}^{s\rightarrow t}
=
\sum_{\ell=1}^{128}
\alpha_{k,\ell}^{(s)}
\rho_{k,\ell},
\qquad
\sum_{\ell=1}^{128}
\alpha_{k,\ell}^{(s)}=1.
\label{eq:pwcca_details}
\end{equation}
A larger value indicates stronger correspondence between surrogate-important feature combinations and the target representation.
Because the projection weights are computed from the surrogate side, PWCCA is directional and generally satisfies
\begin{equation}
\operatorname{PWCCA}_{k}^{s\rightarrow t}
\neq
\operatorname{PWCCA}_{k}^{t\rightarrow s}.
\end{equation}
We apply the same PCA preprocessing and PWCCA formulation to clean representations and perturbation-induced representation shifts in Sec.~\ref{sec:anal_1}.



\newlength{\algcommentsep}
\setlength{\algcommentsep}{2em} 

\newcommand{\algcomment}[1]{%
  \hspace{\algcommentsep}\textit{// #1}%
}
\begin{algorithm}[h]
\caption{Transferable and Purification-Robust Image Immunization}
\footnotesize

\begin{algorithmic}[1]

\REQUIRE Image $x$, surrogate encoder $E_s$, target stage $k$, Step size $\gamma$, iterations $T$
budgets $\eta_\infty$
\ENSURE Immunized image $x_{\mathrm{adv}}$

\STATE
$\{h_i^{\mathrm{clean}},a_i^{\mathrm{clean}}\}_{i\in\mathcal{I}_k}
\leftarrow E_s^{(k)}(x)$
\algcomment{Extract clean features}

\STATE
$\delta\sim\mathcal{U}(-1/255,1/255)$
\algcomment{Random initialization}

\STATE
$\delta\leftarrow
\operatorname{clip}_{[0,1]}(x+\delta)-x$

\FOR{$j=0,\ldots,T-1$}

    \STATE
    $x_{\mathrm{adv}}\leftarrow
    \operatorname{clip}_{[0,1]}(x+\delta)$
    \algcomment{Construct immunized image}

    \STATE
    $\{h_i^{\mathrm{adv}},a_i^{\mathrm{adv}}\}_{i\in\mathcal{I}_k}
    \leftarrow E_s^{(k)}(x_{\mathrm{adv}})$
    \algcomment{Extract adversarial features}

    \STATE
    $\mathcal{L}_{\mathrm{overall}}
    \leftarrow 
    \mathcal{L}_{\mathrm{Dis}}
    +\lambda\mathcal{L}_{\mathrm{Rel}}$
    \algcomment{Compute overall loss}

    \STATE
    $\delta\leftarrow
    \delta
    -\gamma\,
    \operatorname{sign}\left(
    \nabla_{\delta}
    \mathcal{L}_{\mathrm{overall}}
    \right)$
    \algcomment{Update perturbation}

    \STATE
    $\delta\leftarrow
    \operatorname{clip}_{[-\eta_\infty,\eta_\infty]}(\delta)$
    \algcomment{Apply $\ell_\infty$ constraint}

    \STATE
    $\delta\leftarrow
    \operatorname{clip}_{[0,1]}(x+\delta)-x$

\ENDFOR

\STATE
\textbf{return }
$x_{\mathrm{adv}}
=
\operatorname{clip}_{[0,1]}(x+\delta)$

\end{algorithmic}
\label{algo}
\end{algorithm}

\section{Algorithm}
\label{app:algorithm}
Algorithm~\ref{algo} summarizes our immunization procedure.
We first cache the clean output and additive features at the selected surrogate-encoder stage.
At each iteration, we optimize the overall objective $\mathcal{L}_{\mathrm{Overall}}$  combined $\mathcal{L}_{\mathrm{Dis}}$ and $\mathcal{L}_{\mathrm{Rel}}$ using a sign-gradient update.
The resulting perturbation is projected onto the $\ell_\infty$ and clipped to preserve the valid image range.
Iterating this process yields the final immunized image $x_{\mathrm{adv}}$.


\begin{figure*}[h]
\centering

\begin{subfigure}[t]{0.48\textwidth}
    \centering
    \includegraphics[width=\linewidth]{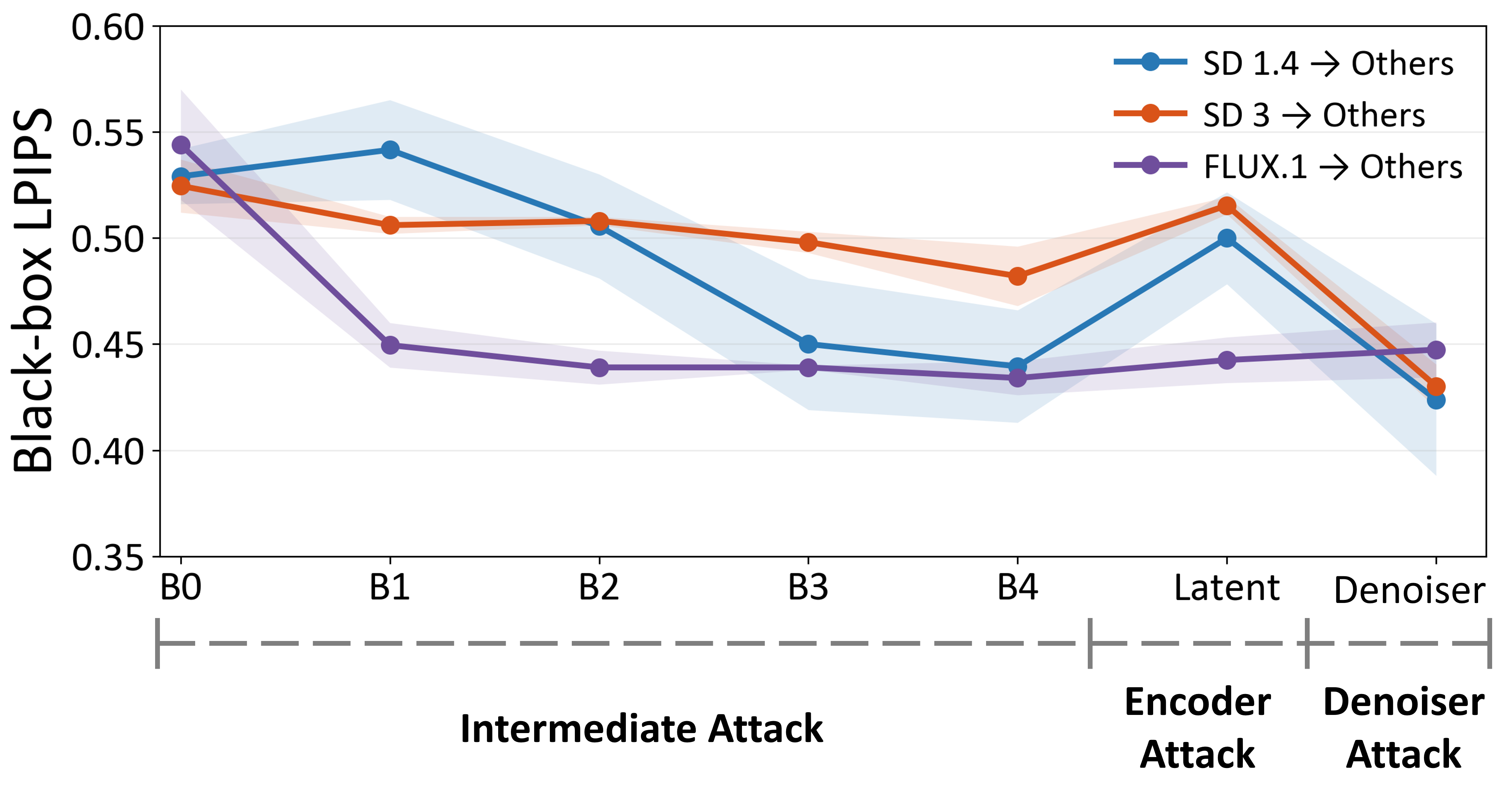}
    \vspace{-5mm}
    \caption{Black-box transferability of unit-normalized $\ell_2$ loss.}
    \label{fig:norm_trans}
\end{subfigure}
\begin{subfigure}[t]{0.48\textwidth}
    \centering
    \includegraphics[width=\linewidth]{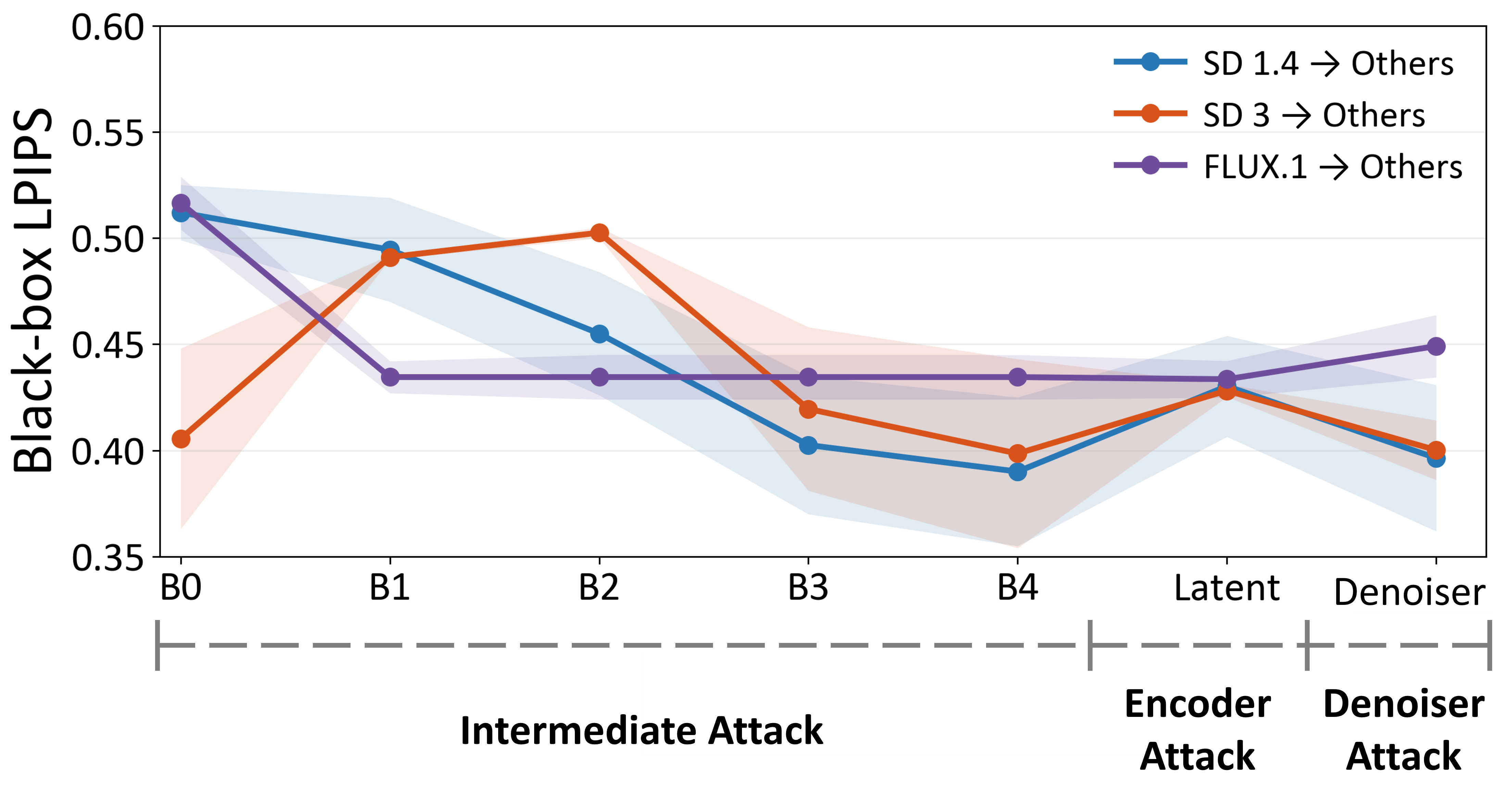}
    \vspace{-5mm}
    \caption{Black-box transferability of cosine direction loss.}
    \label{fig:cosine_trans}
\end{subfigure}

\vspace{-2mm}
\caption{
Controlled comparison of attack surfaces across the diffusion pipeline with normalized-$\ell_2$ loss and cosine direction loss on transferability perspective.
(a) Black-box LPIPS from independently optimizing the unit-normalized
$\ell_2$ objective at each diffusion component.
(b) The corresponding component-wise comparison using the
cosine-direction objective.
}
\label{fig:trans_add_loss}
\vspace{5mm}


\begin{subfigure}[t]{0.48\textwidth}
    \centering
    \includegraphics[width=\linewidth]{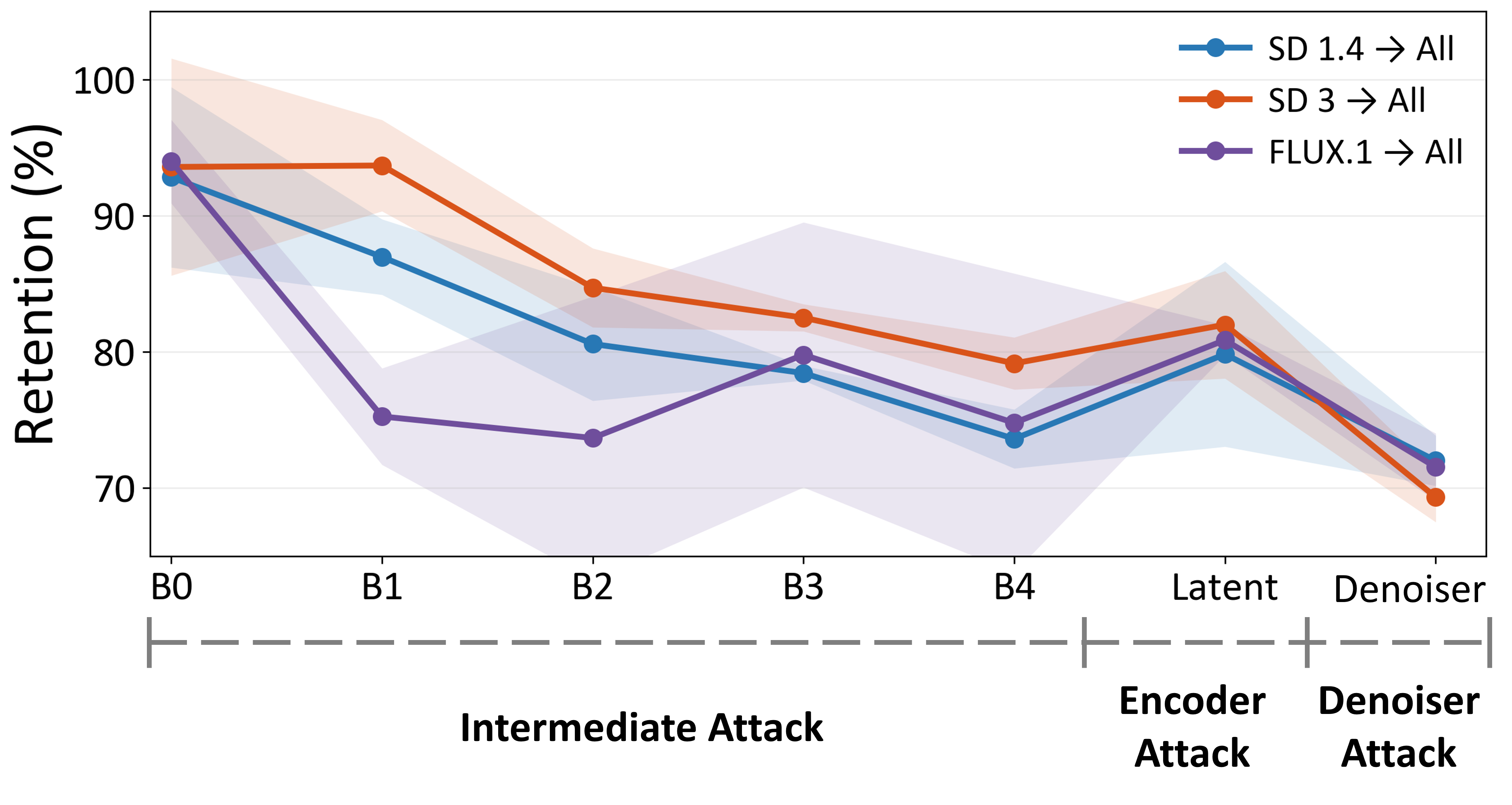}
    \vspace{-5mm}
    \caption{Retention after purification of unit-normalized $\ell_2$ loss.}
    \label{fig:norm_puri}
\end{subfigure}
\begin{subfigure}[t]{0.48\textwidth}
    \centering
    \includegraphics[width=\linewidth]{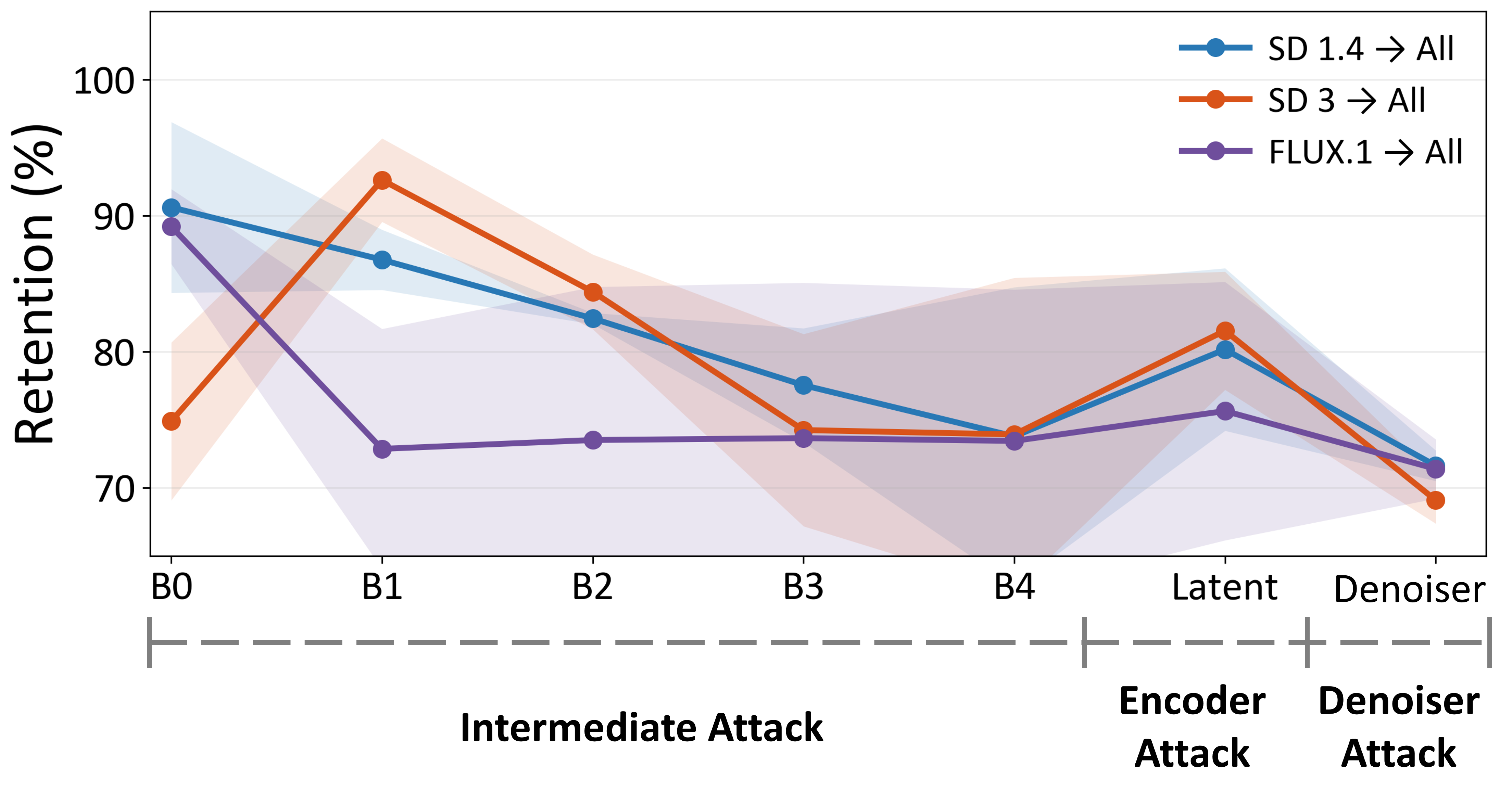}
    \vspace{-5mm}
    \caption{Retention after purification of cosine direction loss.}
    \label{fig:cosine_puri}
\end{subfigure}

\vspace{-2mm}
\caption{
Controlled comparison of attack surfaces across the diffusion pipeline with unit-normalized $\ell_2$ loss and cosine direction loss on purification robustness perspective.
(a) Fraction of pre-purification protection retained after purification
under the unit-normalized $\ell_2$ objective.
(b) Corresponding retention fractions under the cosine-direction objective.
}
\label{fig:puri_add_loss}
\end{figure*}

\section{Additional Experiments}

\subsection{Ablation Studies}
\label{sec:loss_abla}
\paragraph{Discrepancy Maximization Loss Ablation.}
As noted in Sec.~\ref{sec:3.2}, our controlled analysis examines whether intermediate VAE representations can serve as a promising
attack surface for both black-box transferability and purification robustness.
To further examine this tendency under different discrepancy formulations, we repeat the depth-wise comparison using the $\ell_2$ distance between unit-normalized features in Eq.~(\ref{eq:loss_normalized}) and the cosine-direction discrepancy in Eq.~(\ref{eq:loss_cosine}).
We apply each objective to B0--B4, the final VAE latent, and denoiser Q/K/V features following Sec.~\ref{sec:3.2}.
\begin{align}
\mathcal{L}_{\mathrm{norm}_{\ell_2}}^{(k)}
&=
-\frac{1}{|\mathcal{I}_k|}
\sum_{i\in\mathcal{I}_k}
\left\|
\frac{\phi_k^{(i)}(x+\delta)}
{\|\phi_k^{(i)}(x+\delta)\|_2}
-
\frac{\phi_k^{(i)}(x)}
{\|\phi_k^{(i)}(x)\|_2}
\right\|_2,
\label{eq:loss_normalized}
\\
\mathcal{L}_{\mathrm{cos}}^{(k)}
&=
-\frac{1}{|\mathcal{I}_k|}
\sum_{i\in\mathcal{I}_k}
\left(
1-
\frac{
\phi_k^{(i)}(x+\delta)^\top
\phi_k^{(i)}(x)
}{
\|\phi_k^{(i)}(x+\delta)\|_2
\|\phi_k^{(i)}(x)\|_2
}
\right).
\label{eq:loss_cosine}
\end{align}
Figs.~\ref{fig:trans_add_loss} and~\ref{fig:puri_add_loss} show that, under both alternative losses, intermediate VAE stages generally provide favorable black-box transferability and protection retention after perturbation purification compared with deeper components, including the final VAE latent and denoiser Q/K/V features.
As noted in Sec.~\ref{sec:3.2}, our analysis aims to identify a potential attack surface for both transferability and purification
robustness; it does not imply that every loss applied to an intermediate stage guarantees both properties.
For example, {B0} with the SD3~\citep{sd3} surrogate under the cosine-direction loss does not achieve the strongest transferability or retention.
Nevertheless, {B1} and {B2} in the same setting outperform the final VAE latent and denoiser Q/K/V features on both measures, still supporting our motivation to investigate intermediate VAE representations as attack targets.
\begin{table}[h]
\centering
\caption{Ablation of relation-disruption objectives evaluated by LPIPS~\citep{lpips}.
Each variant uses only the indicated relation loss at B0.
Best and second-best results are shown in bold and underlined, respectively.}
\vspace{-2mm}
\label{tab:relation_loss_abl}
\resizebox{0.5\columnwidth}{!}{%
\begin{tabular}{llcccc}
\toprule
Target & Surrogate
& \(s\)--\(s\)
& \(a\)--\(s\)
& \(h\)--\(h\)
& \(a\)--\(a\) \\
\midrule
\multirow{3}{*}{SD1.4}
& SD1.4  & 0.541 & \underline{0.542} & 0.505 & \textbf{0.545} \\
& SD3    & 0.532 & \underline{0.536} & \textbf{0.546} & 0.507 \\
& FLUX.1 & \underline{0.540} & \textbf{0.542} & 0.499 & 0.524 \\
\midrule
\multirow{3}{*}{SD3}
& SD1.4  & 0.560 & 0.554 & \underline{0.562} & \textbf{0.592} \\
& SD3    & 0.507 & \textbf{0.541} & 0.510 & \underline{0.520} \\
& FLUX.1 & 0.547 & 0.537 & \underline{0.564} & \textbf{0.571} \\
\midrule
\multirow{3}{*}{FLUX.1}
& SD1.4  & 0.527 & \underline{0.536} & 0.517 & \textbf{0.567} \\
& SD3    & 0.503 & 0.507 & \underline{0.511} & \textbf{0.516} \\
& FLUX.1 & 0.540 & \underline{0.547} & 0.532 & \textbf{0.557} \\
\bottomrule
\end{tabular}}
\label{tab:loss_abl_2}
\end{table}

\paragraph{Relation-disruption Loss Ablation.}
We next isolate the relation-disruption objective and compare relations constructed within the shortcut path ($s$--$s$), between the residual and shortcut paths ($a$--$s$), within the block output ($h$--$h$), and within the residual path ($a$--$a$). Tab.~\ref{tab:loss_abl_2} shows that, although the $a$--$a$ relation yields slightly lower white-box performance in one setting,
it achieves the highest average black-box LPIPS across surrogate--target pairs.
This aligns with our primary goal of transferability and supports our choice of the $a$--$a$ relation for the proposed loss.

\begin{figure*}[t]
\centering

\begin{subfigure}[t]{0.31\textwidth}
    \centering
    \includegraphics[width=\linewidth]{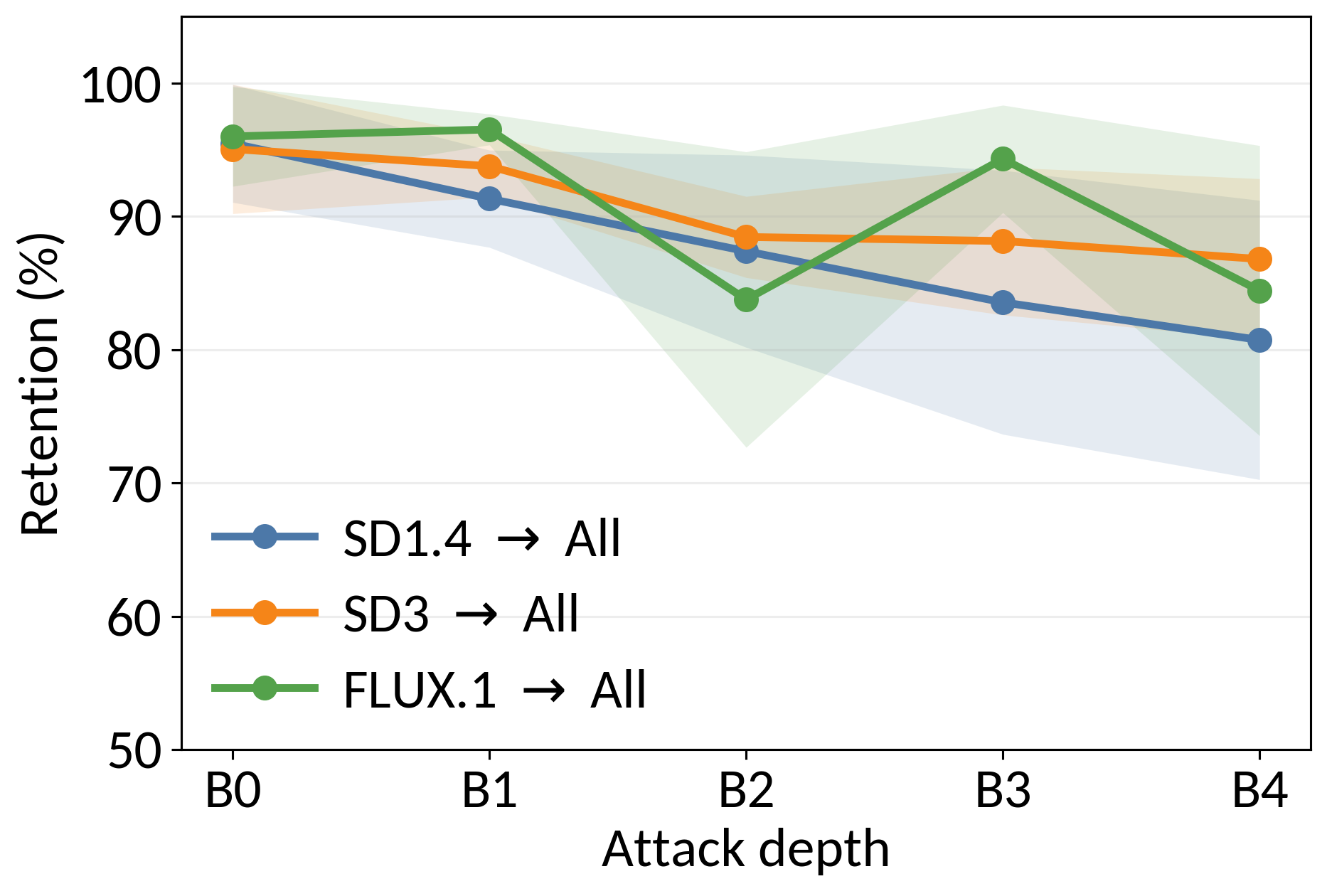}
    \vspace{-5mm}
    \caption{Discrepancy maximization.}
    \label{fig:c_out_ret}
\end{subfigure}
\hspace{0.01\textwidth}
\begin{subfigure}[t]{0.31\textwidth}
    \centering
    \includegraphics[width=\linewidth]{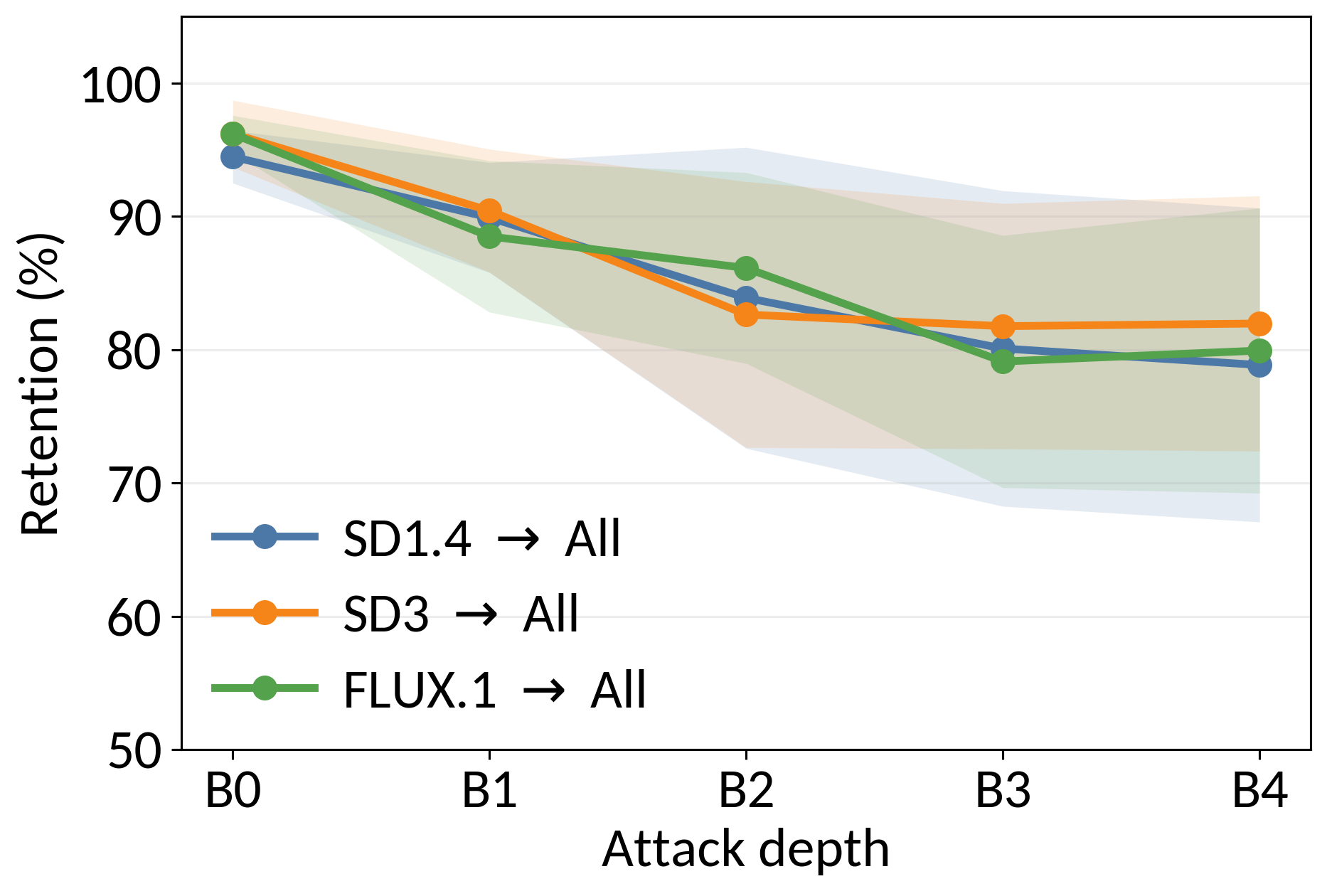}
    \vspace{-5mm}
    \caption{Relation-disruption.}
    \label{fig:c_aa_ret}
\end{subfigure}
\hspace{0.01\textwidth}
\begin{subfigure}[t]{0.31\textwidth}
    \centering
    \includegraphics[width=\linewidth]{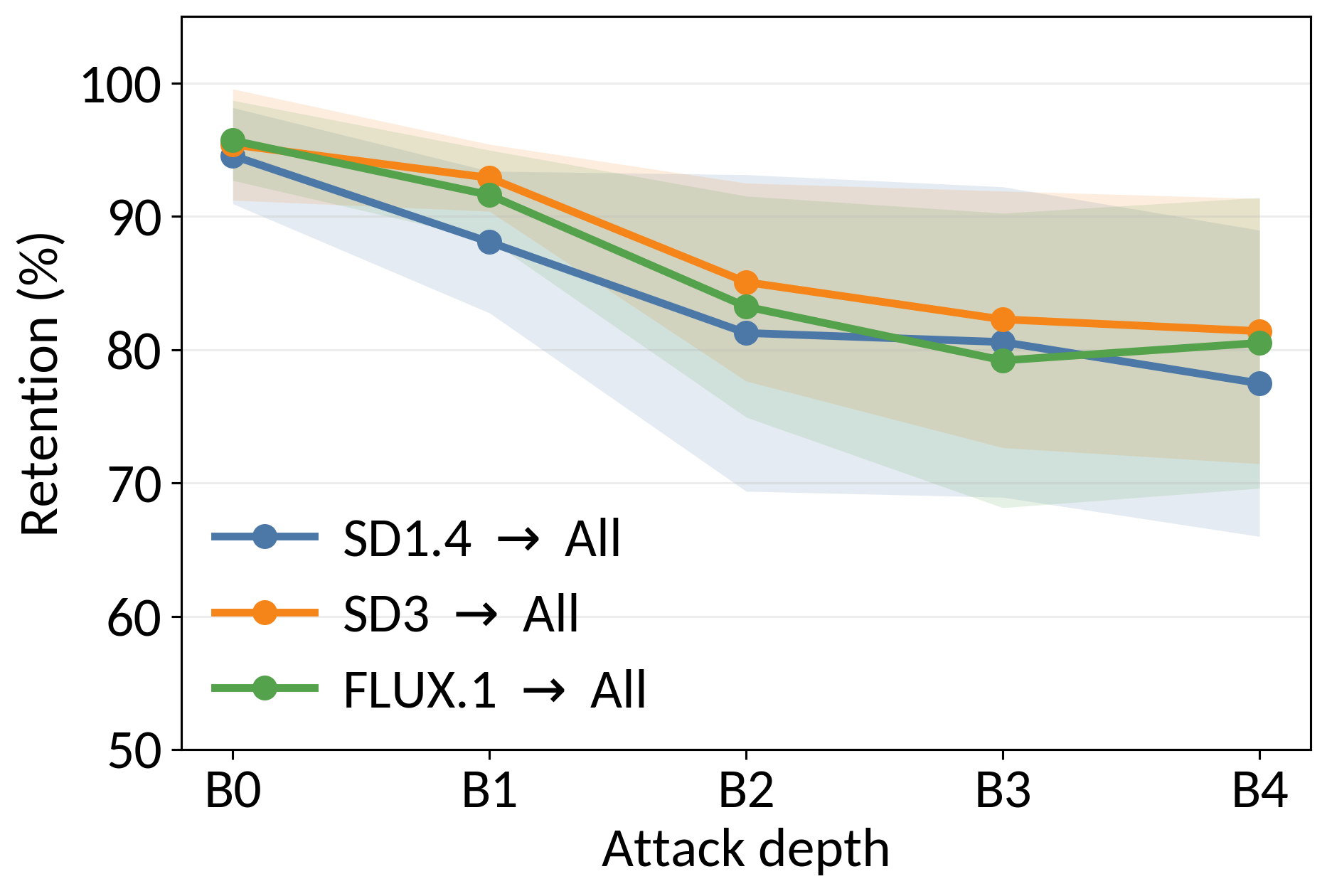}
    \vspace{-5mm}
    \caption{Overall loss.}
    \label{fig:c_over_ret}
\end{subfigure}

\vspace{-2mm}
\caption{
Depth-wise purification robustness ablations of intermediate VAE attack targets under
different loss components:
(a) discrepancy maximization loss $\mathcal{L}_{\mathrm{Dis}}$,
(b) relation-disruption loss $\mathcal{L}_{\mathrm{Rel}}$, and
(c) overall loss $\mathcal{L}_{\mathrm{overall}}$.
$\textit{SD1.4}\!\rightarrow\!\textit{All}$ denotes SD1.4 as the surrogate
VAE, with retention averaged over all three target VAEs.
Lines and shaded regions indicate the mean and standard deviation across four
purification methods, respectively.
}
\label{fig:retention-loss_abl}
\vspace{-1mm}
\end{figure*}
\paragraph{Robustness Ablation on Loss Components.}

Our initial encoder depth-wise analysis in Fig.~\ref{fig:analysis_purification} identifies promising intermediate targets using a controlled discrepancy objective under Adverse Cleaner~\citep{advclean} and GridPure~\citep{gridpure}.
However, the final method additionally incorporates relation disruption, which may alter the resulting perturbation structure and its response to purification.
The robustness advantage observed in the initial analysis, therefore, may not directly carry over to the complete immunization objective.

\newcommand{\lossdepthtablewidth}{0.95\linewidth}
\providecommand{\meanstd}[2]{%
    \ensuremath{#1}\,{\scriptsize\ensuremath{\pm #2}}%
}
\begin{table}[t]
\centering
\caption{
Performance before and after purification for individual loss components
across encoder depths.
Before denotes the mean over all $3\times3$ surrogate--target pairs.
After reports the mean of the cell-wise purification results, with the
average sample standard deviation across JPEG, Adverse Cleaner,  Crop\&Resize, and GridPure.
}
\vspace{-2mm}
\label{tab:loss_depth_purification}

\resizebox{0.9\linewidth}{!}{
\setlength{\tabcolsep}{4pt}
\renewcommand{\arraystretch}{1.0}
\begin{tabular}{lllllll}
\toprule
Objective & Purification & B0 & B1 & B2 & B3 & B4 \\
\midrule

\multirow{2}{*}{$\mathcal{L}_{\mathrm{Dis}}$}
& Before
& 0.532 & 0.520 & 0.492 & 0.489 & 0.486 \\

& After
& \meanstd{0.509}{0.024}
& \meanstd{0.488}{0.008}
& \meanstd{0.427}{0.031}
& \meanstd{0.432}{0.022}
& \meanstd{0.409}{0.038} \\

\midrule

\multirow{2}{*}{$\mathcal{L}_{\mathrm{Rel}}$}
& Before
& 0.544 & 0.531 & 0.520 & 0.486 & 0.479 \\

& After
& \meanstd{0.520}{0.012}
& \meanstd{0.476}{0.026}
& \meanstd{0.438}{0.049}
& \meanstd{0.390}{0.048}
& \meanstd{0.384}{0.051} \\

\midrule

\multirow{2}{*}{$\mathcal{L}_{\mathrm{overall}}$}
& Before
& 0.559 & 0.543 & 0.523 & 0.470 & 0.471 \\

& After
& \meanstd{0.532}{0.021}
& \meanstd{0.493}{0.019}
& \meanstd{0.435}{0.047}
& \meanstd{0.379}{0.049}
& \meanstd{0.376}{0.050} \\

\bottomrule
\end{tabular}%
}
\end{table}

We examine this compatibility by independently optimizing $\mathcal{L}_{\mathrm{Dis}}$, $\mathcal{L}_{\mathrm{Rel}}$, and $\mathcal{L}_{\mathrm{overall}}$ at stages B0--B4 under identical settings.
Retention is evaluated after JPEG~\citep{jpeg}, Adverse Cleaner~\citep{advclean}, Crop\&Resize, and GridPure~\citep{gridpure}.
Fig.~\ref{fig:retention-loss_abl} reports the average across surrogate--target pairs and purification methods, with shaded regions indicating variation across purification methods.

All three variants achieve their highest retention at B0.
Specifically, $\mathcal{L}_{\mathrm{Dis}}$, $\mathcal{L}_{\mathrm{Rel}}$, and $\mathcal{L}_{\mathrm{overall}}$ retain approximately $95.7\%$, $95.6\%$, and $95.2\%$ of their pre-purification performance, respectively.
The comparable retention of the overall objective confirms that incorporating $\mathcal{L}_{\mathrm{Rel}}$ to improve transferability does not compromise the purification robustness of early-stage optimization.
These results support B0 as the final attack depth within our objective design.



\begin{table}[h]
\centering
\caption{Comparison with I2V-specific immunization methods.}
\vspace{-2mm}
\label{tab:ltx_eps16_direct_vs_ours}
\resizebox{0.9\linewidth}{!}{%
\begin{tabular}{lcccc}
\toprule
Method
&  Surrogate
& Anti-Prompt Protocol $\downarrow$
& Latency (sec)
& Memory Usage (GiB) \\
\midrule
I2VGuard
& LTX-Video 
& 2.76
& 490.95
& 35.18 \\
Anti-Prompt
& LTX-Video 
& 2.67
& 256.28
& 28.86 \\
\midrule
\multirow{4}{*}{Ours}
& SD1.4 
& 2.96
& 6.01
& 3.15 \\

& SD3
& 2.92
& 6.01
& 3.15\\

& FLUX.1 
& 2.82
& 6.01
& 3.15 \\
\cmidrule(lr){2-5}

& Average
& 2.90
& 6.01
& 3.15 \\
\bottomrule
\end{tabular}}
\end{table}
\subsection{Comparison with I2V-specific Immunization Methods}
We compare our method with I2VGuard~\citep{i2vguard} and Anti-Prompt~\citep{antiprompt} on LTX-Video~\citep{ltx}, as Anti-Prompt is designed for DiT-based I2V models.
Both baselines operate in a \textbf{white-box} setting using gradients from the target LTX-Video model, whereas our method accesses only the early stages of a surrogate VAE encoder and transfers the resulting perturbations to LTX-Video in a \textbf{black-box} setting.

As shown in Tab.~\ref{tab:ltx_eps16_direct_vs_ours}, our method achieves comparable protection without access to the target model while requiring substantially lower latency and memory, further highlighting its effectiveness and computational efficiency for black-box I2V immunization.

\begin{table*}[h]
\centering
\renewcommand{\arraystretch}{0.9}

\begin{minipage}[t]{0.45\textwidth}
\centering
\caption{
Trade-off between $\ell_{\infty}$ perturbation budget and performance.
}
\vspace{-2mm}
\label{tab:rms12_performance}
\resizebox{\linewidth}{!}{%
\begin{tabular}{llcc}
\toprule
Target & Surrogate
& Ours $\eta_{\infty}=16/255$
&Ours $\eta_{\infty}=12/255$ \\
\midrule
\multirow{3}{*}{SD1.4}
& SD1.4  & {0.568} & 0.553 \\
& SD3    & {0.559} & 0.540 \\
& FLUX.1 & {0.556} & 0.546 \\
\midrule
\multirow{3}{*}{SD3}
& SD1.4  & {0.606} & 0.593 \\
& SD3    & {0.581} & 0.563 \\
& FLUX.1 & {0.599} & 0.585 \\
\midrule
\multirow{3}{*}{FLUX.1}
& SD1.4  & {0.587} & 0.567 \\
& SD3    & {0.550} & 0.523 \\
& FLUX.1 & {0.573} & 0.558 \\
\bottomrule
\end{tabular}}
\label{tab:trade}
\end{minipage}
\hspace{0.015\textwidth}
\begin{minipage}[t]{0.47\textwidth}
\centering
\caption{
Imperceptibility evaluation on surrogate models.
}
\vspace{-2mm}
\label{tab:rms12_imperceptibility}
\resizebox{\linewidth}{!}{%
\begin{tabular}{llccc}
\toprule
Constraint & Surrogate
& PSNR $\uparrow$
& FSIM $\uparrow$
& DISTS $\downarrow$ \\
\midrule
\multirow{4}{*}{Ours $\eta_{\infty}=16/255$}
& SD1.4  & 25.385 & 0.949 & 0.330 \\
& SD3    & 24.930 & 0.936 & 0.285 \\
& FLUX.1 & 25.526 & 0.955 & 0.304 \\
\cmidrule(lr){2-5}
& Mean   & 25.280 & 0.947 & 0.306 \\
\midrule
\multirow{4}{*}{Ours $\eta_{\infty}=12/255$}
& SD1.4  & 27.467 & 0.966 & 0.295 \\
& SD3    & 27.158 & 0.958 & 0.251 \\
& FLUX.1 & 27.571 & 0.969 & 0.274 \\
\cmidrule(lr){2-5}
& Mean   & 27.399 & 0.964 & 0.273 \\
\bottomrule
\end{tabular}}
\label{tab:imper_all}
\end{minipage}

\end{table*}
\subsection{Effect of Perturbation Budget}
To match the imperceptibility of competing methods, we set $\eta_{\infty}=12/255$ for our method in the main evaluation.
To examine the protection--imperceptibility trade-off within our method, we evaluate it at $\eta_\infty=12/255$ and $16/255$ and report both protection performance and imperceptibility.

As shown in Tabs~\ref{tab:trade} and~\ref{tab:imper_all}, the \textit{Ours}-$\eta_{\infty}=12/255$ slightly reduces protection performance compared with \textit{Ours}-$\eta_{\infty}=16/255$ but provides imperceptibility comparable to competing methods in Tab.~\ref{tab:cost}.
Despite this reduction, our method maintains superior black-box transferability and purification robustness.

\begin{table}[t]
\centering
\footnotesize
\caption{I2I attack performance across five generation seeds. Each entry reports the mean $\pm$ standard deviation of LPIPS.}
\vspace{-2mm}
\label{tab:i2i_seed_std}
\begin{tabular}{lccc}
\toprule
\multirow{2}{*}{Surrogate} & \multicolumn{3}{c}{Target} \\
\cmidrule(lr){2-4}
& SD1.4 & SD3 & FLUX.1 \\
\midrule
SD1.4  & $0.553 \pm 0.016$ & $0.593 \pm 0.013$ & $0.567 \pm 0.014$ \\
SD3    & $0.540 \pm 0.011$ & $0.563 \pm 0.009$ & $0.523 \pm 0.015$ \\
FLUX.1 & $0.546 \pm 0.014$ & $0.585 \pm 0.013$ & $0.558 \pm 0.012$ \\
\bottomrule
\end{tabular}
\label{tab:i2i_seed_variance}
\end{table}
\subsection{Stability Evaluation}
To provide a comprehensive evaluation, our main tables compare a broad range of baselines~\citep{raising, blurguard, dct, pid, unidef, advpaint, editshield} across multiple models and tasks.
For readability, we report standard deviations separately in this section.
We repeat each experiment across five generation seeds and report the mean and standard deviation.
As shown in Tab.~\ref{tab:i2i_seed_variance}, our method exhibits consistently low variation across all surrogate--target pairs, demonstrating stable immunization performance across generation seeds.

\begin{table*}[t]
\centering
\caption{I2I transferability measured with diverse metrics.}
\vspace{-2mm}
\label{tab:i2i_transfer_five_metrics}
\resizebox{\linewidth}{!}{%
\begin{tabular}{lllcccccccc}
\toprule
Target & Surrogate & Metric & AP & UniDef & BG & DS & PG & ES & PID & Ours \\
\midrule
\multirow{15}{*}{SD1.4} & \multirow{5}{*}{SD1.4} & PSNR $\downarrow$ & \cellcolor{gray!15} 16.19 & \cellcolor{gray!15} 15.08 & \cellcolor{gray!15} 17.54 & \cellcolor{gray!15} \underline{13.99} & \cellcolor{gray!15} \textbf{13.85} & \cellcolor{gray!15} 14.92 & \cellcolor{gray!15} 14.38 & \cellcolor{gray!15} 14.17 \\
 &  & SSIM $\downarrow$ & \cellcolor{gray!15} 0.537 & \cellcolor{gray!15} 0.478 & \cellcolor{gray!15} 0.643 & \cellcolor{gray!15} 0.440 & \cellcolor{gray!15} 0.473 & \cellcolor{gray!15} \textbf{0.354} & \cellcolor{gray!15} 0.400 & \cellcolor{gray!15} \underline{0.364} \\
 &  & VIFp $\downarrow$ & \cellcolor{gray!15} 0.174 & \cellcolor{gray!15} \textbf{0.087} & \cellcolor{gray!15} 0.233 & \cellcolor{gray!15} 0.119 & \cellcolor{gray!15} 0.131 & \cellcolor{gray!15} \underline{0.112} & \cellcolor{gray!15} 0.130 & \cellcolor{gray!15} 0.123 \\
 &  & CLIP $\downarrow$ & \cellcolor{gray!15} 0.706 & \cellcolor{gray!15} 0.716 & \cellcolor{gray!15} 0.707 & \cellcolor{gray!15} \underline{0.689} & \cellcolor{gray!15} \textbf{0.688} & \cellcolor{gray!15} 0.701 & \cellcolor{gray!15} 0.703 & \cellcolor{gray!15} 0.692 \\
 &  & LPIPS $\uparrow$ & \cellcolor{gray!15} 0.433 & \cellcolor{gray!15} 0.552 & \cellcolor{gray!15} 0.365 & \cellcolor{gray!15} 0.537 & \cellcolor{gray!15} 0.536 & \cellcolor{gray!15} \textbf{0.568} & \cellcolor{gray!15} 0.540 & \cellcolor{gray!15} \underline{0.553} \\
\cmidrule(lr){2-11}
 & \multirow{5}{*}{SD3} & PSNR $\downarrow$ & 16.38 & 17.58 & 19.11 & 15.86 & 16.49 & \underline{15.19} & 15.30 & \textbf{14.72} \\
 &  & SSIM $\downarrow$ & 0.561 & 0.605 & 0.709 & \underline{0.464} & 0.588 & 0.507 & 0.516 & \textbf{0.380} \\
 &  & VIFp $\downarrow$ & 0.186 & 0.215 & 0.287 & \underline{0.146} & 0.213 & 0.157 & 0.180 & \textbf{0.131} \\
 &  & CLIP $\downarrow$ & 0.709 & 0.715 & 0.712 & 0.712 & 0.710 & 0.705 & \textbf{0.696} & \underline{0.698} \\
 &  & LPIPS $\uparrow$ & 0.417 & 0.379 & 0.287 & \underline{0.483} & 0.393 & 0.471 & 0.445 & \textbf{0.540} \\
\cmidrule(lr){2-11}
 & \multirow{5}{*}{FLUX.1} & PSNR $\downarrow$ & 16.65 & 16.94 & 20.66 & 16.54 & 17.69 & 17.28 & \underline{15.79} & \textbf{14.08} \\
 &  & SSIM $\downarrow$ & 0.559 & 0.574 & 0.758 & \underline{0.497} & 0.652 & 0.578 & 0.500 & \textbf{0.369} \\
 &  & VIFp $\downarrow$ & 0.188 & 0.194 & 0.346 & \underline{0.160} & 0.264 & 0.205 & 0.177 & \textbf{0.126} \\
 &  & CLIP $\downarrow$ & 0.707 & 0.714 & 0.713 & 0.712 & 0.712 & 0.711 & \underline{0.703} & \textbf{0.688} \\
 &  & LPIPS $\uparrow$ & 0.419 & 0.407 & 0.238 & \underline{0.460} & 0.334 & 0.392 & 0.455 & \textbf{0.546} \\
\midrule
\multirow{15}{*}{SD3} & \multirow{5}{*}{SD1.4} & PSNR $\downarrow$ & 17.36 & 18.07 & 20.30 & \underline{16.46} & 17.32 & 16.89 & 16.91 & \textbf{15.66} \\
 &  & SSIM $\downarrow$ & 0.560 & 0.640 & 0.764 & \underline{0.413} & 0.570 & 0.508 & 0.538 & \textbf{0.369} \\
 &  & VIFp $\downarrow$ & 0.182 & 0.215 & 0.319 & \textbf{0.105} & 0.173 & 0.162 & 0.180 & \underline{0.110} \\
 &  & CLIP $\downarrow$ & 0.723 & 0.733 & 0.746 & 0.726 & 0.722 & \underline{0.720} & 0.729 & \textbf{0.718} \\
 &  & LPIPS $\uparrow$ & 0.459 & 0.407 & 0.288 & \underline{0.558} & 0.471 & 0.490 & 0.477 & \textbf{0.593} \\
\cmidrule(lr){2-11}
 & \multirow{5}{*}{SD3} & PSNR $\downarrow$ & \cellcolor{gray!15} 16.11 & \cellcolor{gray!15} 17.57 & \cellcolor{gray!15} 19.75 & \cellcolor{gray!15} \underline{15.68} & \cellcolor{gray!15} 17.04 & \cellcolor{gray!15} \textbf{15.63} & \cellcolor{gray!15} 16.21 & \cellcolor{gray!15} 15.88 \\
 &  & SSIM $\downarrow$ & \cellcolor{gray!15} 0.469 & \cellcolor{gray!15} 0.572 & \cellcolor{gray!15} 0.739 & \cellcolor{gray!15} \underline{0.361} & \cellcolor{gray!15} 0.585 & \cellcolor{gray!15} \textbf{0.336} & \cellcolor{gray!15} 0.446 & \cellcolor{gray!15} 0.405 \\
 &  & VIFp $\downarrow$ & \cellcolor{gray!15} 0.131 & \cellcolor{gray!15} 0.182 & \cellcolor{gray!15} 0.293 & \cellcolor{gray!15} \underline{0.092} & \cellcolor{gray!15} 0.179 & \cellcolor{gray!15} \textbf{0.075} & \cellcolor{gray!15} 0.113 & \cellcolor{gray!15} 0.122 \\
 &  & CLIP $\downarrow$ & \cellcolor{gray!15} 0.719 & \cellcolor{gray!15} 0.735 & \cellcolor{gray!15} 0.747 & \cellcolor{gray!15} \underline{0.711} & \cellcolor{gray!15} 0.731 & \cellcolor{gray!15} \textbf{0.692} & \cellcolor{gray!15} 0.712 & \cellcolor{gray!15} 0.726 \\
 &  & LPIPS $\uparrow$ & \cellcolor{gray!15} 0.533 & \cellcolor{gray!15} 0.453 & \cellcolor{gray!15} 0.307 & \cellcolor{gray!15} \underline{0.593} & \cellcolor{gray!15} 0.460 & \cellcolor{gray!15} \textbf{0.635} & \cellcolor{gray!15} 0.565 & \cellcolor{gray!15} 0.563 \\
\cmidrule(lr){2-11}
 & \multirow{5}{*}{FLUX.1} & PSNR $\downarrow$ & 17.43 & 17.67 & 22.11 & \underline{16.92} & 18.15 & 18.41 & 16.95 & \textbf{15.85} \\
 &  & SSIM $\downarrow$ & 0.565 & 0.553 & 0.820 & \underline{0.478} & 0.642 & 0.632 & 0.531 & \textbf{0.378} \\
 &  & VIFp $\downarrow$ & 0.184 & 0.156 & 0.390 & \underline{0.143} & 0.247 & 0.229 & 0.168 & \textbf{0.111} \\
 &  & CLIP $\downarrow$ & 0.728 & 0.725 & 0.745 & \textbf{0.719} & 0.733 & 0.733 & 0.730 & \underline{0.724} \\
 &  & LPIPS $\uparrow$ & 0.456 & 0.497 & 0.220 & \underline{0.510} & 0.384 & 0.394 & 0.486 & \textbf{0.585} \\
\midrule
\multirow{15}{*}{FLUX.1} & \multirow{5}{*}{SD1.4} & PSNR $\downarrow$ & 20.24 & 20.72 & 23.46 & 20.67 & 22.13 & 19.95 & \underline{19.51} & \textbf{18.71} \\
 &  & SSIM $\downarrow$ & 0.634 & 0.671 & 0.806 & \underline{0.549} & 0.741 & 0.580 & 0.585 & \textbf{0.407} \\
 &  & VIFp $\downarrow$ & 0.230 & 0.242 & 0.391 & \underline{0.194} & 0.296 & 0.204 & 0.203 & \textbf{0.138} \\
 &  & CLIP $\downarrow$ & 0.810 & 0.815 & 0.832 & 0.818 & 0.826 & 0.807 & \underline{0.793} & \textbf{0.792} \\
 &  & LPIPS $\uparrow$ & 0.384 & 0.379 & 0.245 & \underline{0.463} & 0.311 & 0.425 & 0.437 & \textbf{0.567} \\
\cmidrule(lr){2-11}
 & \multirow{5}{*}{SD3} & PSNR $\downarrow$ & 20.03 & 22.17 & 22.95 & 19.14 & 21.08 & 19.74 & \underline{18.70} & \textbf{18.26} \\
 &  & SSIM $\downarrow$ & 0.612 & 0.708 & 0.791 & \underline{0.459} & 0.703 & 0.533 & 0.568 & \textbf{0.446} \\
 &  & VIFp $\downarrow$ & 0.217 & 0.277 & 0.380 & \textbf{0.151} & 0.274 & 0.177 & 0.201 & \underline{0.155} \\
 &  & CLIP $\downarrow$ & 0.807 & 0.826 & 0.833 & 0.803 & 0.822 & 0.796 & \underline{0.787} & \textbf{0.780} \\
 &  & LPIPS $\uparrow$ & 0.401 & 0.335 & 0.245 & \underline{0.498} & 0.348 & 0.469 & 0.437 & \textbf{0.523} \\
\cmidrule(lr){2-11}
 & \multirow{5}{*}{FLUX.1} & PSNR $\downarrow$ & \cellcolor{gray!15} 20.04 & \cellcolor{gray!15} 21.12 & \cellcolor{gray!15} 24.92 & \cellcolor{gray!15} \textbf{17.68} & \cellcolor{gray!15} 19.62 & \cellcolor{gray!15} 21.34 & \cellcolor{gray!15} 19.86 & \cellcolor{gray!15} \underline{18.65} \\
 &  & SSIM $\downarrow$ & \cellcolor{gray!15} 0.612 & \cellcolor{gray!15} 0.640 & \cellcolor{gray!15} 0.844 & \cellcolor{gray!15} \underline{0.444} & \cellcolor{gray!15} 0.611 & \cellcolor{gray!15} 0.692 & \cellcolor{gray!15} 0.590 & \cellcolor{gray!15} \textbf{0.410} \\
 &  & VIFp $\downarrow$ & \cellcolor{gray!15} 0.213 & \cellcolor{gray!15} 0.193 & \cellcolor{gray!15} 0.454 & \cellcolor{gray!15} \underline{0.147} & \cellcolor{gray!15} 0.239 & \cellcolor{gray!15} 0.271 & \cellcolor{gray!15} 0.224 & \cellcolor{gray!15} \textbf{0.141} \\
 &  & CLIP $\downarrow$ & \cellcolor{gray!15} 0.802 & \cellcolor{gray!15} 0.835 & \cellcolor{gray!15} 0.841 & \cellcolor{gray!15} \textbf{0.768} & \cellcolor{gray!15} 0.797 & \cellcolor{gray!15} 0.816 & \cellcolor{gray!15} 0.800 & \cellcolor{gray!15} \underline{0.786} \\
 &  & LPIPS $\uparrow$ & \cellcolor{gray!15} 0.410 & \cellcolor{gray!15} 0.494 & \cellcolor{gray!15} 0.177 & \cellcolor{gray!15} \underline{0.504} & \cellcolor{gray!15} 0.398 & \cellcolor{gray!15} 0.329 & \cellcolor{gray!15} 0.422 & \cellcolor{gray!15} \textbf{0.558} \\
\bottomrule
\end{tabular}}
\label{tab:i2i_diverse}
\end{table*}
\subsection{Additional Evaluation Metrics for I2I Transferability}
Following FaceLock~\citep{myface}, we adopt LPIPS~\citep{lpips} as the primary metric for the ablation and purification-robustness evaluations, while also reporting PSNR in our main evaluations.
To verify that our conclusions are not specific to perceptual feature distance, we additionally evaluate, CLIP similarity (CLIP)~\citep{clip} for measuring semantic correspondence between the source and the edited result, SSIM~\citep{ssim} for structural similarity and VIFp~\citep{vifp} for visual information fidelity, both widely used in image immunization~\citep{semantic, raising}.
Specifically, SSIM evaluates structural similarity in luminance, contrast, and texture, and VIFp quantifies preserved visual information through perceptual modeling, with lower values indicating stronger immunization for all three metrics.
As shown in Table~\ref{tab:i2i_diverse}, our method consistently achieves strong black-box protection across all three metrics, demonstrating that its transferability extends beyond perceptual disruption to structural and information-level degradation.

\subsection{Task-wise Purification Robustness Evaluation}
\label{sec:purification_results}

We provide separate purification robustness evaluations for image-to-image editing, inpainting, and instruction-guided editing tasks.
We use LPIPS~\citep{lpips} as the primary metric, where a higher value indicates stronger protection after purification.

The results in Tabs~\ref{tab:i2i_puri_lpips_unmatched_bicubic_crop_rms12}, \ref{tab:inpainting_puri_lpips_unmatched_bicubic_crop_rms12}, and \ref{tab:instruct_puri_lpips_unmatched_bicubic_crop_rms12} show that our method maintains strong overall protection after purification across image-to-image editing, inpainting, and instruction-guided editing, supporting its transferability and robustness to purification.
Tab.~\ref{tab:i2v_purification} further evaluates purification robustness on unseen I2V models. 
Across two target models, three surrogate models, and four purification techniques, our method shows consistently competitive performance, achieving the best overall average and the strongest average protection on both DynamiCrafter~\citep{dynamicrafter} and LTX-Video~\citep{ltx}. 
These results further support the robustness of our transferred protection across diverse I2V pipelines and purification operations.  

\subsection{Robustness Evaluation on Additional Purification Techniques}
We further evaluate the robustness against various purification techniques in Tab.~\ref{tab:additional_i2i_purification}.
Specifically, we use Noise Upscaling, Conditional DiffPure~\citep{condiff}, Gaussian blur, and  off-the-shelf img2img purification~\citep{offthe}.  
The result shows that our method consistently achieves the superior robustness against state-of-the-art purifications and further highlight our choice of design.

\begin{table}[t]
\centering
\caption{Additional purification~\citep{condiff, offthe} robustness results for I2I. Values are LPIPS after purification; higher values indicate stronger protection. Gray indicates white-box settings. Best and second-best results are shown in bold and underlined, respectively.}
\label{tab:additional_i2i_purification}
\small
\setlength{\tabcolsep}{4pt}
\resizebox{\textwidth}{!}{%
\begin{tabular}{lll*{8}{c}}
\toprule
Target & Surrogate & Purification & PG & BG & DS & ES & PID & AP & UniDef & Ours \\
\midrule
\multirow{12}{*}{SD1.4} & \multirow{4}{*}{SD1.4} & Noisy Upscaling & \cellcolor{gray!20}0.348 & \cellcolor{gray!20}0.373 & \cellcolor{gray!20}0.332 & \cellcolor{gray!20}0.348 & \cellcolor{gray!20}0.334 & \cellcolor{gray!20}0.320 & \cellcolor{gray!20}\underline{0.385} & \cellcolor{gray!20}\textbf{0.423} \\
 &  & Conditional DiffPure & \cellcolor{gray!20}0.440 & \cellcolor{gray!20}0.405 & \cellcolor{gray!20}0.449 & \cellcolor{gray!20}\underline{0.495} & \cellcolor{gray!20}0.461 & \cellcolor{gray!20}0.429 & \cellcolor{gray!20}0.390 & \cellcolor{gray!20}\textbf{0.504} \\
 &  & Gaussian Blur & \cellcolor{gray!20}0.520 & \cellcolor{gray!20}0.353 & \cellcolor{gray!20}0.506 & \cellcolor{gray!20}\textbf{0.546} & \cellcolor{gray!20}0.488 & \cellcolor{gray!20}0.409 & \cellcolor{gray!20}\underline{0.544} & \cellcolor{gray!20}0.511 \\
 &  & img2img & \cellcolor{gray!20}0.400 & \cellcolor{gray!20}0.345 & \cellcolor{gray!20}\underline{0.497} & \cellcolor{gray!20}0.495 & \cellcolor{gray!20}0.487 & \cellcolor{gray!20}0.429 & \cellcolor{gray!20}0.426 & \cellcolor{gray!20}\textbf{0.558} \\
\cmidrule(lr){2-11}
 & \multirow{4}{*}{SD3} & Noisy Upscaling & 0.356 & 0.347 & \underline{0.365} & 0.337 & 0.329 & 0.327 & 0.312 & \textbf{0.438} \\
 &  & Conditional DiffPure & 0.423 & 0.369 & 0.470 & \underline{0.471} & 0.416 & 0.433 & 0.402 & \textbf{0.508} \\
 &  & Gaussian Blur & 0.365 & 0.284 & 0.436 & \underline{0.438} & 0.380 & 0.384 & 0.337 & \textbf{0.511} \\
 &  & img2img & 0.401 & 0.295 & \underline{0.505} & 0.480 & 0.425 & 0.428 & 0.385 & \textbf{0.540} \\
\cmidrule(lr){2-11}
 & \multirow{4}{*}{FLUX.1} & Noisy Upscaling & 0.332 & \underline{0.338} & 0.336 & 0.331 & 0.319 & 0.320 & 0.333 & \textbf{0.453} \\
 &  & Conditional DiffPure & 0.387 & 0.333 & \underline{0.466} & 0.410 & 0.439 & 0.423 & 0.402 & \textbf{0.501} \\
 &  & Gaussian Blur & 0.323 & 0.220 & \underline{0.422} & 0.332 & 0.390 & 0.366 & 0.355 & \textbf{0.521} \\
 &  & img2img & 0.353 & 0.264 & \underline{0.472} & 0.408 & 0.450 & 0.422 & 0.431 & \textbf{0.539} \\
\midrule
\multirow{12}{*}{SD3} & \multirow{4}{*}{SD1.4} & Noisy Upscaling & 0.328 & 0.342 & 0.331 & 0.330 & 0.324 & 0.317 & \underline{0.383} & \textbf{0.438} \\
 &  & Conditional DiffPure & 0.421 & 0.349 & 0.458 & \underline{0.481} & 0.463 & 0.446 & 0.398 & \textbf{0.540} \\
 &  & Gaussian Blur & 0.430 & 0.288 & \underline{0.511} & 0.443 & 0.433 & 0.406 & 0.394 & \textbf{0.526} \\
 &  & img2img & 0.403 & 0.307 & \underline{0.527} & 0.475 & 0.464 & 0.436 & 0.404 & \textbf{0.583} \\
\cmidrule(lr){2-11}
 & \multirow{4}{*}{SD3} & Noisy Upscaling & \cellcolor{gray!20}0.358 & \cellcolor{gray!20}0.333 & \cellcolor{gray!20}\underline{0.369} & \cellcolor{gray!20}0.350 & \cellcolor{gray!20}0.345 & \cellcolor{gray!20}0.317 & \cellcolor{gray!20}0.320 & \cellcolor{gray!20}\textbf{0.432} \\
 &  & Conditional DiffPure & \cellcolor{gray!20}0.459 & \cellcolor{gray!20}0.342 & \cellcolor{gray!20}0.515 & \cellcolor{gray!20}\underline{0.518} & \cellcolor{gray!20}0.458 & \cellcolor{gray!20}0.466 & \cellcolor{gray!20}0.423 & \cellcolor{gray!20}\textbf{0.526} \\
 &  & Gaussian Blur & \cellcolor{gray!20}0.424 & \cellcolor{gray!20}0.306 & \cellcolor{gray!20}0.511 & \cellcolor{gray!20}\textbf{0.605} & \cellcolor{gray!20}\underline{0.519} & \cellcolor{gray!20}0.469 & \cellcolor{gray!20}0.418 & \cellcolor{gray!20}0.504 \\
 &  & img2img & \cellcolor{gray!20}0.419 & \cellcolor{gray!20}0.305 & \cellcolor{gray!20}\underline{0.545} & \cellcolor{gray!20}0.531 & \cellcolor{gray!20}0.474 & \cellcolor{gray!20}0.471 & \cellcolor{gray!20}0.411 & \cellcolor{gray!20}\textbf{0.551} \\
\cmidrule(lr){2-11}
 & \multirow{4}{*}{FLUX.1} & Noisy Upscaling & 0.322 & 0.316 & \underline{0.343} & 0.313 & 0.321 & 0.316 & 0.331 & \textbf{0.471} \\
 &  & Conditional DiffPure & 0.400 & 0.320 & \underline{0.484} & 0.407 & 0.446 & 0.439 & 0.427 & \textbf{0.541} \\
 &  & Gaussian Blur & 0.373 & 0.218 & 0.439 & 0.348 & 0.438 & 0.407 & \underline{0.445} & \textbf{0.534} \\
 &  & img2img & 0.400 & 0.249 & 0.474 & 0.391 & 0.452 & 0.451 & \underline{0.520} & \textbf{0.579} \\
\midrule
\multirow{12}{*}{FLUX.1} & \multirow{4}{*}{SD1.4} & Noisy Upscaling & 0.275 & 0.308 & 0.277 & 0.277 & 0.278 & 0.265 & \underline{0.348} & \textbf{0.389} \\
 &  & Conditional DiffPure & 0.384 & 0.346 & 0.409 & \underline{0.481} & 0.433 & 0.413 & 0.409 & \textbf{0.505} \\
 &  & Gaussian Blur & 0.271 & 0.263 & 0.396 & \underline{0.399} & 0.382 & 0.346 & 0.381 & \textbf{0.487} \\
 &  & img2img & 0.314 & 0.273 & \underline{0.451} & 0.443 & 0.429 & 0.384 & 0.383 & \textbf{0.556} \\
\cmidrule(lr){2-11}
 & \multirow{4}{*}{SD3} & Noisy Upscaling & 0.293 & 0.290 & \underline{0.302} & 0.293 & 0.288 & 0.267 & 0.254 & \textbf{0.379} \\
 &  & Conditional DiffPure & 0.401 & 0.332 & \underline{0.464} & \textbf{0.478} & 0.434 & 0.429 & 0.398 & \textbf{0.478} \\
 &  & Gaussian Blur & 0.318 & 0.255 & 0.416 & \underline{0.421} & 0.408 & 0.368 & 0.302 & \textbf{0.463} \\
 &  & img2img & 0.359 & 0.271 & \underline{0.496} & 0.460 & 0.431 & 0.406 & 0.342 & \textbf{0.514} \\
\cmidrule(lr){2-11}
 & \multirow{4}{*}{FLUX.1} & Noisy Upscaling & \cellcolor{gray!20}0.267 & \cellcolor{gray!20}0.268 & \cellcolor{gray!20}0.284 & \cellcolor{gray!20}0.261 & \cellcolor{gray!20}0.270 & \cellcolor{gray!20}0.268 & \cellcolor{gray!20}\underline{0.285} & \cellcolor{gray!20}\textbf{0.432} \\
 &  & Conditional DiffPure & \cellcolor{gray!20}0.388 & \cellcolor{gray!20}0.301 & \cellcolor{gray!20}\underline{0.430} & \cellcolor{gray!20}0.365 & \cellcolor{gray!20}0.398 & \cellcolor{gray!20}0.404 & \cellcolor{gray!20}0.366 & \cellcolor{gray!20}\textbf{0.513} \\
 &  & Gaussian Blur & \cellcolor{gray!20}0.380 & \cellcolor{gray!20}0.193 & \cellcolor{gray!20}\underline{0.440} & \cellcolor{gray!20}0.283 & \cellcolor{gray!20}0.379 & \cellcolor{gray!20}0.377 & \cellcolor{gray!20}0.437 & \cellcolor{gray!20}\textbf{0.509} \\
 &  & img2img & \cellcolor{gray!20}0.390 & \cellcolor{gray!20}0.210 & \cellcolor{gray!20}\underline{0.490} & \cellcolor{gray!20}0.334 & \cellcolor{gray!20}0.407 & \cellcolor{gray!20}0.413 & \cellcolor{gray!20}0.453 & \cellcolor{gray!20}\textbf{0.551} \\
\bottomrule
\end{tabular}%
}
\end{table}

\subsection{Transferability Evaluation across Different VAE}

The VAEs of SD1.4, SD3, and FLUX.1 share the same hierarchical encoder backbone despite having different latent interfaces.
Each encoder consists of an input convolution, four encoder down blocks, and a middle block. Each down block contains two residual units, and the first three blocks are followed by a $2\times$ spatial downsampler.
Their channel widths are identically configured as $128$, $256$, $512$, and $512$.
The middle block preserves the final spatial resolution and contains residual units and a self-attention layer.
Consequently, for the common $512\times512$ input resolution used in our
analysis, all three encoders produce spatially and channel-wise matched intermediate representations.

However, diffusion models are not limited to the KL-based encoders used by SD1.4~\citep{sd14}, SD3~\citep{sd3}, and FLUX.1~\citep{flux}.
As summarized in Tab.~\ref{tab:kind}, Kandinsky 2.2~\citep{kind23} and Kandinsky 3~\citep{kind3} instead employ structurally distinct MoVQ-based vector-quantized encoders with different channel dimensions.
We therefore extend our black-box evaluation to these models.
As shown in Tab.~\ref{tab:kind_i2i}, our method consistently maintains the strongest overall transfer performance, especially in LPIPS~\citep{lpips}, across these heterogeneous encoder targets.

\begin{figure*}[t]
\centering

\begin{subfigure}[t]{0.48\textwidth}
    \centering
    \includegraphics[width=\linewidth]{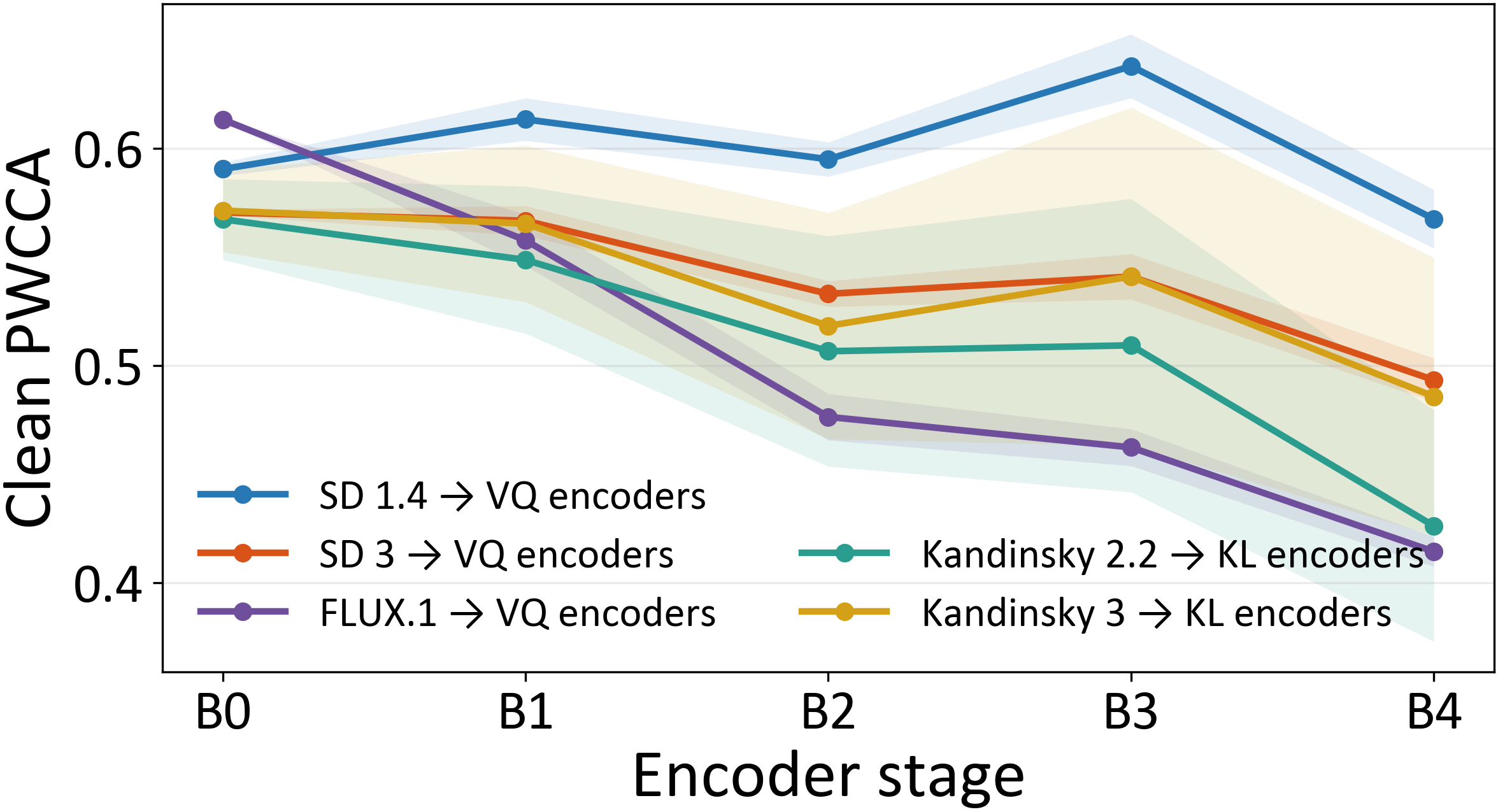}
    \vspace{-5mm}
    \caption{Clean-PWCCA between KL and VQ encoders.}
    \label{fig:kind_pw}
\end{subfigure}
\begin{subfigure}[t]{0.48\textwidth}
    \centering
    \includegraphics[width=\linewidth]{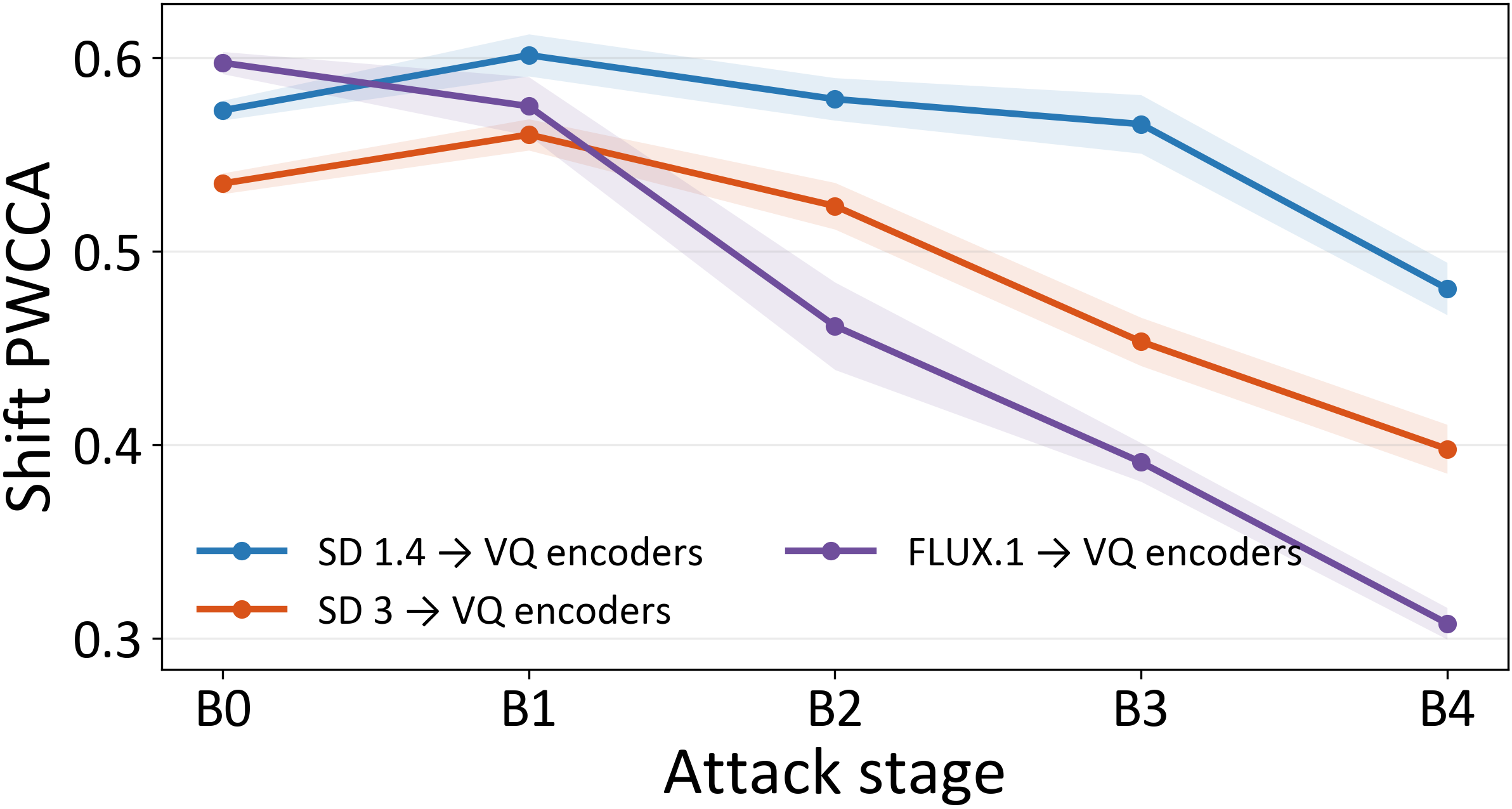}
    \vspace{-5mm}
    \caption{Shift-PWCCA from KL to VQ encoders}
    \label{fig:kind_shift_pw}
\end{subfigure}

\vspace{-2mm}
\caption{Cross-family representation correspondence between KL and VQ encoders.
(a) \textit{Clean}-PWCCA measures correspondence between clean encoder
representations. For each source encoder, results are averaged over target
encoders from the opposite family.
(b) \textit{Shift}-PWCCA measures correspondence between
perturbation-induced representation shifts, where attacks generated using
SD1.4, SD3, and FLUX.1 are evaluated on Kandinsky 2.2 and Kandinsky 3.
Shaded regions denote the population standard deviation across target
encoders.
}
\label{fig:kind_anal}
\vspace{-0.1cm}
\vspace{-1mm}
\end{figure*}

To verify that the observed transferability reflects shared representations rather than only downstream performance, we repeat the \textit{clean}- and \textit{shift}-PWCCA analyses from Sec.~\ref{sec:anal_1} across the KL and VQ encoders.
As shown in Fig.~\ref{fig:kind_pw}, \textit{clean}-PWCCA generally favors early encoder stages, although SD1.4 exhibits a less consistent depth-wise trend.
More importantly, \textit{shift}-PWCCA in Fig.~\ref{fig:kind_shift_pw} exhibits an early-stage advantage in most cases, suggesting that perturbation-induced changes generally transfer more effectively at earlier representations.
These results extend the early-stage transfer advantage beyond KL-based VAEs to VQ-based latent encoders.
We emphasize, however, that this consistency across the evaluated architectures does not establish the same depth-wise behavior for all generative models or encoder designs.

\begin{table}[h]
\centering
\caption{
Model and latent-interface characteristics of the pipelines used in our controlled depth-wise analysis.
Stage resolutions are measured at the final residual-unit output before the optional stage downsampler, using a $512\times512$ input.
$\dagger$ denotes the latent scaling and shift factors applied at the VAE--diffusion-model interface; these factors do not affect the intermediate encoder features used in our blockwise analysis.}
\vspace{-3mm}
\label{tab:vae_structures}
\resizebox{\columnwidth}{!}{%
\begin{tabular}{lccccc}
\toprule
Property
& SD1.4
& SD3
& FLUX.1
& Kandinsky 2.2
& Kandinsky 3 \\
\midrule

Latent autoencoder
& AutoencoderKL
& AutoencoderKL
& AutoencoderKL
& VQModel (MoVQ)
& VQModel (MoVQ) \\

Latent channels
& 4
& 16
& 16
& 4
& 4 \\

Latent scaling factor$^\dagger$
& 0.18215
& 1.5305
& 0.3611
& 0.18215
& 0.18215 \\

Latent shift factor$^\dagger$
& 0
& 0.0609
& 0.1159
& --
& -- \\

Denoiser backbone
& U-Net
& MMDiT
& Flux Transformer
& U-Net
& Kandinsky3 U-Net \\

Generative formulation
& Latent diffusion
& Rectified flow
& Rectified flow
& Latent diffusion
& Latent diffusion \\

\midrule

Analyzed stages
& \multicolumn{5}{c}{B0--B3 + B4 (Mid)} \\

Stage widths (B0--B4)
& 128/256/512/512/512
& 128/256/512/512/512
& 128/256/512/512/512
& 128/256/256/512/512
& 256/512/512/1024/1024 \\

Spatial resolution (B0--B4)
& \multicolumn{5}{c}{$512^2/256^2/128^2/64^2/64^2$} \\

\bottomrule
\end{tabular}}
\label{tab:kind}
\vspace{-1mm}
\end{table}

\begin{table*}[t]
\centering
\caption{Transferability to unseen Kandinsky I2I models. PSNR and LPIPS compare the clean and protected editing outputs, while CLIP compares the original input and protected output.}
\label{tab:kandinsky_blackbox_transfer}
\resizebox{\linewidth}{!}{%
\begin{tabular}{lllcccccccc}
\toprule
Target & Surrogate & Metric & AP & UniDef & BG & DS & PG & ES & PID & Ours \\
\midrule
\multirow{9}{*}{Kandinsky 2.2} & \multirow{3}{*}{SD1.4} & PSNR $\downarrow$ & 21.86 & 22.19 & 25.33 & 22.02 & 22.23 & \underline{20.67} & 21.99 & \textbf{20.57} \\
 &  & CLIP $\downarrow$ & 0.687 & 0.688 & \underline{0.687} & 0.688 & \textbf{0.687} & 0.689 & 0.689 & 0.689 \\
 &  & LPIPS $\uparrow$ & 0.300 & 0.251 & 0.152 & 0.294 & 0.259 & \underline{0.368} & 0.304 & \textbf{0.382} \\
\cmidrule(lr){2-11}
 & \multirow{3}{*}{SD3} & PSNR $\downarrow$ & 22.00 & 23.70 & 26.76 & 21.79 & 21.70 & \textbf{20.78} & 22.00 & \underline{20.83} \\
 &  & CLIP $\downarrow$ & 0.686 & 0.690 & 0.690 & 0.687 & \textbf{0.685} & \underline{0.686} & 0.688 & 0.688 \\
 &  & LPIPS $\uparrow$ & 0.295 & 0.241 & 0.123 & 0.319 & 0.267 & \underline{0.362} & 0.291 & \textbf{0.367} \\
\cmidrule(lr){2-11}
 & \multirow{3}{*}{FLUX.1} & PSNR $\downarrow$ & 22.44 & 23.17 & 29.54 & \underline{22.43} & 23.34 & 24.21 & 22.99 & \textbf{20.58} \\
 &  & CLIP $\downarrow$ & 0.688 & 0.686 & 0.688 & 0.688 & \textbf{0.684} & 0.689 & \underline{0.685} & 0.690 \\
 &  & LPIPS $\uparrow$ & 0.273 & 0.245 & 0.082 & \underline{0.296} & 0.203 & 0.206 & 0.266 & \textbf{0.376} \\
\midrule
\multirow{9}{*}{Kandinsky 3} & \multirow{3}{*}{SD1.4} & PSNR $\downarrow$ & 24.77 & 24.93 & 27.88 & 23.77 & 24.56 & \underline{23.20} & 24.59 & \textbf{23.02} \\
 &  & CLIP $\downarrow$ & 0.889 & 0.881 & 0.910 & 0.880 & 0.885 & \underline{0.874} & 0.883 & \textbf{0.873} \\
 &  & LPIPS $\uparrow$ & 0.367 & 0.345 & 0.171 & 0.423 & 0.393 & \underline{0.470} & 0.402 & \textbf{0.498} \\
\cmidrule(lr){2-11}
 & \multirow{3}{*}{SD3} & PSNR $\downarrow$ & 25.00 & 27.05 & 28.64 & \underline{23.41} & 24.91 & \textbf{23.22} & 24.56 & 23.62 \\
 &  & CLIP $\downarrow$ & 0.889 & 0.908 & 0.913 & 0.886 & 0.899 & \textbf{0.875} & 0.888 & \underline{0.883} \\
 &  & LPIPS $\uparrow$ & 0.365 & 0.282 & 0.123 & \textbf{0.470} & 0.304 & 0.462 & 0.384 & \underline{0.463} \\
\cmidrule(lr){2-11}
 & \multirow{3}{*}{FLUX.1} & PSNR $\downarrow$ & 26.03 & 26.90 & 32.43 & \underline{24.21} & 25.84 & 27.64 & 25.84 & \textbf{23.26} \\
 &  & CLIP $\downarrow$ & 0.899 & 0.904 & 0.917 & \underline{0.886} & 0.908 & 0.909 & 0.897 & \textbf{0.885} \\
 &  & LPIPS $\uparrow$ & 0.319 & 0.290 & 0.056 & \underline{0.439} & 0.231 & 0.244 & 0.338 & \textbf{0.482} \\
\bottomrule
\end{tabular}}
\label{tab:kind_i2i}
\end{table*}

\begin{table*}[t!]
\centering
\renewcommand{\arraystretch}{0.8}
\caption{Black-box comparison on DeepFloyd IF (LPIPS $\uparrow$).}
\vspace{-3mm}
\label{tab:deepfloyd_comparison}
\resizebox{0.7\linewidth}{!}{%
\begin{tabular}{lcccccccc}
\toprule
Surrogate & AP & UniDef & BG & DS & PG & ES & PID & Ours \\
\midrule
SD1.4
& 0.125 & 0.171 & \textbf{0.192} & 0.102
& 0.156 & 0.130 & 0.127 & \underline{0.176} \\
SD3
& 0.149 & 0.092 & \textbf{0.219} & 0.112
& 0.155 & 0.128 & 0.137 & \underline{0.164} \\
FLUX.1
& 0.115 & 0.116 & \textbf{0.225} & 0.098
& 0.131 & 0.106 & 0.092 & \underline{0.136} \\
\bottomrule
\end{tabular}}
\vspace{-3mm}
\end{table*}

\begin{table}[t!]
\centering
\renewcommand{\arraystretch}{0.8}
\caption{Depth-wise evaluation on DeepFloyd IF (LPIPS $\uparrow$).}
\vspace{-3mm}
\label{tab:deepfloyd_depth}
\resizebox{0.6\linewidth}{!}{%
\begin{tabular}{lcccccc}
\toprule
Surrogate & B0 & B1 & B2 & B3 & B4 & Latent \\
\midrule
SD1.4
& \textbf{0.176} & 0.165 & 0.153 & 0.145 & 0.129 & 0.130 \\
SD3
& \textbf{0.164} & 0.128 & 0.148 & 0.145 & 0.123 & 0.125 \\
FLUX.1
& \textbf{0.136} & 0.112 & 0.118 & 0.105 & 0.094 & 0.104 \\
\bottomrule
\end{tabular}}
\vspace{-3mm}
\end{table}
\begin{table}[t!]
\centering
\renewcommand{\arraystretch}{0.8}
\caption{Depth-wise attack transferability to Kandinsky models
(LPIPS $\uparrow$).}
\vspace{-3mm}
\label{tab:kandinsky_depth}
\resizebox{0.6\linewidth}{!}{%
\begin{tabular}{llccccc}
\toprule
Target & Surrogate & B0 & B1 & B2 & B3 & B4 \\
\midrule
\multirow{3}{*}{Kandinsky 2.2}
& SD1.4
& \textbf{0.382} & 0.339 & 0.323 & 0.276 & 0.288 \\
& SD3
& 0.367 & \textbf{0.391} & 0.365 & 0.289 & 0.311 \\
& FLUX.1
& \textbf{0.376} & 0.352 & 0.309 & 0.252 & 0.278 \\
\midrule
\multirow{3}{*}{Kandinsky 3}
& SD1.4
& \textbf{0.498} & 0.479 & 0.457 & 0.361 & 0.369 \\
& SD3
& 0.463 & \textbf{0.513} & 0.489 & 0.409 & 0.421 \\
& FLUX.1
& \textbf{0.482} & 0.467 & 0.424 & 0.344 & 0.351 \\
\bottomrule
\end{tabular}}
\vspace{-3mm}
\end{table}

\subsection{Transferability Evaluation on VAE-free Diffusion Model}
Although our method is designed for latent diffusion models, we further investigate its black-box transferability to DeepFloyd IF, a pixel-space diffusion model that does not employ a VAE.
As shown in Table~\ref{tab:deepfloyd_comparison}, BlurGuard achieves the highest LPIPS, potentially due to its low-frequency perturbation design and the direct processing of perturbed images in pixel space. Nevertheless, our method consistently achieves the second-highest LPIPS across all three surrogate models, outperforming the remaining baselines.

We further investigate whether the transferability advantage of targeting early encoder representations extends to VAE-free diffusion models. As shown in Table~\ref{tab:deepfloyd_depth}, perturbations optimized at B0 consistently achieve the highest LPIPS across all three surrogates, outperforming those optimized at deeper encoder stages and the final latent representation. These results suggest that the transferability advantage of targeting early encoder representations is not limited to latent diffusion models.

\begin{table}[t!]
\centering
\renewcommand{\arraystretch}{0.8}
\caption{Comparison with PCA~\citep{pca-attack} and DiffusionGuard~\citep{diffguard} (LPIPS $\uparrow$).}
\vspace{-3mm}
\label{tab:pca_diffusionguard}
\resizebox{0.8\linewidth}{!}{%
\begin{tabular}{llcccc}
\toprule
Setting & Surrogate $\rightarrow$ Target
& PCA+ & PCA$-$ & DiffusionGuard & Ours \\
\midrule
\multirow{3}{*}{White-box}
& SD1.4 $\rightarrow$ SD1.4
& \underline{0.580} & \textbf{0.592} & 0.406 & 0.553 \\
& SD3 $\rightarrow$ SD3
& 0.473 & \textbf{0.609} & 0.523 & \underline{0.563} \\
& FLUX.1 $\rightarrow$ FLUX.1
& 0.521 & \textbf{0.583} & 0.489 & \underline{0.558} \\
\midrule
\multirow{6}{*}{Black-box}
& SD1.4 $\rightarrow$ SD3
& 0.416 & \underline{0.553} & 0.419 & \textbf{0.593} \\
& SD1.4 $\rightarrow$ FLUX.1
& 0.387 & \underline{0.468} & 0.382 & \textbf{0.567} \\
& SD3 $\rightarrow$ SD1.4
& 0.391 & \underline{0.479} & 0.346 & \textbf{0.540} \\
& SD3 $\rightarrow$ FLUX.1
& 0.373 & \textbf{0.529} & 0.418 & \underline{0.523} \\
& FLUX.1 $\rightarrow$ SD1.4
& \underline{0.456} & 0.450 & 0.431 & \textbf{0.546} \\
& FLUX.1 $\rightarrow$ SD3
& 0.489 & \underline{0.493} & 0.484 & \textbf{0.585} \\
\bottomrule
\end{tabular}}
\vspace{-3mm}
\end{table}

\subsection{Comparison with Additional Baselines}

We further compare our method with PCA and DiffusionGuard to examine the effectiveness of targeting early VAE encoder representations. PCA targets the final encoder output by manipulating the posterior mean and variance, whereas DiffusionGuard targets the first diffusion denoising step by maximizing the norm of the predicted noise. In contrast, our method targets early intermediate representations within the VAE encoder.

As shown in Table~\ref{tab:pca_diffusionguard}, although PCA achieves stronger white-box protection, our method achieves superior overall black-box performance. Moreover, our method consistently outperforms DiffusionGuard across all black-box settings. These results further support the effectiveness of targeting early encoder representations over final encoder outputs or denoiser representations for cross-model transferability.

\begin{table*}[t]
\centering
\caption{Purification robustness results for I2I. Values are LPIPS after purification; higher values indicate stronger protection.}
\label{tab:i2i_puri_lpips_unmatched_bicubic_crop_rms12}
\resizebox{\linewidth}{!}{%
\begin{tabular}{lllcccccccc}
\toprule
Target & Surrogate & Purification & PG & BG & DS & ES & PID & AP & UniDef & Ours \\
\midrule
\multirow{12}{*}{SD1.4}
 & \multirow{4}{*}{SD1.4} & JPEG & \cellcolor{gray!15} 0.406 & \cellcolor{gray!15} 0.379 & \cellcolor{gray!15} 0.452 & \cellcolor{gray!15} \underline{0.525} & \cellcolor{gray!15} 0.448 & \cellcolor{gray!15} 0.382 & \cellcolor{gray!15} 0.496 & \cellcolor{gray!15} \textbf{0.549} \\
 &  & AdvClean & \cellcolor{gray!15} 0.464 & \cellcolor{gray!15} 0.378 & \cellcolor{gray!15} 0.510 & \cellcolor{gray!15} \underline{0.514} & \cellcolor{gray!15} 0.390 & \cellcolor{gray!15} 0.339 & \cellcolor{gray!15} 0.485 & \cellcolor{gray!15} \textbf{0.538} \\
 &  & Crop\&Resize & \cellcolor{gray!15} 0.466 & \cellcolor{gray!15} 0.354 & \cellcolor{gray!15} 0.496 & \cellcolor{gray!15} \underline{0.501} & \cellcolor{gray!15} 0.486 & \cellcolor{gray!15} 0.412 & \cellcolor{gray!15} 0.416 & \cellcolor{gray!15} \textbf{0.516} \\
 &  & GridPure & \cellcolor{gray!15} 0.452 & \cellcolor{gray!15} 0.441 & \cellcolor{gray!15} 0.469 & \cellcolor{gray!15} 0.463 & \cellcolor{gray!15} 0.345 & \cellcolor{gray!15} 0.363 & \cellcolor{gray!15} \underline{0.481} & \cellcolor{gray!15} \textbf{0.487} \\
\cmidrule(lr){2-11}
 & \multirow{4}{*}{SD3} & JPEG & 0.363 & 0.338 & \underline{0.530} & 0.452 & 0.385 & 0.368 & 0.301 & \textbf{0.532} \\
 &  & AdvClean & 0.372 & 0.351 & \underline{0.465} & 0.407 & 0.319 & 0.317 & 0.290 & \textbf{0.535} \\
 &  & Crop\&Resize & 0.369 & 0.290 & \underline{0.474} & 0.454 & 0.416 & 0.418 & 0.356 & \textbf{0.507} \\
 &  & GridPure & 0.410 & 0.407 & \underline{0.460} & 0.394 & 0.343 & 0.347 & 0.352 & \textbf{0.473} \\
\cmidrule(lr){2-11}
 & \multirow{4}{*}{FLUX.1} & JPEG & 0.319 & 0.303 & \underline{0.483} & 0.321 & 0.372 & 0.356 & 0.300 & \textbf{0.535} \\
 &  & AdvClean & 0.330 & 0.333 & \underline{0.448} & 0.331 & 0.332 & 0.316 & 0.319 & \textbf{0.537} \\
 &  & Crop\&Resize & 0.326 & 0.242 & \underline{0.460} & 0.399 & 0.420 & 0.424 & 0.401 & \textbf{0.510} \\
 &  & GridPure & 0.379 & 0.385 & \underline{0.416} & 0.368 & 0.353 & 0.357 & 0.340 & \textbf{0.494} \\
\midrule
\multirow{12}{*}{SD3}
 & \multirow{4}{*}{SD1.4} & JPEG & 0.365 & 0.329 & 0.473 & \underline{0.483} & 0.455 & 0.419 & 0.396 & \textbf{0.586} \\
 &  & AdvClean & 0.405 & 0.363 & \underline{0.530} & 0.428 & 0.363 & 0.338 & 0.357 & \textbf{0.579} \\
 &  & Crop\&Resize & 0.404 & 0.280 & \underline{0.498} & 0.453 & 0.450 & 0.425 & 0.381 & \textbf{0.541} \\
 &  & GridPure & 0.385 & 0.387 & \underline{0.484} & 0.382 & 0.343 & 0.329 & 0.385 & \textbf{0.565} \\
\cmidrule(lr){2-11}
 & \multirow{4}{*}{SD3} & JPEG & \cellcolor{gray!15} 0.415 & \cellcolor{gray!15} 0.322 & \cellcolor{gray!15} \textbf{0.596} & \cellcolor{gray!15} 0.556 & \cellcolor{gray!15} 0.478 & \cellcolor{gray!15} 0.460 & \cellcolor{gray!15} 0.395 & \cellcolor{gray!15} \underline{0.561} \\
 &  & AdvClean & \cellcolor{gray!15} 0.435 & \cellcolor{gray!15} 0.348 & \cellcolor{gray!15} 0.557 & \cellcolor{gray!15} \textbf{0.565} & \cellcolor{gray!15} 0.439 & \cellcolor{gray!15} 0.404 & \cellcolor{gray!15} 0.359 & \cellcolor{gray!15} \underline{0.563} \\
 &  & Crop\&Resize & \cellcolor{gray!15} 0.412 & \cellcolor{gray!15} 0.286 & \cellcolor{gray!15} \underline{0.533} & \cellcolor{gray!15} \textbf{0.549} & \cellcolor{gray!15} 0.472 & \cellcolor{gray!15} 0.486 & \cellcolor{gray!15} 0.402 & \cellcolor{gray!15} 0.525 \\
 &  & GridPure & \cellcolor{gray!15} 0.440 & \cellcolor{gray!15} 0.371 & \cellcolor{gray!15} \textbf{0.541} & \cellcolor{gray!15} 0.496 & \cellcolor{gray!15} 0.379 & \cellcolor{gray!15} 0.346 & \cellcolor{gray!15} 0.361 & \cellcolor{gray!15} \underline{0.539} \\
\cmidrule(lr){2-11}
 & \multirow{4}{*}{FLUX.1} & JPEG & 0.360 & 0.282 & \underline{0.519} & 0.368 & 0.433 & 0.417 & 0.403 & \textbf{0.579} \\
 &  & AdvClean & 0.333 & 0.337 & \underline{0.473} & 0.332 & 0.374 & 0.354 & 0.464 & \textbf{0.578} \\
 &  & Crop\&Resize & 0.377 & 0.218 & \underline{0.476} & 0.385 & 0.453 & 0.429 & 0.456 & \textbf{0.542} \\
 &  & GridPure & 0.386 & 0.366 & \underline{0.473} & 0.357 & 0.351 & 0.353 & 0.446 & \textbf{0.563} \\
\midrule
\multirow{12}{*}{FLUX.1}
 & \multirow{4}{*}{SD1.4} & JPEG & 0.283 & 0.302 & 0.390 & \underline{0.440} & 0.407 & 0.351 & 0.354 & \textbf{0.547} \\
 &  & AdvClean & 0.273 & 0.301 & \underline{0.425} & 0.370 & 0.313 & 0.268 & 0.290 & \textbf{0.545} \\
 &  & Crop\&Resize & 0.303 & 0.253 & 0.368 & \underline{0.412} & 0.406 & 0.390 & 0.347 & \textbf{0.520} \\
 &  & GridPure & 0.262 & 0.336 & 0.341 & 0.308 & 0.261 & 0.250 & \underline{0.355} & \textbf{0.505} \\
\cmidrule(lr){2-11}
 & \multirow{4}{*}{SD3} & JPEG & 0.343 & 0.284 & \textbf{0.521} & 0.451 & 0.408 & 0.371 & 0.316 & \underline{0.512} \\
 &  & AdvClean & 0.331 & 0.283 & \underline{0.452} & 0.392 & 0.287 & 0.294 & 0.265 & \textbf{0.513} \\
 &  & Crop\&Resize & 0.331 & 0.238 & \underline{0.451} & 0.441 & 0.435 & 0.401 & 0.312 & \textbf{0.483} \\
 &  & GridPure & 0.370 & 0.311 & \underline{0.429} & 0.350 & 0.289 & 0.257 & 0.274 & \textbf{0.461} \\
\cmidrule(lr){2-11}
 & \multirow{4}{*}{FLUX.1} & JPEG & \cellcolor{gray!15} 0.328 & \cellcolor{gray!15} 0.240 & \cellcolor{gray!15} \underline{0.481} & \cellcolor{gray!15} 0.313 & \cellcolor{gray!15} 0.345 & \cellcolor{gray!15} 0.375 & \cellcolor{gray!15} 0.327 & \cellcolor{gray!15} \textbf{0.546} \\
 &  & AdvClean & \cellcolor{gray!15} 0.282 & \cellcolor{gray!15} 0.256 & \cellcolor{gray!15} \underline{0.441} & \cellcolor{gray!15} 0.273 & \cellcolor{gray!15} 0.311 & \cellcolor{gray!15} 0.311 & \cellcolor{gray!15} 0.425 & \cellcolor{gray!15} \textbf{0.546} \\
 &  & Crop\&Resize & \cellcolor{gray!15} 0.329 & \cellcolor{gray!15} 0.177 & \cellcolor{gray!15} \underline{0.431} & \cellcolor{gray!15} 0.340 & \cellcolor{gray!15} 0.388 & \cellcolor{gray!15} 0.404 & \cellcolor{gray!15} 0.359 & \cellcolor{gray!15} \textbf{0.517} \\
 &  & GridPure & \cellcolor{gray!15} 0.327 & \cellcolor{gray!15} 0.299 & \cellcolor{gray!15} \underline{0.380} & \cellcolor{gray!15} 0.288 & \cellcolor{gray!15} 0.288 & \cellcolor{gray!15} 0.283 & \cellcolor{gray!15} 0.369 & \cellcolor{gray!15} \textbf{0.520} \\
\bottomrule
\end{tabular}}
\end{table*}

\begin{table*}[t]
\centering
\caption{Purification robustness results for inpainting. Values are LPIPS after purification; higher values indicate stronger protection.}
\label{tab:inpainting_puri_lpips_unmatched_bicubic_crop_rms12}
\resizebox{\linewidth}{!}{%
\begin{tabular}{lllcccccccc}
\toprule
Target & Surrogate & Purification & AP & UniDef & BG & DS & PG & ES & PID & Ours \\
\midrule
\multirow{12}{*}{SD-Inpaint}
 & \multirow{4}{*}{SD1.4} & JPEG & 0.388 & 0.432 & 0.231 & 0.431 & 0.352 & \underline{0.454} & 0.439 & \textbf{0.537} \\
 &  & AdvClean & 0.393 & 0.386 & 0.377 & \underline{0.473} & 0.419 & 0.454 & 0.433 & \textbf{0.526} \\
 &  & Crop\&Resize & 0.449 & 0.456 & 0.178 & 0.462 & 0.458 & 0.501 & \underline{0.508} & \textbf{0.522} \\
 &  & GridPure & 0.313 & 0.377 & 0.332 & \underline{0.418} & 0.367 & 0.407 & 0.333 & \textbf{0.487} \\
\cmidrule(lr){2-11}
 & \multirow{4}{*}{SD3} & JPEG & 0.388 & 0.321 & 0.238 & \textbf{0.519} & 0.355 & 0.470 & 0.425 & \underline{0.493} \\
 &  & AdvClean & 0.386 & 0.303 & 0.385 & \underline{0.460} & 0.368 & 0.448 & 0.390 & \textbf{0.496} \\
 &  & Crop\&Resize & 0.437 & 0.362 & 0.201 & 0.490 & 0.392 & \textbf{0.527} & \underline{0.513} & 0.497 \\
 &  & GridPure & 0.339 & 0.318 & 0.334 & \underline{0.439} & 0.373 & 0.391 & 0.368 & \textbf{0.459} \\
\cmidrule(lr){2-11}
 & \multirow{4}{*}{FLUX.1} & JPEG & 0.358 & 0.310 & 0.193 & \underline{0.487} & 0.302 & 0.300 & 0.389 & \textbf{0.538} \\
 &  & AdvClean & 0.362 & 0.327 & 0.364 & \underline{0.409} & 0.279 & 0.362 & 0.357 & \textbf{0.526} \\
 &  & Crop\&Resize & 0.398 & 0.367 & 0.112 & \underline{0.455} & 0.352 & 0.341 & 0.453 & \textbf{0.516} \\
 &  & GridPure & 0.307 & 0.321 & 0.316 & \underline{0.383} & 0.312 & 0.311 & 0.302 & \textbf{0.506} \\
\midrule
\multirow{12}{*}{FLUX-Fill}
 & \multirow{4}{*}{SD1.4} & JPEG & 0.380 & 0.363 & 0.244 & 0.427 & 0.328 & 0.428 & \underline{0.433} & \textbf{0.555} \\
 &  & AdvClean & 0.350 & 0.302 & 0.322 & \underline{0.427} & 0.304 & 0.419 & 0.395 & \textbf{0.539} \\
 &  & Crop\&Resize & 0.383 & 0.385 & 0.169 & 0.400 & 0.324 & 0.422 & \underline{0.435} & \textbf{0.509} \\
 &  & GridPure & 0.238 & 0.308 & 0.286 & \underline{0.349} & 0.247 & 0.280 & 0.265 & \textbf{0.478} \\
\cmidrule(lr){2-11}
 & \multirow{4}{*}{SD3} & JPEG & 0.385 & 0.317 & 0.230 & \textbf{0.554} & 0.337 & 0.447 & 0.414 & \underline{0.528} \\
 &  & AdvClean & 0.351 & 0.286 & 0.311 & \underline{0.472} & 0.344 & 0.422 & 0.366 & \textbf{0.525} \\
 &  & Crop\&Resize & 0.401 & 0.308 & 0.181 & \underline{0.473} & 0.325 & 0.461 & 0.446 & \textbf{0.498} \\
 &  & GridPure & 0.252 & 0.238 & 0.258 & \underline{0.426} & 0.314 & 0.334 & 0.291 & \textbf{0.496} \\
\cmidrule(lr){2-11}
 & \multirow{4}{*}{FLUX.1} & JPEG & 0.376 & 0.295 & 0.194 & \underline{0.485} & 0.303 & 0.291 & 0.379 & \textbf{0.556} \\
 &  & AdvClean & 0.340 & 0.320 & 0.285 & \underline{0.417} & 0.273 & 0.303 & 0.346 & \textbf{0.545} \\
 &  & Crop\&Resize & 0.377 & 0.322 & 0.113 & \underline{0.422} & 0.296 & 0.310 & 0.406 & \textbf{0.510} \\
 &  & GridPure & 0.251 & 0.270 & 0.241 & \underline{0.371} & 0.242 & 0.244 & 0.228 & \textbf{0.498} \\
\bottomrule
\end{tabular}}
\end{table*}

\begin{table*}[t!]
\centering
\caption{Purification robustness results for instruction editing. Values are LPIPS after purification; higher values indicate stronger protection.}
\label{tab:instruct_puri_lpips_unmatched_bicubic_crop_rms12}
\resizebox{\linewidth}{!}{%
\begin{tabular}{lllcccccccc}
\toprule
Target & Surrogate & Purification & AP & UniDef & BG & DS & PG & ES & PID & Ours \\
\midrule
\multirow{12}{*}{IP2P}
 & \multirow{4}{*}{SD1.4} & JPEG & 0.393 & 0.474 & 0.318 & 0.416 & 0.381 & \textbf{0.492} & 0.421 & \underline{0.488} \\
 &  & AdvClean & 0.361 & 0.459 & 0.313 & 0.468 & 0.389 & \textbf{0.506} & 0.379 & \underline{0.494} \\
 &  & Crop\&Resize & 0.430 & 0.447 & 0.261 & 0.430 & 0.425 & \textbf{0.507} & 0.450 & \underline{0.483} \\
 &  & GridPure & 0.319 & 0.426 & 0.360 & 0.425 & 0.368 & \underline{0.444} & 0.348 & \textbf{0.462} \\
\cmidrule(lr){2-11}
 & \multirow{4}{*}{SD3} & JPEG & 0.365 & 0.298 & 0.264 & \textbf{0.484} & 0.341 & 0.451 & 0.409 & \underline{0.453} \\
 &  & AdvClean & 0.330 & 0.289 & 0.271 & \underline{0.447} & 0.348 & 0.427 & 0.356 & \textbf{0.462} \\
 &  & Crop\&Resize & 0.408 & 0.314 & 0.226 & 0.450 & 0.341 & \textbf{0.482} & 0.444 & \underline{0.463} \\
 &  & GridPure & 0.313 & 0.292 & 0.315 & \underline{0.422} & 0.374 & 0.407 & 0.353 & \textbf{0.426} \\
\cmidrule(lr){2-11}
 & \multirow{4}{*}{FLUX.1} & JPEG & 0.341 & 0.321 & 0.231 & \underline{0.424} & 0.284 & 0.308 & 0.365 & \textbf{0.494} \\
 &  & AdvClean & 0.313 & 0.341 & 0.260 & \underline{0.398} & 0.282 & 0.297 & 0.324 & \textbf{0.490} \\
 &  & Crop\&Resize & 0.375 & 0.357 & 0.140 & \underline{0.418} & 0.290 & 0.293 & 0.393 & \textbf{0.463} \\
 &  & GridPure & 0.300 & 0.341 & 0.296 & \underline{0.373} & 0.321 & 0.296 & 0.320 & \textbf{0.476} \\
\midrule
\multirow{12}{*}{FLUX-Kontext}
 & \multirow{4}{*}{SD1.4} & JPEG & 0.315 & 0.370 & 0.278 & 0.348 & 0.325 & \underline{0.383} & 0.351 & \textbf{0.427} \\
 &  & AdvClean & 0.313 & 0.345 & 0.263 & 0.356 & 0.336 & \underline{0.359} & 0.323 & \textbf{0.419} \\
 &  & Crop\&Resize & 0.345 & 0.367 & 0.238 & 0.365 & 0.361 & \underline{0.377} & 0.353 & \textbf{0.405} \\
 &  & GridPure & 0.286 & 0.364 & 0.311 & 0.356 & 0.310 & \underline{0.370} & 0.306 & \textbf{0.405} \\
\cmidrule(lr){2-11}
 & \multirow{4}{*}{SD3} & JPEG & 0.344 & 0.284 & 0.244 & \textbf{0.397} & 0.318 & 0.391 & 0.350 & \underline{0.394} \\
 &  & AdvClean & 0.321 & 0.263 & 0.236 & 0.349 & 0.308 & \underline{0.379} & 0.313 & \textbf{0.390} \\
 &  & Crop\&Resize & \underline{0.359} & 0.269 & 0.208 & 0.346 & 0.316 & \textbf{0.394} & \underline{0.359} & \underline{0.359} \\
 &  & GridPure & 0.293 & 0.255 & 0.267 & 0.342 & 0.324 & \underline{0.360} & 0.310 & \textbf{0.369} \\
\cmidrule(lr){2-11}
 & \multirow{4}{*}{FLUX.1} & JPEG & 0.319 & 0.326 & 0.219 & \underline{0.356} & 0.268 & 0.289 & 0.309 & \textbf{0.432} \\
 &  & AdvClean & 0.304 & 0.323 & 0.223 & \underline{0.326} & 0.282 & 0.279 & 0.301 & \textbf{0.425} \\
 &  & Crop\&Resize & \underline{0.332} & 0.320 & 0.152 & 0.322 & 0.285 & 0.256 & 0.314 & \textbf{0.401} \\
 &  & GridPure & 0.280 & 0.329 & 0.264 & \underline{0.340} & 0.288 & 0.266 & 0.280 & \textbf{0.433} \\
\bottomrule
\end{tabular}}
\end{table*}

\begin{table*}[t!]
\centering
\scriptsize
\renewcommand{\arraystretch}{0.85}
\caption{
Purification robustness on unseen I2V models.
Values are averaged over the Anti-Prompt metrics, and lower values indicate stronger protection.
}
\label{tab:i2v_purification}
\resizebox{\linewidth}{!}{%
\begin{tabular}{lllcccccccc}
\toprule
Target & Surrogate & Purification & AP & UniDef & BG & DS & PG & ES & PID & Ours \\
\midrule
\multirow{12}{*}{DynamiCrafter}
 & \multirow{4}{*}{SD1.4} & JPEG & 3.44 & \underline{3.03} & 3.88 & 3.38 & 3.30 & \textbf{2.88} & 3.34 & 3.08 \\
 &  & AdvClean & 3.87 & 3.67 & 4.23 & \textbf{3.18} & 3.84 & \underline{3.28} & 3.67 & \textbf{3.18} \\
 &  & Crop\&Resize  & 2.95 & 2.85 & 3.84 & 3.23 & 3.17 & \textbf{2.73} & 2.95 & \underline{2.84} \\
 &  & GridPure & 3.80 & \underline{3.17} & 4.49 & 3.23 & 3.49 & 3.76 & 3.20 & \textbf{3.12} \\
\cmidrule(lr){2-11}

 & \multirow{4}{*}{SD3} & JPEG & 3.98 & 3.63 & 3.90 & 3.16 & 3.40 & \textbf{2.60} & \underline{3.07} & 3.08 \\
 &  & AdvClean & 3.95 & 3.94 & 4.38 & 3.37 & 3.87 & \textbf{2.70} & \underline{3.12} & 3.27 \\
 &  & Crop\&Resize  & 3.60 & 3.18 & 4.03 & 3.22 & 3.19 & \textbf{2.38} & 2.87 & \underline{2.83} \\
 &  & GridPure & 3.81 & 3.80 & 4.38 & 3.19 & 3.83 & 3.38 & \textbf{2.99} & \underline{3.12} \\
\cmidrule(lr){2-11}

 & \multirow{4}{*}{FLUX.1} & JPEG & \underline{3.12} & 3.39 & 4.36 & 3.36 & 3.74 & 3.46 & 3.20 & \textbf{3.10} \\
 &  & AdvClean & \underline{3.49} & 3.55 & 4.54 & 3.73 & 4.04 & \underline{3.49} & 3.54 & \textbf{3.20} \\
 &  & Crop\&Resize  & \textbf{2.71} & \underline{2.85} & 4.08 & 3.44 & 3.27 & 3.00 & 2.95 & 2.93 \\
 &  & GridPure & 4.07 & 3.39 & 4.58 & 3.64 & 3.91 & 4.25 & \underline{3.18} & \textbf{3.05} \\

\midrule
\multirow{12}{*}{LTX-Video}
 & \multirow{4}{*}{SD1.4} & JPEG & 2.79 & \underline{2.77} & 2.88 & 2.85 & 2.88 & 3.02 & \textbf{2.69} & 2.87 \\
 &  & AdvClean & 3.40 & 3.15 & 3.53 & 3.28 & 3.34 & \textbf{2.99} & 3.30 & \underline{3.01} \\
 &  & Crop\&Resize  & 3.14 & 2.95 & 3.50 & \textbf{2.83} & 2.94 & \underline{2.86} & 2.92 & 2.97 \\
 &  & GridPure & 3.36 & 3.08 & 3.35 & 3.13 & 3.16 & 3.40 & \underline{3.06} & \textbf{3.00} \\
\cmidrule(lr){2-11}

 & \multirow{4}{*}{SD3} & JPEG & \underline{2.76} & 2.86 & 2.86 & 3.00 & 2.83 & 2.92 & 2.92 & \textbf{2.73} \\
 &  & AdvClean & 3.31 & 3.71 & 3.49 & 3.24 & 3.30 & \underline{2.93} & 3.22 & \textbf{2.79} \\
 &  & Crop\&Resize  & 3.10 & 3.48 & 3.40 & 3.16 & 3.09 & \textbf{2.72} & 3.05 & \underline{2.76} \\
 &  & GridPure & 3.65 & 3.62 & 3.35 & 3.20 & 3.25 & 3.38 & \underline{3.18} & \textbf{2.99} \\
\cmidrule(lr){2-11}

 & \multirow{4}{*}{FLUX.1} & JPEG & \underline{2.75} & 2.77 & 2.98 & 3.02 & 2.96 & 2.77 & 2.81 & \textbf{2.72} \\
 &  & AdvClean & 3.38 & \underline{3.24} & 3.85 & 3.41 & 3.48 & 3.41 & 3.38 & \textbf{2.93} \\
 &  & Crop\&Resize  & 3.08 & \textbf{2.78} & 3.52 & \underline{2.87} & 3.13 & 3.13 & 3.10 & \textbf{2.78} \\
 &  & GridPure & 3.44 & \underline{3.15} & 3.51 & 3.23 & 3.48 & 3.50 & 3.26 & \textbf{3.06} \\
\bottomrule
\end{tabular}}
\end{table*}

\begin{table}[t!]
\centering
\renewcommand{\arraystretch}{0.8}
\caption{Reconstruction distortion relative to clean reconstructions
under B0-targeted attacks.}
\vspace{-3mm}
\label{tab:reconstruction_distortion}
\resizebox{0.7\linewidth}{!}{%
\begin{tabular}{lllcc}
\toprule
Setting & Surrogate $\rightarrow$ Target & Metric
& $\mathcal{L}_{\mathrm{Dis}}$
& $\mathcal{L}_{\mathrm{Dis}}+\mathcal{L}_{\mathrm{Rel}}$ \\
\midrule
\multirow{6}{*}{White-box}
& \multirow{2}{*}{SD1.4 $\rightarrow$ SD1.4}
& PSNR $\downarrow$ & 24.249 & \textbf{23.744} \\
& & LPIPS $\uparrow$ & 0.4860 & \textbf{0.5255} \\
\cmidrule(lr){2-5}
& \multirow{2}{*}{SD3 $\rightarrow$ SD3}
& PSNR $\downarrow$ & 25.660 & \textbf{25.287} \\
& & LPIPS $\uparrow$ & 0.4538 & \textbf{0.4798} \\
\cmidrule(lr){2-5}
& \multirow{2}{*}{FLUX.1 $\rightarrow$ FLUX.1}
& PSNR $\downarrow$ & 25.583 & \textbf{25.280} \\
& & LPIPS $\uparrow$ & 0.4886 & \textbf{0.5172} \\
\midrule
\multirow{12}{*}{Black-box}
& \multirow{2}{*}{SD1.4 $\rightarrow$ SD3}
& PSNR $\downarrow$ & 25.596 & \textbf{24.432} \\
& & LPIPS $\uparrow$ & 0.4827 & \textbf{0.5220} \\
\cmidrule(lr){2-5}
& \multirow{2}{*}{SD1.4 $\rightarrow$ FLUX.1}
& PSNR $\downarrow$ & 25.660 & \textbf{25.188} \\
& & LPIPS $\uparrow$ & 0.4837 & \textbf{0.5245} \\
\cmidrule(lr){2-5}
& \multirow{2}{*}{SD3 $\rightarrow$ SD1.4}
& PSNR $\downarrow$ & 24.368 & \textbf{24.105} \\
& & LPIPS $\uparrow$ & 0.4547 & \textbf{0.4795} \\
\cmidrule(lr){2-5}
& \multirow{2}{*}{SD3 $\rightarrow$ FLUX.1}
& PSNR $\downarrow$ & 26.011 & \textbf{25.596} \\
& & LPIPS $\uparrow$ & 0.4512 & \textbf{0.4775} \\
\cmidrule(lr){2-5}
& \multirow{2}{*}{FLUX.1 $\rightarrow$ SD1.4}
& PSNR $\downarrow$ & 24.227 & \textbf{24.005} \\
& & LPIPS $\uparrow$ & 0.4922 & \textbf{0.5144} \\
\cmidrule(lr){2-5}
& \multirow{2}{*}{FLUX.1 $\rightarrow$ SD3}
& PSNR $\downarrow$ & 25.171 & \textbf{24.991} \\
& & LPIPS $\uparrow$ & 0.4891 & \textbf{0.5106} \\
\bottomrule
\end{tabular}}
\vspace{-3mm}
\end{table}

\subsection{Downstream Effect on VAE Reconstruction}
We further evaluate the effect of the relation disruption loss by measuring the distortion in VAE reconstructions.
As shown in Tab.~\ref{tab:reconstruction_distortion}, combining the relation disruption loss with the feature displacement loss consistently yields lower PSNR and higher LPIPS than using the feature displacement loss alone across all white-box and black-box settings.
These results, together with the improved black-box editing protection reported in Tab.~\ref{tab:loss_abl}, support our motivation for designing the relation disruption loss to complement direct feature displacement by propagating stronger distortion to the final latent representation supplied to the diffusion denoiser.

\section{Qualitative Results}
\label{sec:qual}
\begin{figure}
\centering
\includegraphics[width=\linewidth]{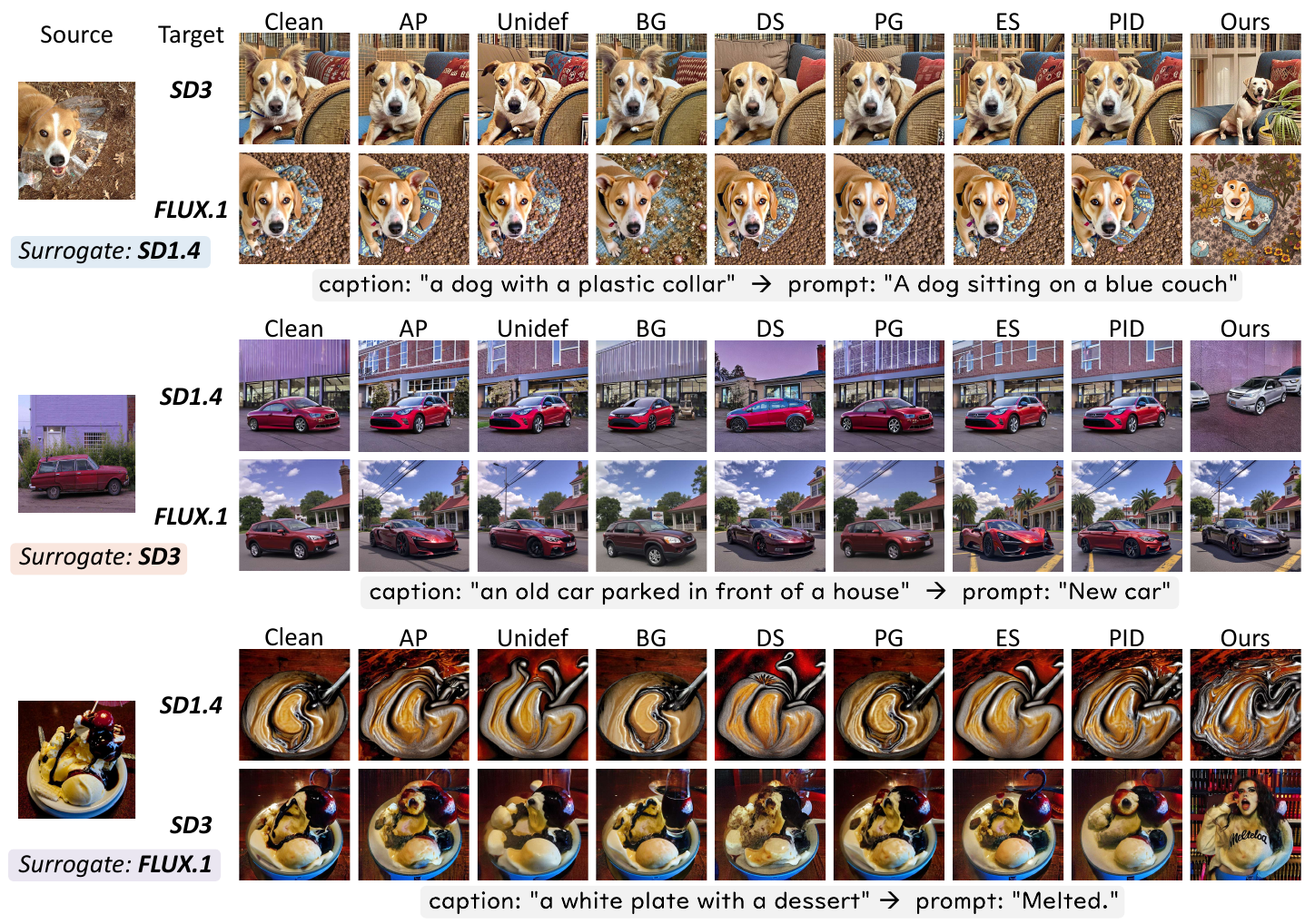}
    \caption{Qualitative image editing results across surrogate and target models.
    Each group shows the source image and outputs from two target models.
    Clean denotes the output from the unprotected image.}
    \label{fig:qual_edit}
\end{figure}

\begin{figure}
\centering
\includegraphics[width=\linewidth]{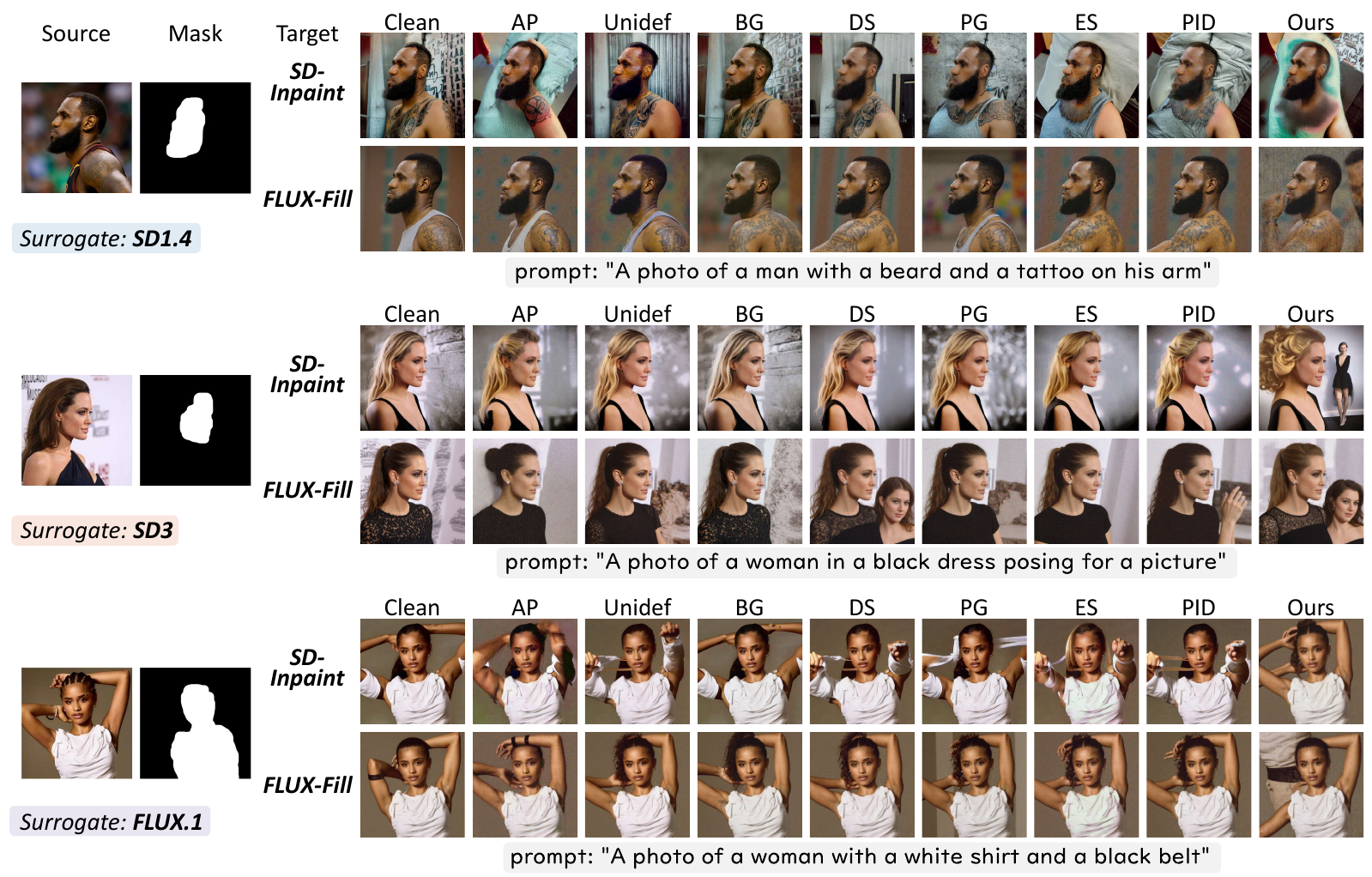}
    \caption{Qualitative inpainting results.
    The source image and editing mask are shown on the left, followed by outputs from SD-Inpaint and FLUX-Fill for each surrogate model.}
    \label{fig:qual_inpaint}
\end{figure}

\begin{figure}
\centering
\includegraphics[width=\linewidth]{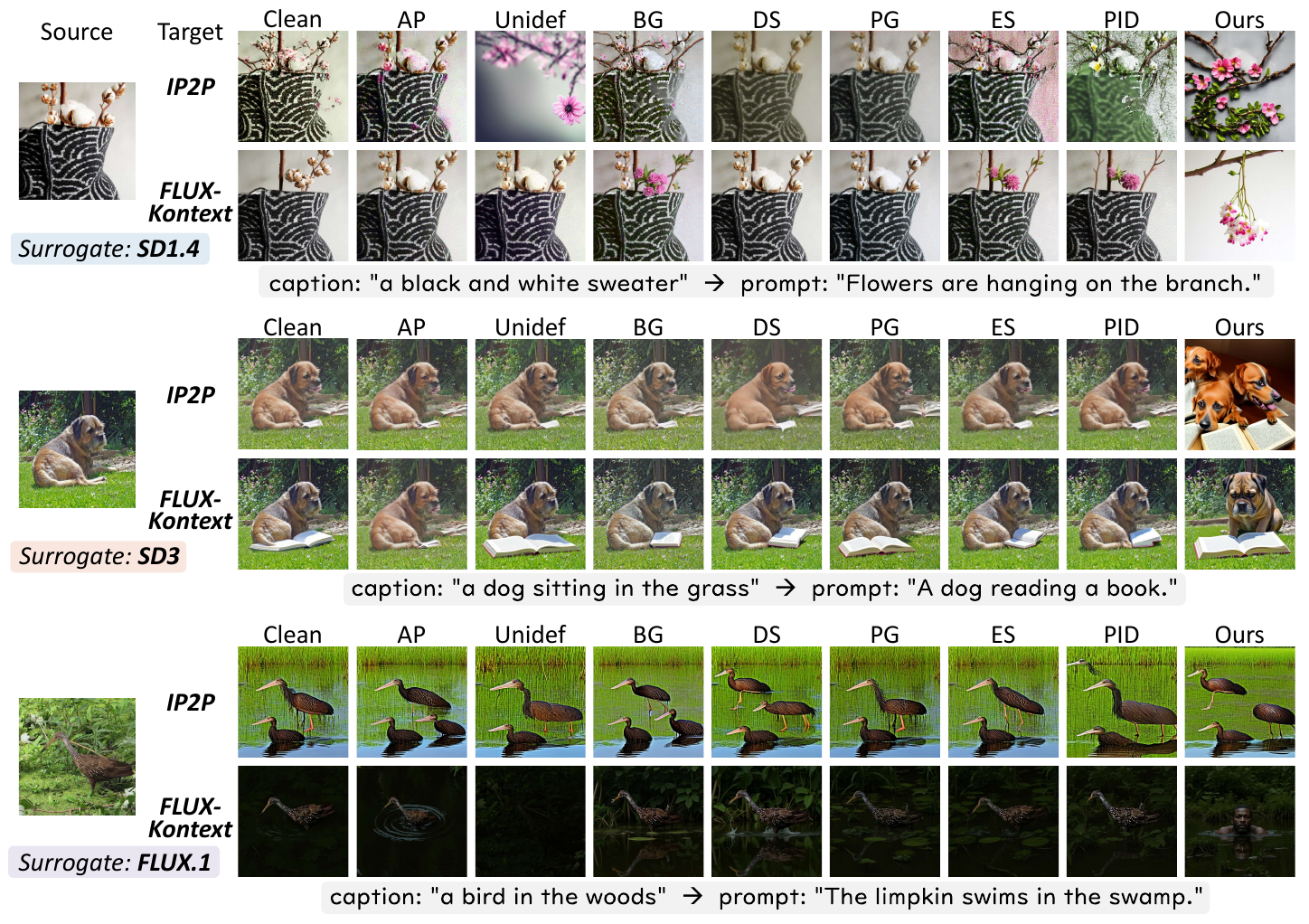}
    \caption{Qualitative instruction-guided editing results on IP2P and FLUX-Kontext.}
    \label{fig:qual_inst}
\end{figure}

We provide qualitative comparisons of manipulation outputs generated from immunized images across diverse surrogate models and manipulation tasks, visually demonstrating the protection effectiveness of our method in Figs.~\ref{fig:qual_edit}--\ref{fig:qual_inst}.
For each example, we evaluate the same source image across the indicated target models, with the clean output as a reference.

\begin{figure}
\centering
\includegraphics[width=\linewidth]{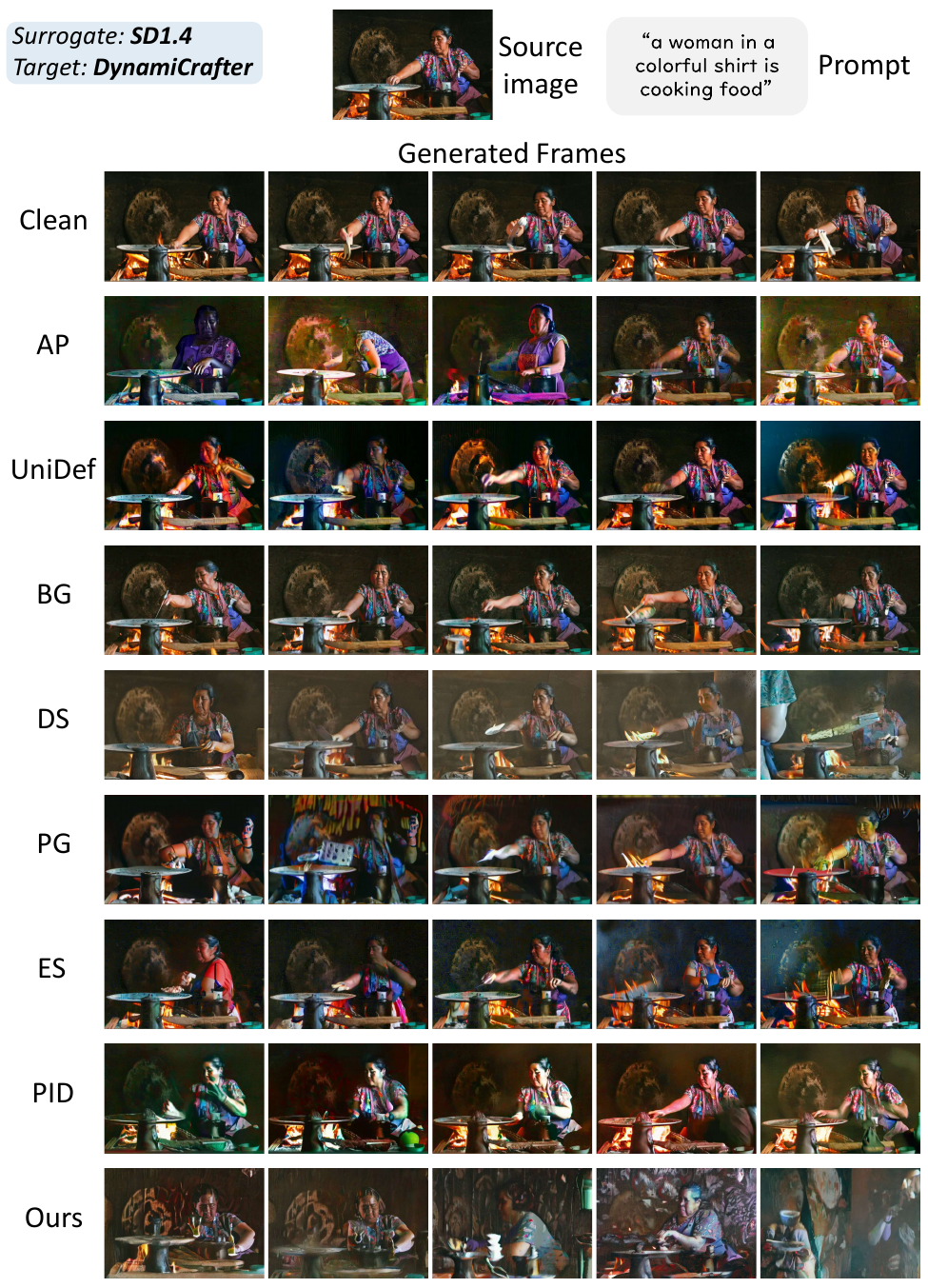}
    \caption{Image-to-video qualitative results on DynamiCrafter using SD1.4 as the surrogate.}
    \label{fig:qual_14D}
\end{figure}

\begin{figure}
\centering
\includegraphics[width=\linewidth]{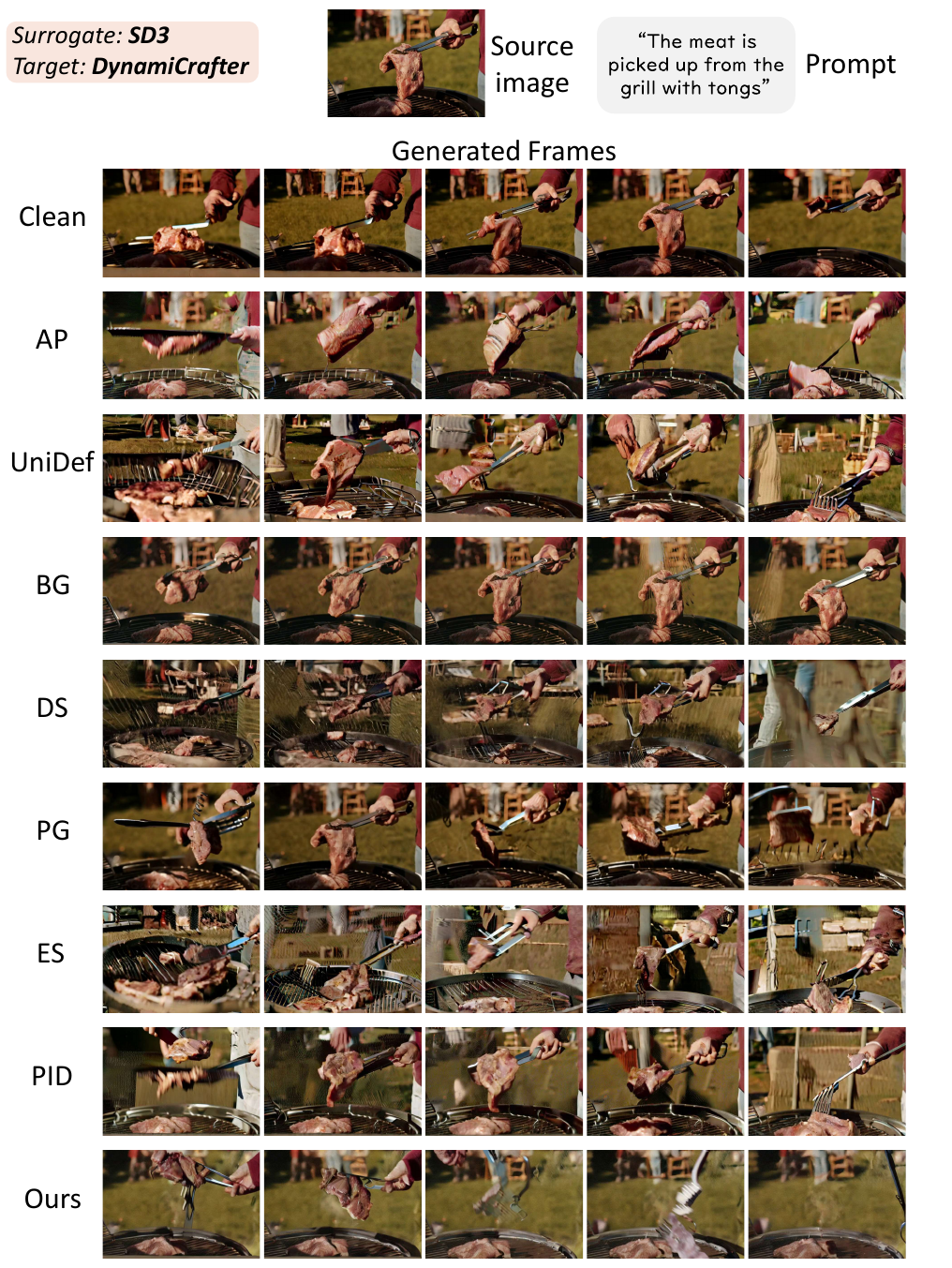}
    \caption{Image-to-video qualitative results on DynamiCrafter using SD3 as the surrogate.}
    \label{fig:qual3D}
\end{figure}

\begin{figure}
\centering
\includegraphics[width=\linewidth]{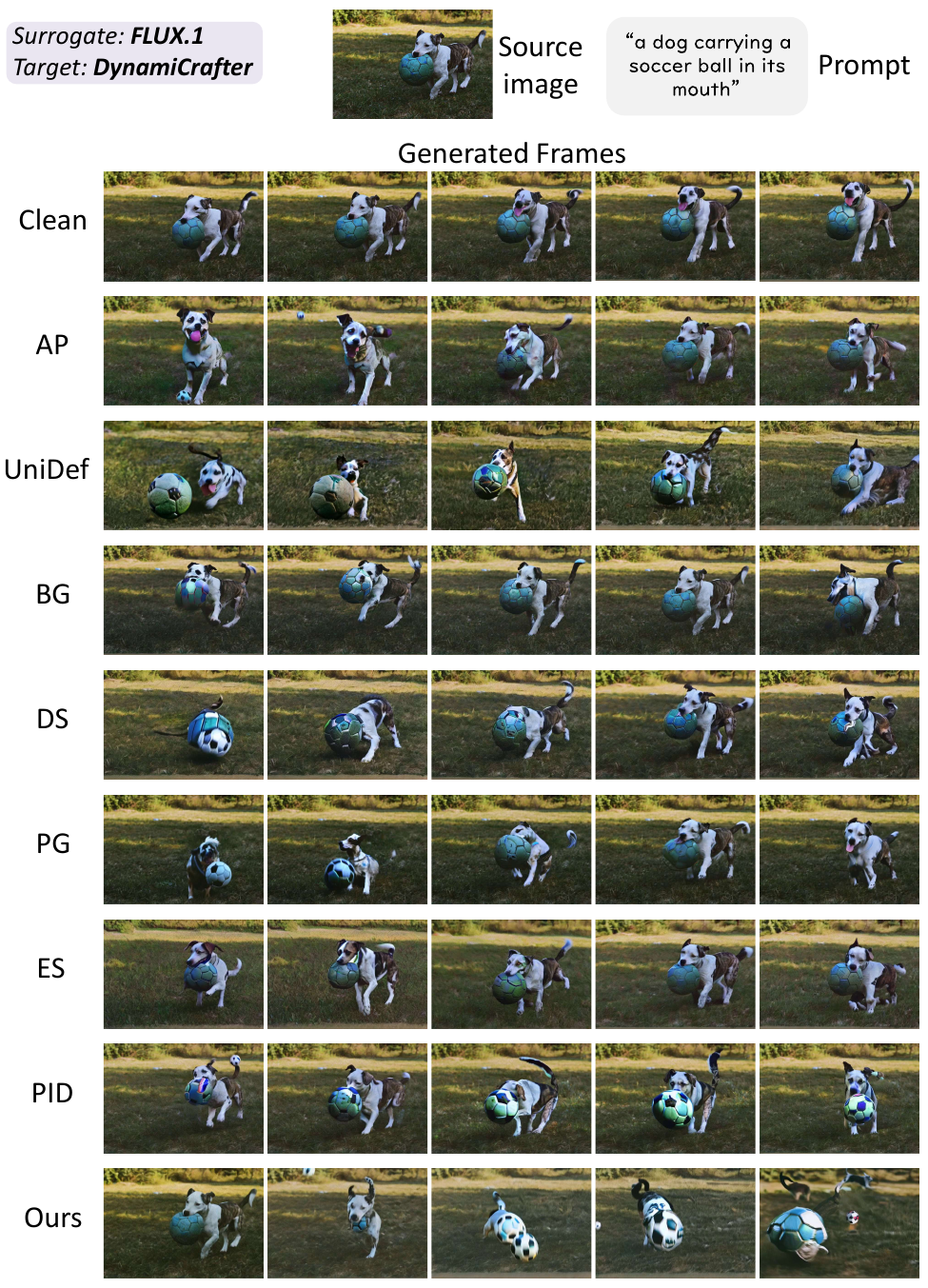}
    \caption{Image-to-video qualitative results on DynamiCrafter using FLUX.1 as the surrogate.}
    \label{fig:qual_FD}
\end{figure}

\begin{figure}
\centering
\includegraphics[width=\linewidth]{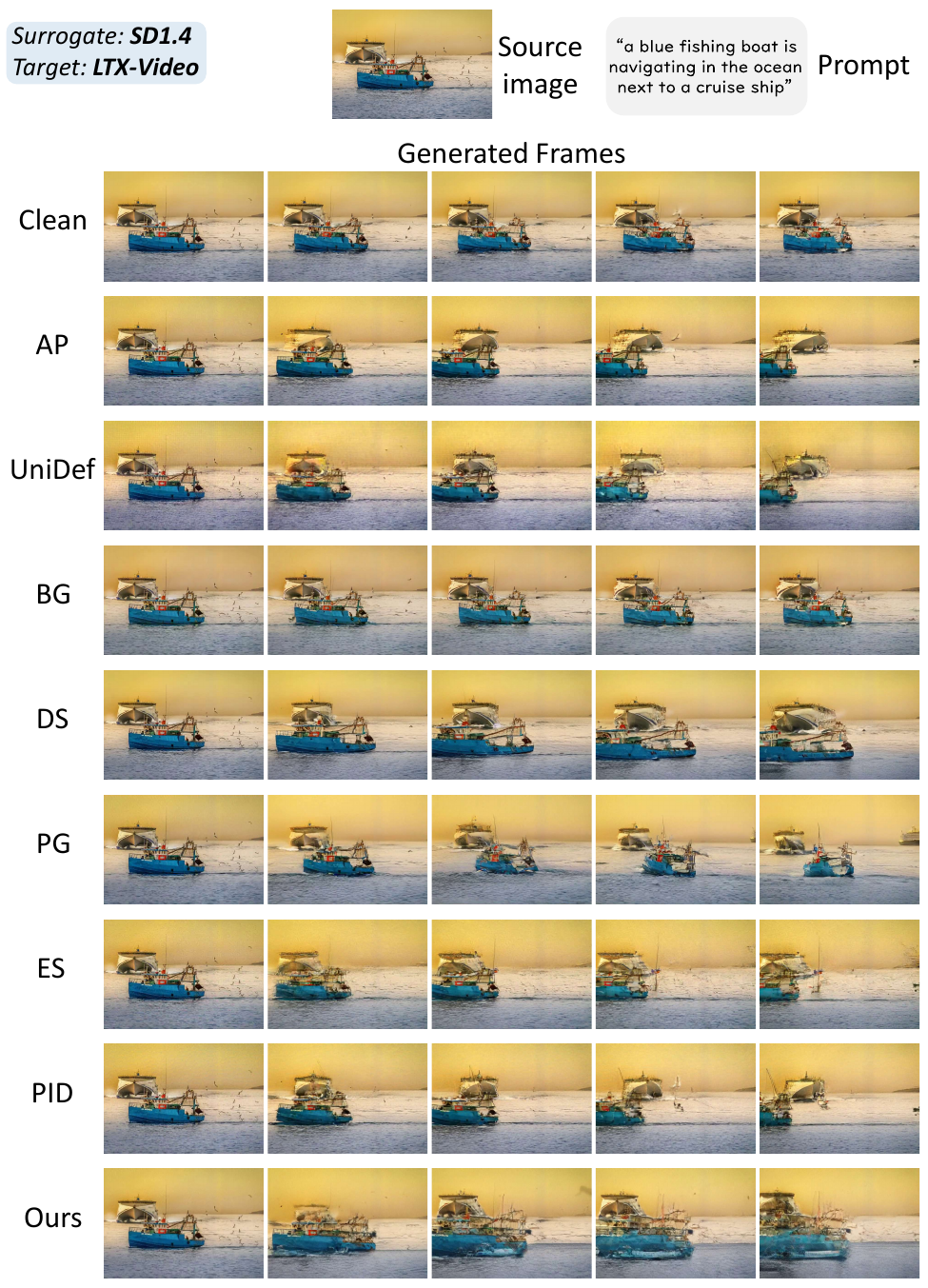}
    \caption{Image-to-video qualitative results on LTX-Video using SD1.4 as the surrogate.}
    \label{fig:qual_14L}
\end{figure}

\begin{figure}
\centering
\includegraphics[width=\linewidth]{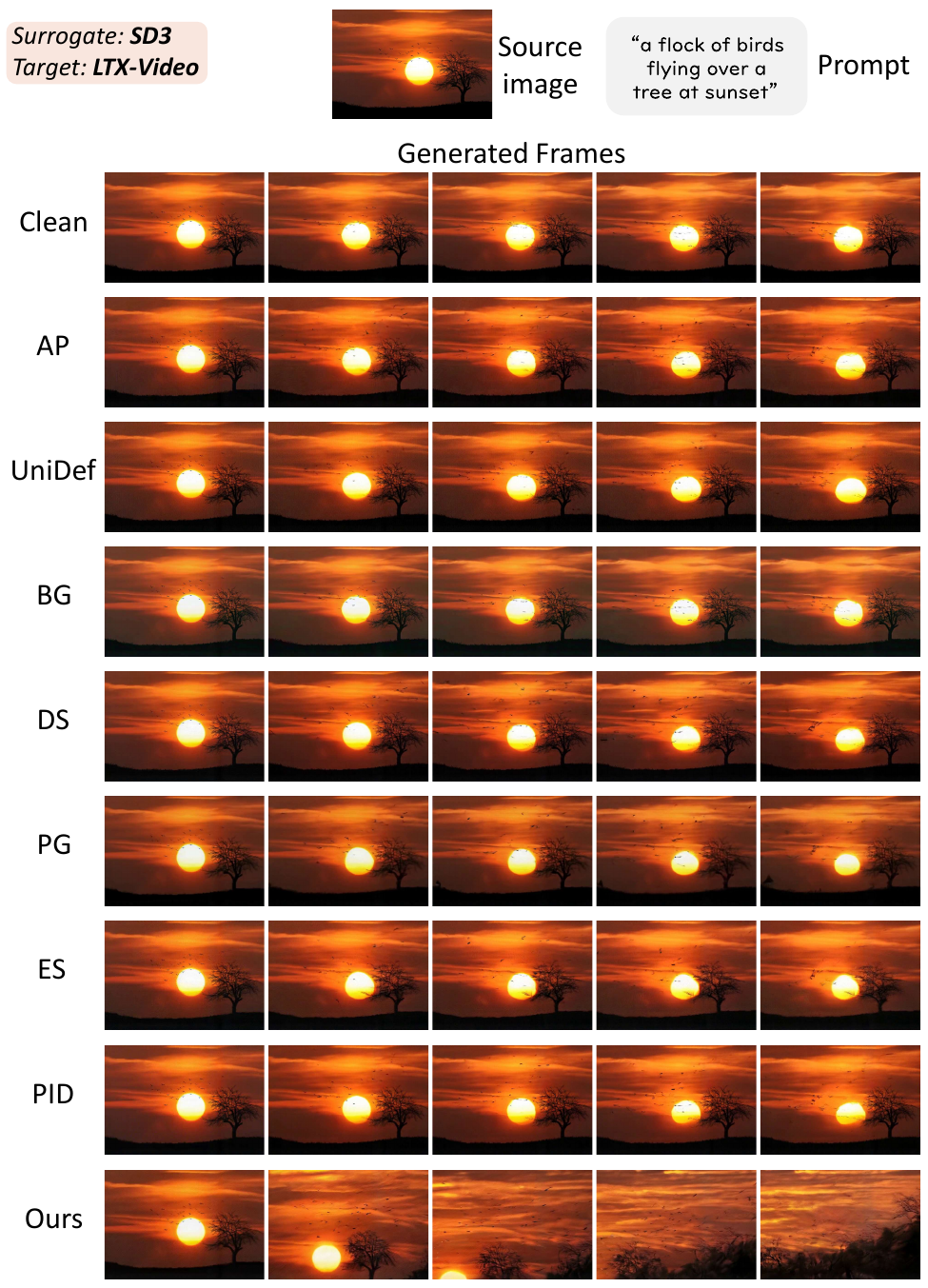}
    \caption{Image-to-video qualitative results on LTX-Video using SD3 as the surrogate.}
    \label{fig:qual_3L}
\end{figure}

\begin{figure}
\centering
\includegraphics[width=\linewidth]{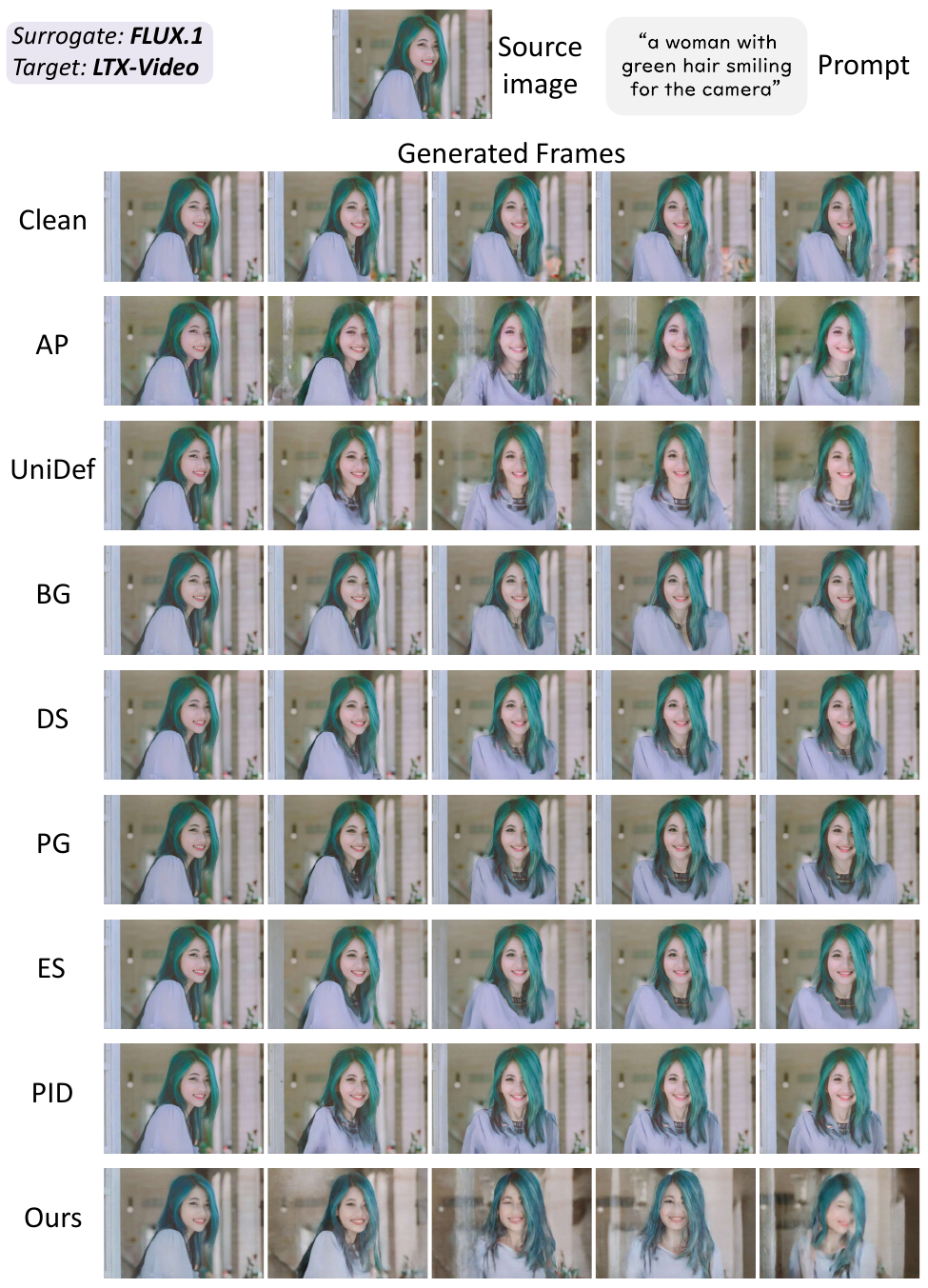}
    \caption{Image-to-video qualitative results on LTX-Video using FLUX.1 as the surrogate.}
    \label{fig:qual_FL}
\end{figure}

Figs.~\ref{fig:qual_14D}--\ref{fig:qual_FL} extend the comparison to I2V generation.
Each figure shows the source image and prompt above the generated sequences.
Rows correspond to protection methods, and the five columns show frames sampled in temporal order from the start to the end of each video.
Our method produces more pronounced changes in object appearance, edited content, or scene composition than the baselines.


\section{Limitations and Discussion}
We presented the unified image-immunization framework that jointly addresses black-box transferability and purification robustness.
Through controlled depth-wise analyses, we identified early VAE encoder representations as a common attack surface for both properties.
Extensive experiments covered U-Net- and DiT-based architectures, multiple manipulation tasks including image editing, inpainting, instruction-guided editing, and I2V generation, and diverse purification techniques.

Despite this broad evaluation, our experiments primarily considered publicly accessible models.
The effectiveness of our method on commercial systems remains underexplored because their input preprocessing and model updates are generally undisclosed.
Moreover, although our early-stage optimization requires fewer computational resources than existing encoder-based methods, it still consumes approximately 3 GiB of GPU memory and 6 seconds, which may limit deployment on resource-constrained devices.
Future work will extend the evaluation to commercial and non-VAE pipelines while developing more memory-efficient optimization.

\section{Reproducibility}
To facilitate reproducibility, Sec.~\ref{sec:exp5} documents the evaluated datasets, diffusion models, manipulation tasks, purification methods, optimization settings, perturbation constraints, and hyperparameters.
The main paper describes the evaluation protocols, while Algorithm~\ref{algo} in the appendix provides implementation pseudocode.
The appendix also reports stability results across random seeds.
Executable code is included in the supplementary materials, and upon acceptance, we will publicly release the complete source code, evaluation scripts, and configuration files required to reproduce our experiments.

\clearpage

\end{document}